\documentclass{article}
\usepackage{iclr2027_conference,times}

\usepackage{amsmath,amsfonts,bm,amsthm,bbm}

\newtheorem{theorem}{Theorem}[section]
\newtheorem{lemma}[theorem]{Lemma}
\newtheorem{proposition}[theorem]{Proposition}

\newtheorem{assumption}[theorem]{Assumption}

\newtheorem{definition}[theorem]{Definition}

\theoremstyle{definition}

\newcommand{\vmu}{\bm{\mu}}

\newcommand{\Einc}{E_{\mathrm{inc}}}

\def\eqref#1{equation~\ref{#1}}
\def\Eqref#1{Equation~\ref{#1}}

\def\1{\bm{1}}

\def\vmu{{\bm{\mu}}}

\DeclareMathAlphabet{\mathsfit}{\encodingdefault}{\sfdefault}{m}{sl}
\SetMathAlphabet{\mathsfit}{bold}{\encodingdefault}{\sfdefault}{bx}{n}

\usepackage{hyperref}

\usepackage{subcaption} 
\usepackage{url}
\usepackage{cleveref} 
\usepackage{graphicx}
\usepackage{booktabs}
\usepackage{float}
\usepackage{placeins}
\usepackage{tabularx}
\usepackage{xcolor}
\newcommand{\fs}[1]{\scriptsize $\pm$#1}

\title{How Communication Shapes Convergence and Generalization in Decentralized Training: A Feature Learning Perspective}

\author{
  Guangyu Li$^{1,*}$\quad Meng Ding$^{2,*}$\quad
  Youming Tao$^{3}$\quad Shaopeng Fu$^{4}$\quad
  Yi Chen$^{1}$\quad Di Wang$^{4,\dagger}$\\[4pt]
  $^{1}$\,The Hong Kong University of Science and Technology\\
  $^{2}$\,University of Massachusetts Boston\qquad
  $^{3}$\,Technische Universit\"at Berlin\\
  $^{4}$\,King Abdullah University of Science and Technology\\[3pt]
  $^{*}$\,Equal contribution.\qquad
  $^{\dagger}$\,Corresponding author.
}

\iclrfinalcopy 
\begin{document}

\maketitle

\begin{abstract}
As data, model, and client populations continue to grow, decentralized learning has emerged as an important paradigm for training without a central server. Despite its practical relevance, existing theory has largely focused on optimization and consensus, with generalization typically studied through algorithmic stability. It remains unclear how decentralized communication shapes feature learning in neural networks and, in turn, affects the generalization of individual client models. To fill this gap, we analyze decentralized gradient descent for two-layer convolutional neural networks from a feature learning perspective. The derived dynamics of signal and noise coefficients characterize how communication propagates predictive signals and sample-specific noise across clients. The corresponding topology-aware quantities yield early generalization bounds and reveal client-placement effects that graph spectra and feature similarity alone cannot capture. Our analysis further establishes training convergence and client-level risk guarantees at a common fitted iterate. An extension to periodic local updates identifies a sufficient local-update budget under which the early generalization guarantee retains the well-mixed scale. Experiments on synthetic and real-world datasets under IID and non-IID settings support the predicted effects of communication topology, client placement, and communication frequency.
\end{abstract}

\section{Introduction}
Decentralized learning enables clients to train models collaboratively through local computation and peer-to-peer communication, without relying on a central server~\citep{tsitsiklis1986distributed,nedic2018network,beltran2023decentralized}. This architecture is particularly attractive when centralized coordination is impractical or creates communication bottlenecks~\citep{assran2019stochastic,zantedeschi2020fully}. In such systems, locally learned information propagates across clients through successive model exchanges over a communication graph. Communication topology can therefore influence not only how quickly clients reach consensus, but also what information each local model acquires during training~\citep{xiao2004fast,vogels2021relaysum,palmieri2024impact}.

Yet existing theory on decentralized learning largely characterizes optimization error, consensus disagreement, or generalization through algorithmic stability~\citep{koloskova2020unified,zhu2022topology,lebars2024improved,wutrajectory}. 
These algorithm-level guarantees do not explain how communication topology shapes learning predictive features and memorizing sample-specific noise in neural networks, or why different communication structures may produce different test behavior despite comparable training losses. This motivates a fundamental question:

\begin{center}
\emph{How does communication topology interact with client heterogeneity to shape feature learning, and what convergence and generalization guarantees follow?}
\end{center}

In this paper, we address this question by analyzing decentralized gradient descent for a two-layer convolutional neural network under a heterogeneous signal--noise data model. Building on feature learning theory~\citep{cao2022benign,kou2023benign,huang2024understanding}, we explicitly track how predictive signal and sample-specific noise components evolve in each client's model parameters during training. Our analysis shows that, over a finite training horizon, each client's signal acquisition depends jointly on cross-client feature similarity, communication topology, and the placement of heterogeneous signals on the graph.

Specifically, our main contributions are summarized as follows:

\noindent \textbf{1. Topology-aware feature learning.}
We derive coefficient dynamics and finite-time bounds for signal learning and noise memorization in individual client models. Our analysis identifies signal exposure $S_k(T)$ and noise accumulation $Q_k(T)$ for any client $K$ after $T$ iterations, whose ratio $S_k(T)^2/Q_k(T)$ enters the early generalization bound. This ratio captures signal-placement effects that the graph spectrum and aggregate signal similarity alone cannot determine.

\noindent \textbf{2. Convergence and generalization guarantees.}
We establish convergence of the empirical loss and characterize test error at a common fitted iterate, giving sufficient conditions for small test error and identifying a weak-signal regime where successful fitting coexists with constant-order test error. For periodic local updates, we derive a sufficient local-update budget
that preserves the well-mixed scale of the early generalization bound. A larger spectral gap permits longer local-update intervals within this guarantee, while the fitting bound incurs no additional interval-dependent factor.

\noindent \textbf{3. Empirical validation.}
Experiments on synthetic and real-world datasets support the predicted relationships among topology-aware signal exposure, graph mixing, and client-level performance. They further illustrate that different client placements can induce different learning behavior even on the same communication graph.

\section{Related Work}
\noindent {\bf Decentralized optimization and communication topology.}
Decentralized optimization enables network-wide learning through local computation and peer-to-peer communication, with classical work establishing convergence guarantees for decentralized gradient and stochastic methods~\citep{nedic2009distributed,yuan2016convergence,lian2017can}. Subsequent work addressed heterogeneous data, communication constraints, and time-varying topologies~\citep{tang2018d2,koloskova2019decentralized,koloskova2020unified,yu2021decentralized,kong2021consensus}. Beyond convergence, recent work shows that the spectral gap alone may not fully characterize topology-dependent training behavior, motivating measures that jointly account for graph structure and data heterogeneity~\citep{vogels2022beyond,lebars2023refined,zhu2025dice}. While these studies primarily focus on optimization, consensus, and communication, we study how graph communication shapes the predictive signal and sample-specific noise features learned by nonlinear neural networks.

\noindent {\bf Generalization theory of decentralized learning.}
Algorithmic stability provides a general framework for studying the generalization of gradient-based algorithms~\citep{hardt2016train} and has been extended to decentralized learning~\citep{richards2020graph,sun2021stability,zhu2022topology}. Recent analyses show the role of topology can vary substantially: worst-case stability may be graph-independent, while refined bounds recover graph-dependent effects~\citep{lebars2024improved,li2025multiple}. Other works study generalization or implicit regularization under structured assumptions, including separable data and overparameterized regression~\citep{taheri2023generalization,wu2024implicit}. Relatedly, \citet{gu2023why} use an SDE approximation to explain the implicit regularization of Local SGD through stochastic drift near a manifold of minima. Our analysis instead studies feature acquisition under full-batch decentralized training, tracking the propagation of predictive signal and sample-specific noise across heterogeneous clients to obtain early-risk bounds that depend on both topology and client placement.

\noindent \textbf{Feature learning in neural networks.}
Neural-network training has been studied through both kernel-based descriptions and feature learning dynamics~\citep{jacot2018neural,chizat2019lazy,yang2021feature,allenzhu2023towards,jelassi2022towards,ding2025understanding,zhang2026understanding,ding2026provable}. Signal--noise decompositions have been used to explain benign and
harmful overfitting in in two-layer CNNs~\citep{cao2022benign,kou2023benign}. In federated learning, prior work establishes convergence guarantees for overparameterized neural networks~\citep{huang2021flntk,deng2022local}, while feature learning analyses explain how aggregation and local updates shape feature acquisition and generalization under heterogeneous data~\citep{huang2024understanding,bao2024provable}. We build on this perspective to study decentralized learning, where multi-hop communication makes signal and noise accumulation depend jointly on graph topology, cross-client feature similarity, and client placement.

\section{Preliminaries}
\noindent {\bf Notation.}
We use lower-case bold letters for vectors, upper-case bold letters for matrices, and non-bold letters for scalars. For a vector $\mathbf{v}$, we denote its Euclidean norm by $\|\mathbf{v}\|_2$. For a matrix $\mathbf{A}$, $\|\mathbf{A}\|_2$ denotes its spectral norm. For any positive integer $n$, we write $[n]=\{1,2,\ldots,n\}$. We use asymptotic notation $O(\cdot)$, $\Omega(\cdot)$, and $\Theta(\cdot)$, and use $\widetilde{O}(\cdot)$, $\widetilde{\Omega}(\cdot)$, and $\widetilde{\Theta}(\cdot)$ to hide logarithmic factors.

\label{sec:setup}

\noindent {\bf Data and Model.}
We consider a decentralized learning problem with $K$ clients. Following the two-patch distributional framework commonly used in feature learning, we first assign each client a signal vector $\bm{\mu}_k\in\mathbb{R}^d$ sampled from a discrete distribution $\bm{\mu}_k \sim P\big(\bm{\mu}^{(1)},\bm{\mu}^{(2)},\ldots,\bm{\mu}^{(C)}\big)$,
where $P$ assigns probabilities to the candidate signal vectors $\{\bm{\mu}^{(c)}\}_{c=1}^C$. We assume that $C\le d/2$ and the $C$ distinct signal vectors are mutually orthogonal. Each client is associated with one of these $C$ signal types, and multiple clients may share the same type.

Conditional on the client signals, a sample from the local distribution $\mathcal{D}_k$ has the form. The label $y_{k,i}\in\{+1,-1\}$ is a Rademacher random variable, and the input $\mathbf{x}_{k,i}=[\mathbf{x}_{k,i}^{(1)},\mathbf{x}_{k,i}^{(2)}]\in(\mathbb{R}^d)^2$ consists of one signal patch and one noise patch: 
\[
    \mathbf{x}_{k,i}^{(1)} = y_{k,i}\bm{\mu}_k,
    \qquad
    \mathbf{x}_{k,i}^{(2)} = \bm{\xi}_{k,i},,
\]
where $\bm{\xi}_{k,i}\sim \mathcal{N}(0,\sigma_p^2\mathbf{H})$ is independent of $y_{k,i}$ with $\sigma_p$ being the strength of noise, and $ \mathbf{H}
    =
    \mathbf{I}_d
    -
    \sum_{c=1}^C
    \frac{\bm{\mu}^{(c)}(\bm{\mu}^{(c)})^\top}
    {\|\bm{\mu}^{(c)}\|_2^2}.$
Thus, the first patch contains label-dependent signal information, while the second patch represents label-independent noise lying in the orthogonal complement of the signal subspace.

Each client maintains a two-layer ReLU CNN with $m$ filters per branch and fixed second-layer signs.
For client $k$, the model is
\begin{equation}
    f_k(\mathbf{W}_k,\mathbf{x})
    =
    F_{+1}(\mathbf{W}_{k,+1},\mathbf{x})
    -
    F_{-1}(\mathbf{W}_{k,-1},\mathbf{x}),
\end{equation}
where, for $j\in\{+1,-1\}$,
\begin{equation}
    F_j(\mathbf{W}_{k,j},\mathbf{x})
    =
    \frac{1}{m}
    \sum_{r=1}^m
    \left[
        \sigma\big(\mathbf{w}_{k,j,r}^\top \mathbf{x}^{(1)}\big)
        +
        \sigma\big(\mathbf{w}_{k,j,r}^\top \mathbf{x}^{(2)}\big)
    \right]. 
\end{equation}
Here $m$ is the network width, $\mathbf{w}_{k,j,r}\in\mathbb{R}^d$ is the $r$-th first-layer filter associated with sign $j$, $\mathbf{W}_{j,k}$ is the symbol to represent the model's weights collectively, and $\sigma(z)=\max\{0,z\}$ is the ReLU activation. Moreover, each weight in the first layer is initialized from a Gaussian distribution, $\mathbf{w}_{j,r}\sim \mathcal{N}(\mathbf{0},\sigma_0^2\mathbf{I}_{d\times d})$ for all $r\in[m]$ and $j\in\{-1,1\}$.

\noindent {\bf Objectives in Decentralized Learning.}
Let $\mathcal{S}_k=\{(\mathbf{x}_{k,i},y_{k,i})\}_{i=1}^{n_k}$ be the local training set of client $k$, and let $\mathcal{S}=\{\mathcal{S}_k\}_{k=1}^K$ with $n=\sum_{k=1}^K n_k$. We distinguish between empirical logistic loss and test classification error:
\begin{equation}
\begin{aligned}
    L_{\mathcal{S}}(\mathbf{W})&=
    \sum_{k=1}^K \frac{n_k}{n} L_{\mathcal{S}_k}(\mathbf{W}_k), \qquad\ell(z)=\log(1+\exp(-z))\\
    L_{\mathcal{S}_k}(\mathbf{W}_k)&=
    \frac{1}{n_k}\sum_{i=1}^{n_k}\ell\big(y_{k,i} f_k(\mathbf{W}_k,\mathbf{x}_{k,i})\big),\qquad
    \mathcal{R}_k(\mathbf{W}_k)=\mathbb{P}_{(\mathbf x,y)\sim\mathcal{D}_k}\{yf(\mathbf{W}_k,\mathbf x)\le0\}
\end{aligned}    
\end{equation}
where $\mathbf{W}_k$ denotes the local model maintained by client $k$. The clients collectively seek to minimize the empirical objective $L_{\mathcal{S}}(\mathbf{W})$, while client-level generalization is evaluated by $\mathcal{R}_k(\mathbf{W}_k)$ on the corresponding local distribution $\mathcal{D}_k$. Mean own-domain error averages these client-level risks, whereas mixture error evaluates each local model across client distributions. Unlike centralized federated learning, which enforces consensus through server aggregation, decentralized learning relies on repeated peer-to-peer communication. We next formalize this communication mechanism.

\noindent {\bf Communication and Updates.}
Clients communicate over an undirected graph $\mathcal{G}=([K],E)$. Their information exchange is characterized by a mixing matrix $\mathbf{M}\in\mathbb{R}^{K\times K}$, where $\mathbf{M}_{kk'}$ specifies the weight that client $k$ assigns to the current model of client $k'$.


\begin{assumption}[Mixing matrix]
\label{assump:mixing_matrix}
The communication matrix $\mathbf M\in\mathbb R^{K\times K}$ is nonnegative, symmetric, doubly stochastic, and positive semidefinite, with $\lambda_2(\mathbf M)<1$. It is supported on $\mathcal G=([K],E)$: $M_{kl}=0$ whenever $k\ne l$ and $(k,l)\notin E$.
\end{assumption}

This assumption is standard in decentralized optimization and consensus algorithms~\citep{xiao2004fast,lian2017can,koloskova2020decentralized}. The condition $\lambda_2(\mathbf{M})<1$ guarantees that information eventually mixes across the connected communication graph.  With gossip communication specified by $\mathbf{M}$, we now combine it with local gradient descent.

At iteration $t$, for any $k\in[K],j\in\{-1,+1\}, r\in[m]$, decentralized gradient descent updates the local models as
\begin{equation}
\begin{aligned}
\label{eq:DSGD}
    \mathbf{w}_{k,j,r}^{(t+1)}&=
    \sum_{l=1}^K M_{kl}\mathbf{w}_{l,j,r}^{(t)}
    -
    \eta \nabla_{\mathbf{w}_{k,j,r}}L_{\mathcal{S}_k}(\mathbf{W}_k^{(t)})  \\
    &=
    \sum_{l=1}^K M_{kl}\mathbf{w}_{l,j,r}^{(t)}
    -
    \frac{\eta}{n_km}
    \sum_{i=1}^{n_k}
    \ell_{k,i}^{\prime(t)}
    \sigma'\big(\langle \mathbf{w}_{k,j,r}^{(t)},\bm{\xi}_{k,i}\rangle\big)
    j y_{k,i}\bm{\xi}_{k,i}  \\
    &-
    \frac{\eta}{n_km}
    \sum_{i=1}^{n_k}
    \ell_{k,i}^{\prime(t)}
    \sigma'\big(\langle \mathbf{w}_{k,j,r}^{(t)},y_{k,i}\bm{\mu}_k\rangle\big)
    j\bm{\mu}_k ,
\end{aligned}
\end{equation}
where
\[
    \ell_{k,i}^{\prime(t)}
    =
    \ell'\big(y_{k,i}f_k(\mathbf{W}_k^{(t)},\mathbf{x}_{k,i})\big)
    =
    -\frac{\exp\{-y_{k,i}f_k(\mathbf{W}_k^{(t)},\mathbf{x}_{k,i})\}}
    {1+\exp\{-y_{k,i}f_k(\mathbf{W}_k^{(t)},\mathbf{x}_{k,i})\}} .
\]
The first term in~\Eqref{eq:DSGD} propagates the features learned by neighboring clients, whereas the remaining terms incorporate the signal and noise contained in the local data. This interaction between local feature acquisition and network communication is the central object of our analysis. 

\section{Main Results}
In this section, we present our main theoretical results. Throughout the analysis, we work under the following scaling conditions. For simplicity, we assume $\bar n=n_k$ and $\|\boldsymbol{\mu}_k\|_2=\|\boldsymbol{\mu}\|_2$ for all $k\in[K]$.
\begin{assumption}
\label{assumption}
    Fix $\delta\in(0,1)$. Suppose that:
    \begin{itemize}
        \item The dimension d is sufficiently large: $d = \tilde{\Omega}(\max\{n^2,\sigma_p^{-2}K^2\bar{n}\|\mathbf{\mu}\|_2^2\})$.
        \item The size of training sample $\bar{n}$ and width of CNNs $m$ adhere to $\bar{n} = \Omega(\log (d/\delta),m=\Omega(\log d/\delta).$ All network models share the same initialization.
        \item The learning rate $\eta$ satisfies $\eta\le O(m\min \{\frac{1+\lambda_{min}(M)}{\|\mu\|_2^2+ \sigma_p^2d},\frac{\bar{n}\min_k M_{kk}}{\sigma_p^2d}\}$. The standard deviation of Gaussian initialization $\sigma_0$ is chosen such that $0 < \sigma_0\le \tilde{O}(1)\cdot \min\{(\sigma_p\sqrt{d})^{-1},\|\mu\|_2^{-1}\}$.
    \end{itemize}
\end{assumption}

These conditions are standard in feature learning analyses~\citep{cao2022benign,kou2023benign,huang2024understanding}. The dimension condition controls correlations among sample-specific noise vectors, while the sample-size and width conditions ensure the required concentration properties. The step-size condition keeps the gradient dynamics stable over the training horizon, and the initialization upper bound keeps the initial network responses sufficiently small.

\subsection{Coefficient dynamics}
\label{sec:coefficient-dynamics}
Under the two-patch model, each local gradient is a linear combination of the client's signal and training-noise vectors, while communication mixes these contributions across clients, as in~\Eqref{eq:DSGD}. The following lemma gives the resulting decomposition of each filter into shared initialization, signal, and noise components, together with the corresponding coefficient dynamics.
\begin{lemma}[Signal--noise decomposition]
\label{l4}
Under the same initialization and Assumptions~\ref{assump:mixing_matrix}. For every integer $t\ge 0$, $k\in[K]$, $j\in\{-1,+1\}$, and $r\in[m]$, the weights admit the decomposition
\begin{equation}
\label{eq:decomposition}
\begin{aligned}
\mathbf{w}_{k,j,r}^{(t)}
={}&\mathbf{w}_{j,r}^{(0)}
+j\sum_{k'=1}^{K}
\gamma_{k,k',j,r}^{(t)}
\frac{\boldsymbol{\mu}_{k'}}
     {\|\boldsymbol{\mu}_{k'}\|_2^2} +\sum_{k'=1}^{K}\sum_{i=1}^{n_{k'}}
\rho_{k,k',j,r,i}^{(t)}
\frac{\boldsymbol{\xi}_{k',i}}
     {\|\boldsymbol{\xi}_{k',i}\|_2^2},
\end{aligned}
\end{equation}
Furthermore, the coefficients satisfy
\begin{align}
\gamma_{k,k',j,r}^{(0)}
&=\rho_{k,k',j,r,i}^{(0)}=0,
\label{eq:coeff-init}
\\
\gamma_{k,k',j,r}^{(t+1)}
&=\sum_{l=1}^{K}M_{kl}\gamma_{l,k',j,r}^{(t)}
-\frac{\eta\|\boldsymbol{\mu}_{k'}\|_2^2}{\bar{n}m}
\mathbf{1}\{k'=k\}
\sum_{i=1}^{n_{k'}}
\ell_{k',i}^{\prime(t)}
\sigma'\!\bigl(
\langle
\mathbf{w}_{k',j,r}^{(t)},
y_{k',i}\boldsymbol{\mu}_{k'}
\rangle
\bigr),
\label{eq:gamma}
\\
\psi_{k,k',j,r,i}^{(t+1)}
&=\sum_{l=1}^{K}M_{kl}\psi_{l,k',j,r,i}^{(t)}
-\frac{\eta\|\boldsymbol{\xi}_{k',i}\|_2^2}{\bar{n}m}
\ell_{k',i}^{\prime(t)}
\sigma'\!\bigl(
\langle
\mathbf{w}_{k',j,r}^{(t)},
\boldsymbol{\xi}_{k',i}
\rangle
\bigr)
\mathbf{1}\{y_{k',i}=j\}\mathbf{1}\{k'=k\},
\label{eq:psi}
\\
\phi_{k,k',j,r,i}^{(t+1)}
&=\sum_{l=1}^{K}M_{kl}\phi_{l,k',j,r,i}^{(t)}
+\frac{\eta\|\boldsymbol{\xi}_{k',i}\|_2^2}{\bar{n}m}
\ell_{k',i}^{\prime(t)}
\sigma'\!\bigl(
\langle
\mathbf{w}_{k',j,r}^{(t)},
\boldsymbol{\xi}_{k',i}
\rangle
\bigr)
\mathbf{1}\{y_{k',i}=-j\}\mathbf{1}\{k'=k\}.
\label{eq:phi}
\end{align}
\text{where } $\psi_{k,k',j,r,i}^{(t)}
=\max\{\rho_{k,k',j,r,i}^{(t)},0\}$ \text{ and } $ \phi_{k,k',j,r,i}^{(t)}
=\min\{\rho_{k,k',j,r,i}^{(t)},0\}$.
\end{lemma}

We defer the proof to Appendix~\ref{appendix:sn_decomp}. In Lemma~\ref{l4}, $\gamma$ and $\rho$ track signal and training-noise contributions from source client $k'$ to receiving client $k$, respectively. \Eqref{eq:gamma}--\Eqref{eq:phi} show that local gradients introduce new contributions at their source, while mixing propagates existing contributions through the graph. We next quantify the resulting signal and noise accumulation. Table~\ref{tab:theorem-map} in the appendix summarizes the assumptions and scope of these two groups of results below.

\subsection{Early Feature Learning and Risk Certificates}

To characterize how communication shapes feature learning,
we track the cumulative influence of each source client on
a receiving client. For each client $k\in[K]$ and training
horizon $T\ge 1$, define
\begin{equation}
\label{eq:topo}
\begin{aligned}
\mathbf A_T
&= \sum_{t=0}^{T-1}\mathbf M^t,
&\qquad
\chi_k
&= \sum_{q=1}^K
\frac{\langle\boldsymbol\mu_k,\boldsymbol\mu_q\rangle}
{\|\boldsymbol\mu_k\|_2^2},\\
S_k(T)
&= \sum_{q=1}^K[\mathbf A_T]_{kq}
\frac{\langle\boldsymbol\mu_k,\boldsymbol\mu_q\rangle}
{\|\boldsymbol\mu_k\|_2^2},
&\qquad
Q_k(T)
&= \sum_{q=1}^K[\mathbf A_T]_{kq}^{\,2}.
\end{aligned}
\end{equation}
Here, $[\mathbf A_T]_{kq}$ captures the cumulative weight of
updates from client $q$ in client $k$'s model.
Under our signal geometry, $\chi_k$ counts the clients sharing
client $k$'s signal, and $S_k(T)$ sums their cumulative weights.
The squared row norm $Q_k(T)$ accounts for contributions from
all clients and controls the accumulation of training noise.

\begin{lemma}[Finite-time signal and noise scales]
\label{lem:finite-time-feature}
Under Assumptions~\ref{assump:mixing_matrix}
and~\ref{assumption}, let
\[
T_0 =
\left\lfloor
\frac{c_T m}{\eta}
\min\left\{
\frac{1}{\|\boldsymbol\mu\|_2^2},
\frac{\bar n}{\sigma_p^2 d}
\right\}
\right\rfloor,
\]
where $c_T>0$ is a sufficiently small universal constant.
With probability at least $1-\delta$, the following bounds
hold simultaneously for all $1\le T\le T_0$.

For each client $k\in[K]$ and branch $j\in\{-1,+1\}$,
a fixed set of $\Omega(m)$ initially aligned filters satisfies
\[
j\left\langle
\mathbf w_{k,j,r}^{(T)}-\mathbf w_{j,r}^{(0)},
\boldsymbol\mu_k
\right\rangle
=
\Theta\!\left(
\frac{\eta\|\boldsymbol\mu\|_2^2}{m}S_k(T)
\right).
\]
Moreover, for every client and every filter,
\[
\|\mathbf H\mathbf w_{k,j,r}^{(T)}\|_2^2
=
O\!\left(
\sigma_0^2d+
\frac{\eta^2\sigma_p^2d}{\bar n m^2}Q_k(T)
\right).
\]
The training logits remain $O(1)$ throughout this interval.
\end{lemma}

The proof appears in Appendix~\ref{appendix:lemma-finite}. Lemma~\ref{lem:finite-time-feature} shows that contributions from clients sharing the same signal accumulate through $S_k(T)$, whereas the near-orthogonality of training-noise vectors yields an energy bound involving $Q_k(T)$. This energy bound controls the network's response to fresh test noise. Comparing this response with the learned signal, while accounting for initialization, gives the following sufficient condition for small client-level test error.

\begin{theorem}[Early generalization]
\label{thm:early-risk}
Under the conditions of Lemma~\ref{lem:finite-time-feature}, let $L=\log(2mnK/\delta)$. On the same event, the following holds simultaneously for every client $k\in[K]$ and time $1\le T\le T_0$. If 
\begin{equation}
\label{eq:early-init}
\sigma_0\mu\sqrt L
\le c_{\rm init}\frac{\eta\|\mu\|_2^2}{m}S_k(T),
\qquad
\sigma_0^2d
\le \frac{\eta^2\sigma_p^2d}{\bar{n} m^2}Q_k(T),
\end{equation}
and
\[
\frac{\bar{n}\|\mu\|_2^4}{\sigma_p^4d}
\frac{S_k(T)^2}{Q_k(T)}
\ge C,
\]
Then
\begin{equation}
\label{eq:early-pure}
\mathcal{R}_k(\mathbf{W}_k^{(T)})
\le
\exp\!\left[
-c\frac{\bar{n}\|\mu\|_2^4}{\sigma_p^4d}
\frac{S_k(T)^2}{Q_k(T)}
\right].
\end{equation}
Here $c_{\rm init}>0$ is a sufficiently small universal constant and $C>0$ is a sufficiently large universal constant.
\end{theorem}
Theorem~\ref{thm:early-risk} separates the statistical signal-to-noise factor $\bar{n}\mu^4/(\sigma_p^4d)$ from the communication-dependent ratio $S_k(T)^2/Q_k(T)$. The following corollary illustrates how communication topology
and signal placement affect the ratio $S_k(T)^2/Q_k(T)$.

\begin{proposition}[Spectral characterization]
\label{prop:topology}
Under the stated signal geometry, let $\mathbf M$ be a fixed mixing matrix satisfying Assumption~\ref{assump:mixing_matrix}. For every client $k\in[K]$ and integer $T\ge1$,
\begin{equation}
\label{eq:spectral-signal}
\left|S_k(T)-\frac{T\chi_k}{K}\right|
\le
\frac{1-\lambda_2^T}{1-\lambda_2}
\sqrt{\chi_k(1-\chi_k/K)}.
\end{equation}
Moreover,
\begin{equation}
\label{eq:ratio-limit}
\lim_{T\to\infty}\frac{S_k(T)^2}{Q_k(T)}
=\frac{\chi_k^2}{K}.
\end{equation}
\end{proposition}

The limit depends only on aggregate signal similarity, but the finite-time factor can distinguish signal placements with the same $\chi_k$ on the same graph. The following example makes this distinction explicit.

\noindent {\bf Signal placement on a fixed graph.}
The asymptotic ratio depends only on $\chi_k$, whereas finite-time exposure also depends on placement.
For the lazy four-cycle $M=\frac12 I+\frac14\operatorname{Adj}(C_4)$ and orthogonal equal-norm signals $a,b$, the assignments $(a,a,b,b)$ and $(a,b,a,b)$ have the same $\chi_k=2$
and $Q_1(2)$, but yield $S_1(2)^2/Q_1(2)=49/38$ and $18/19$, respectively. Only the adjacent same-type client can contribute to node~1 by $T=2$.

\subsection{Fitting and risk at a common iterate}
Moving beyond early feature learning, we establish convergence of the average empirical loss and characterize client-level test error at a common fitted iterate.

\begin{assumption}[Initialization for fitting]
\label{assump:fitting-initialization}
In addition to the common assumptions, the initialization scale
satisfies
\begin{equation}
\sigma_0
=
\widetilde{\Omega}\!\left(\frac{n}{\sigma_p d}\right).
\end{equation}
\end{assumption}

This initialization condition also appears in \citet{cao2022benign,huang2024understanding} and is compatible with the upper bound in Assumption~\ref{assumption} under our dimension condition; see Appendix~\ref{sec:proof-scales} for explicit logarithmic factors.

\begin{theorem}[Training convergence]
\label{thm:training_convergence}
Under Assumptions~\ref{assump:mixing_matrix} and~\ref{assumption}, suppose that
condition~\ref{assump:fitting-initialization} holds. Fix $\epsilon\in(0,1)$ and let $T_1= \Theta(Km\bar n/(\eta\sigma_p^2d))$. There exists the $T_\epsilon=\widetilde{O}(mK^2\bar n/(\eta\epsilon\sigma_p^2d))$ such that, with probability at least $1-\delta$, some integer $t_*\in[T_1,T_\epsilon)$ satisfies
\[
L_S(\mathbf W^{(t_*)})\le\epsilon.
\]
\end{theorem}

Theorem~\ref{thm:training_convergence} guarantees small average empirical loss at a common iterate. The following theorem characterizes the client-level test error at this same iterate by comparing the learned signal with the response to fresh test noise.

\begin{theorem}[Generalization at a fitted iterate]
\label{thm:fitted}
Under the assumptions of Theorem~\ref{thm:training_convergence}, with probability at least $1-\delta$, there exists a common iterate $t_*\in[T_1,T_\epsilon)$ satisfying $L_S(\mathbf{W}^{(t_*)})\le\epsilon$ such that the following hold simultaneously for every client $k\in[K]$.
\begin{itemize}
\item \textbf{Sufficient signal for small test error.}
Suppose additionally that $\eta = O\left(\frac{\bar{n} m(1-\lambda_2)}{\sigma_p^2d}\right)$. For any $\zeta\in(0,1)$, if
\begin{equation}
\label{eq:fitted-high}
\frac{\bar{n}\chi_k\|\mu\|_2^2}{\sigma_p^2d}
=\tilde{\Omega}\!\left[
\left(
\sigma_0\|\mu\|_2+\sigma_0\sigma_p\sqrt d+\sqrt{\frac nd}
\right)
\sqrt{\log\frac{2}{\zeta}}
\right],
\end{equation}
then $\mathcal{R}_k(\mathbf{W}_k^{(t_*)})\le\zeta$.

\item \textbf{Insufficient signal and constant test error.}
If $\bar{n}\chi_k\|\mu\|_2^4/(\sigma_p^4d)\le c_0$, then $\mathcal{R}_k(\mathbf{W}_k^{(t_*)})\ge c_*$,
where $c_0>0$ is a sufficiently small universal constant and $c_*>0$ is universal.
\end{itemize}
\end{theorem}

Theorem~\ref{thm:fitted} distinguishes fitting the training data from learning predictive features. Under the stated signal geometry, $\bar n\chi_k$ counts the training examples sharing client $k$'s signal, whereas the noise bound involves all $n$ training examples. For fixed sample sizes and signal strength, greater cross-client similarity therefore strengthens the useful-signal term in \Eqref{eq:fitted-high} without enlarging its sample size-dependent noise term. The initialization terms remain relevant because test predictions depend on the full learned weights, not only on their increments.

Conditioning on $\eta$ links communication speed to the local learning rate. A smaller spectral gap requires a smaller step size for the stated upper guarantee, allowing shared signals to propagate over the corresponding learning timescale. The constant-error conclusion reveals that the average empirical loss can be small while a client's test error remains bounded away from zero. Thus, successful fitting alone does not ensure that a sufficient predictive signal has been learned relative to the response to fresh noise.

\subsection{Periodic Local Updates}
\label{sec:periodic}

We next examine how communication frequency affects signal acquisition and noise accumulation. The same propagation argument accommodates multiple local updates between communications. Fix integers $x\ge0$ and $y\ge1$. Each period consists of $x$ local-only updates followed by $y$ updates with communication, implemented by setting $\mathbf{M}_t=I$ and $\mathbf{M}_t=\mathbf{M}$, respectively:
\begin{equation}
\label{eq:periodic-update}
\mathbf{W}_k^{(t+1)}
=
\sum_{l=1}^K(\mathbf{M}_t)_{kl}\mathbf{W}_l^{(t)}
-\eta\nabla L_{\mathcal{S}_k}(\mathbf{W}_k^{(t)}).
\end{equation}
Every iteration evaluates a full local gradient; only the last $y$ iterations of each period communicate. Thus $x=0,y=1$ recovers~\Eqref{eq:DSGD}. The coefficient recursions retain their form (Equation~\ref{eq:gamma}--\ref{eq:phi}), with $\mathbf{M}$ replaced by $\mathbf{M}_t$. Accordingly, the accumulated propagation matrix becomes
\begin{equation}
\label{eq:periodic-transport}
\mathbf A_T
=
\sum_{s=0}^{T-1}
\mathbf{M}_{T-1}\cdots\mathbf{M}_{s+1},
\end{equation}
where an empty product is $I$. Equivalently, $\mathbf A_{t+1}=\mathbf{M}_t\mathbf A_t+I$ with $\mathbf A_0=0$. The product excludes $\mathbf{M}_s$ because the gradient generated at step $s$ is applied locally and propagates only in subsequent iterations.
We use the definitions of $S_k(T)$ and $Q_k(T)$ in \Eqref{eq:topo} and $\mathbf A_T$ above.

Theorem~\ref{thm:early-risk} relates early test error to the ratio $S_k(T)^2/Q_k(T)$. The following proposition quantifies how the communication schedule changes these quantities and gives a sufficient local-update budget for retaining the well-mixed scale
$\chi_k^2/K$.

\begin{proposition}[Communication frequency and early generalization]
\label{prop:periodic}
Let $\mathbf{M}$ satisfy Assumption~\ref{assump:mixing_matrix}. Under their respective assumptions, the feature bounds in Lemma~\ref{lem:finite-time-feature} and the risk bound in Theorem~\ref{thm:early-risk} remain valid for \Eqref{eq:periodic-update}, with the same early window $T_0$ and with $S_k(T),Q_k(T)$ computed from \Eqref{eq:periodic-transport}. 

In particular, consider $y=1$ and an integer $1\le T\le T_0$. If
\begin{equation}
\label{eq:periodic-budget}
x+1
\le
\frac{(1-\lambda_2)T\sqrt{\chi_k}}{2K},
\end{equation}
then
\begin{equation}
\label{eq:periodic-ratio}
\frac{S_k(T)^2}{Q_k(T)}
\ge \frac{\chi_k^2}{8K}.
\end{equation}
Under the initialization and signal-strength conditions of Theorem~\ref{thm:early-risk}, this yields
\begin{equation}
\label{eq:periodic-risk}
\mathcal{R}_k(\mathbf{W}_k^{(T)})
\le
\exp\!\left[
-c\frac{\bar{n}\|\mu\|^4}{\sigma_p^4d}
\frac{\chi_k^2}{K}
\right],
\end{equation}
where $c>0$ is universal.
\end{proposition}
Condition~\Eqref{eq:periodic-budget} provides a sufficient local-update budget to retain the well-mixed scale of $S_k(T)^2/Q_k(T)$. At a horizon $T$, a larger spectral gap permits a longer interval within this guarantee. For intervals exceeding this budget, the proposition no longer ensures this well-mixed scale.

Communication frequency plays a different role in the fitting analysis. Under the fitting assumptions, the training guarantee and the constant-test-error lower bound remain of order $T_\epsilon$, without an additional factor depending on $x$ or $y$.
Hence, infrequent communication can still allow for fitting through local noise memorization, even when the early cross-client generalization guarantee is unavailable. Consistent with this distinction, our periodic experiments do not show a universal monotonic dependence of test error on the communication interval; the effect also depends on client placement and the evaluation distribution. We provide detailed proofs and experiments in Appendix~\ref{sec:periodic-proofs} and \ref{sec:experiment-appendix}.

\subsection{Technical Challenges and Proof Overview}
\label{sec:technical_challenges}

We now outline the main ideas underlying the preceding results.
As the extension to periodic local updates illustrates, the
communication schedule determines how much each local gradient
contributes to the model of a receiving client. The magnitude
of each gradient, however, depends on the local model at its
source, which itself evolves through previous gradient updates
and communication. Our analysis must therefore jointly track
the propagation of learned features and the evolution of local
training dynamics.

Building on the signal--noise framework of
\citet{cao2022benign,kou2023benign,huang2024understanding},
we highlight three technical challenges that arise when
extending the federated analysis of
\citet{huang2024understanding} to decentralized training.

\paragraph{Nonuniform signal and noise propagation.}
Under decentralized mixing, aggregation weights depend on
the source, receiver, and update time.
Lemma~\ref{lem:finite-time-feature} explicitly retains these
weights to characterize signal accumulation through $S_k(T)$
and employs a Gram-matrix estimate to bound the accumulated
noise energy in terms of $Q_k(T)$.

\paragraph{Source--receiver mismatch.}
A large coefficient at a receiver need not imply a small
loss derivative at the source, complicating the coefficient
induction.
Lemma~\ref{lem:stage2_induction} addresses this mismatch by
tracking the historical maximum across receivers.
Since mixing cannot increase this maximum, under our step-size
condition, a source creating a new maximum must already have
a coefficient close to it, allowing the source margin to
control further growth.

\paragraph{Descent without synchronization.}
Gradients evaluated at different local models complicate
the descent analysis.
Lemma~\ref{lemma:lyapunov_decrease} establishes a descent
inequality for the average of local distance potentials
by completing the square in each eigenmode of $M$,
thereby jointly controlling mixing and local gradient updates.

\section{Experiments}
\label{sec:experiments}
\paragraph{Experimental setup.}
Our synthetic experiments follow the two-patch model in Section~\ref{sec:setup} and train the two-layer ReLU CNN using decentralized gradient descent. We examine how graph structure, client placement, and signal strength affect the measured signal and noise dynamics and own-type test error. Within each comparison, we share the initial weights and the randomness used to generate client data; we report results over five seeds. We also examine client placement on binary Rotated MNIST and multiclass Digits-5. Appendix~\ref{sec:experiment-appendix} provides the experimental settings, additional measurements, and extended training results. 

\subsection{Signals and Training Noise}
We separately examine signal exposure $S_k(T)$ and noise accumulation $Q_k(T)$, and then relate their combined factor $\mathcal G_k(T)=S_k(T)^2/Q_k(T)$ to own-type generalization.

\begin{figure}[!htbp]
\centering
\includegraphics[width=0.85\linewidth]{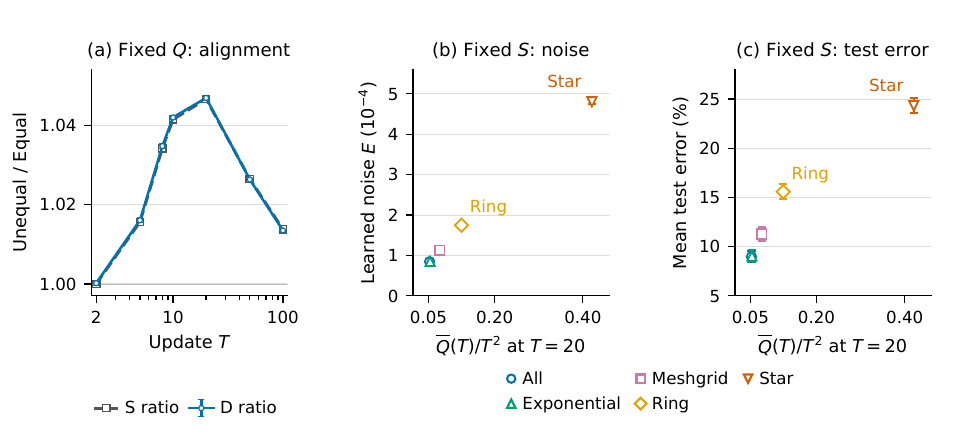}
\caption{\textbf{Testing the two graph quantities separately.}
(a) Fixed graph and $Q$: $S$ and signal ratios, Unequal-block / Equal-block.
(b,c) Fixed $S=T$: noise energy and test error across all five IID graphs at $T=20$. $D$: good-filter signal increment; $E$: noise-subspace increment energy. }
\label{fig:mechanism-v2}
\end{figure}

\noindent {\bf Fixed $Q$: multi-hop signal exposure.}
We first isolate the role of $S_k(T)$. On the same ring, we construct two signal layouts with identical type counts, graph spectrum, $Q$, and matched one-hop same-type-neighbor statistics, but different multi-hop exposure. Specifically, \emph{Equal-block} (\texttt{AAABBBAAABBB}) consists of four equal-length blocks, whereas \emph{Unequal-block} (\texttt{AAAABBBBAABB}) uses block lengths $(4,4,2,2)$. This leaves the predicted signal exposure $S$ as the main variable in Figure~\ref{fig:mechanism-v2}(a); the layout with larger $S$ also exhibits a larger learned signal increment, while the learned noise energy remains essentially unchanged. This supports the role of $S_k(T)$ in capturing signal acquisition that is not explained by graph-only or one-hop statistics.

\noindent {\bf  Fixed $S$: topology-dependent noise accumulation.}
We next isolate the role of $Q_k(T)$ by assigning the same signal to every client. In this setting, $S_k(T)=T$ for every topology, while $Q_k(T)$ still depends on how concentrated the cumulative communication weights are. As shown in Figure~\ref{fig:mechanism-v2}(b,c), topologies with larger $Q$ exhibit greater learned noise energy, whereas the learned signal remains similar. The corresponding early test errors follow the same qualitative trend, supporting the role of $Q_k(T)$ in finite-time noise accumulation. These differences become smaller later in training.

\subsection{Connecting signal and noise scales to generalization}
We use $K=16$ clients with two orthogonal signal types on a lazy ring. For Table~\ref{tab:generalization-factors}, communication occurs every step ($h=1$), and we evaluate at $T=32$. Table~\ref{tab:generalization-factors} compares client placements at fixed signal strength and signal strengths within each fixed layout. Here $\overline{\mathcal G}=K^{-1}\sum_k S_k(T)^2/Q_k(T)$.

\noindent {\bf Communication-dependent factor.}
We first fix the statistical factor at $1$ and rearrange the signal types on the ring. The graph and $Q_k(T)$ remain unchanged, while $\overline{\mathcal G}$ increases from Alternating through Random to Clustered. Own-type error decreases in the same order, from $18.09\%$ to $14.43\%$ to $9.38\%$. This comparison links the placement-dependent signal exposure to early client-level performance.

\noindent {\bf Statistical factor.}
We then vary the signal strength while fixing the topology, client placement, and communication schedule, so that $S_k(T)^2/Q_k(T)$ is unchanged within each layout. Table~\ref{tab:generalization-factors}(b) shows that increasing the statistical factor $\bar n\|\mu\|^4/(\sigma_p^4d)$ substantially reduces own-type test error for both Clustered and Alternating layouts. These results are consistent with the statistical factor in our generalization bound. Together with the communication-dependent intervention, they support the joint role of statistical signal strength and communication-dependent signal-to-noise accumulation in generalization.

\begin{table}[ht]
\centering
\footnotesize\setlength{\tabcolsep}{2pt}
\begin{minipage}[t]{0.49\linewidth}
\vspace{-0.1in}\centering
\textbf{(a) Communication-dependent factor}\\[2pt]
\begin{tabular}{lcc}
\toprule
Layout & $\overline{\mathcal G}$ & Own Error (\%) \\
\midrule
Alternating & 2.350 & 18.09\fs{1.04} \\
Random & 3.384\fs{0.705} & 14.43\fs{2.13} \\
Clustered & 5.009 & 9.38\fs{0.84} \\
\bottomrule
\end{tabular}
\end{minipage}
\hfill
\begin{minipage}[t]{0.49\linewidth}
\vspace{-0.1in}\centering
\textbf{(b) Statistical factor}\\[2pt]
\begin{tabular}{rcc}
\toprule
Factor & Clustered & Alternating \\
\midrule
0.1 & 33.93\fs{0.77} & 39.01\fs{1.12} \\
1 & 9.38\fs{0.84} & 18.09\fs{1.04} \\
10 & 0.018\fs{0.008} & 0.239\fs{0.051} \\
\bottomrule
\end{tabular}
\end{minipage}
\caption{Two complementary interventions on early generalization. Left: the ring layouts vary $\overline{\mathcal G}$ while keeping the data scale fixed. Right: the statistical factor $\bar n\|\mu\|^4/(\sigma_p^4 d)$ is varied while the ring topology and communication schedule are fixed.}
\label{tab:generalization-factors}
\end{table}

\noindent{\bf Client-level performance on real data.}
We examine how client placement affects own-domain performance on binary rotated MNIST. On the same ring, clustering clients with the same rotation yields a lower mean own-domain error than alternating the two rotations when communication occurs every $h=16$ updates ($0.218\%$ versus $0.300\%$). The difference is much smaller when clients communicate every update ($h=1$). This qualitative result suggests that placement has a more visible effect on client-level performance when communication is less frequent. We report full results for other evaluation distributions in Appendix~\ref{sec:experiment-appendix}.

\noindent {\bf Additional experiments.}
Appendix~\ref {sec:experiment-appendix} reports complete experimental settings, training trajectories, additional topology and placement comparisons, communication-interval studies, initialization controls, and real-data results.

\section{Conclusion}
 We analyze decentralized gradient descent for a two-layer ReLU CNN through feature learning. Our finite-time generalization bounds identify distinct roles for signal exposure $S_k(T)$ and noise accumulation $Q_k(T)$, capturing signal-placement effects beyond graph spectra and aggregate signal similarity. At a common iterate with small average empirical loss, we give sufficient conditions for small client-level test error and identify a weak-signal regime in which test error remains constant. Extending the analysis to periodic local updates, we identify a sufficient local-update budget for preserving the well-mixed scale of the early generalization bound. Controlled synthetic experiments support these learning mechanisms, and real-data experiments illustrate placement-dependent performance on a fixed communication graph. Together, these results show that understanding the learning effects of communication requires considering not only mixing speed, but also which predictive signals reach each client and how sample-specific noise accumulates.

\subsection*{AI use statement}
We used AI to organize and edit the manuscript, check notation and proof dependencies, and assist with mathematical derivations.

\subsection*{Acknowledgments}
We thank the anonymous reviewers for their constructive feedback
and insightful suggestions, which helped improve the clarity
and presentation of this paper. Di Wang is supported in part by the funding BAS/1/1689-01-01,RGC/3/7125-01-01, FCC/1/5940-20-05, FCC/1/5940-06-02, and King Abdullah University of Science and Technology (KAUST) – Center of Excellence for Generative AI, under award number 5940 and a gift from Google.

\bibliography{iclr2027_conference}
\bibliographystyle{iclr2027_conference}

\newpage
\appendix
\section{Proofs for decentralized gradient descent}
The argument separates the finite-time feature growth from the additive activation control needed to fit the training data. All probabilities below concern the training data and initialization. 

\subsection{Notation and parameter conventions}
\label{sec:proof-scales}
Throughout the appendix, $n=K\bar n$, $\mu=\|\boldsymbol\mu_k\|_2$, and $c,C>0$ denote universal constants that may change between displays. We use the single concentration factor $L=\log(2mnK/\delta)$.

We write down the parameters explicitly,
\begin{align*}
d&\ge C\max\left\{n^2L^2,\frac{Kn\mu^2}{\sigma_p^2}\right\},
\quad \bar n,m\ge C\log(d/\delta),\quad
\sigma_0\le\frac{c}{\sqrt L}
\min\{\mu^{-1},(\sigma_p\sqrt d)^{-1}\},
\end{align*}
and the following sufficient version of the step-size condition:
\begin{equation}
\label{eq:proof-step}
0<\eta\le c_\eta m\min\left\{
\frac{1+\lambda_{\min}(\mathbf M)}{\mu^2+2\sigma_p^2d},
\frac{\bar n\min_kM_{kk}}{\sigma_p^2d}\right\}.
\end{equation}
Here $c_\eta$ is a sufficiently small universal constant, chosen so that $c_\eta\le c_T/8$, where $c_T$ specifies the Stage~1 horizons below. In particular, $c_\eta\le1/48$ gives the two inequalities used in the later descent and gate arguments:
\begin{equation}
\label{eq:descent-gate-step}
\eta\le\frac{m}{4(\mu^2+2\sigma_p^2d)},\qquad
\frac{2\eta\sigma_p^2d}{\bar n m}\le\min_kM_{kk}.
\end{equation}

\subsection{Signal-noise decomposition}
\label{appendix:sn_decomp}
\begin{lemma}[Restatement of Lemma~\ref{l4}]
\label{appendix:l4}
Under the shared initialization and communication assumptions, for every $t\ge 0$, $k\in[K]$, $j\in\{-1,+1\}$, and $r\in[m]$, the weights admit the decomposition
\begin{equation}
\begin{aligned}
\mathbf{w}_{k,j,r}^{(t)}
={}&\mathbf{w}_{j,r}^{(0)}
+j\sum_{k'=1}^{K}
\gamma_{k,k',j,r}^{(t)}
\frac{\boldsymbol{\mu}_{k'}}
     {\|\boldsymbol{\mu}_{k'}\|_2^2}+\sum_{k'=1}^{K}\sum_{i=1}^{n_{k'}}
\rho_{k,k',j,r,i}^{(t)}
\frac{\boldsymbol{\xi}_{k',i}}
     {\|\boldsymbol{\xi}_{k',i}\|_2^2},
\end{aligned}
\end{equation}
The coefficients are initialized at zero. We define the positive and negative parts
\[
\psi_{k,k',j,r,i}^{(t)}
=\max\{\rho_{k,k',j,r,i}^{(t)},0\},\qquad
\phi_{k,k',j,r,i}^{(t)}
=\min\{\rho_{k,k',j,r,i}^{(t)},0\},
\]
and write
\[
\Psi_{k,k',i}^{(t)}
:=\max_{j,r}|\rho_{k,k',j,r,i}^{(t)}|
=\max_{j,r}\{\psi_{k,k',j,r,i}^{(t)},-\phi_{k,k',j,r,i}^{(t)}\}.
\]
The coefficients satisfy
\begin{align*}
\gamma_{k,k',j,r}^{(t+1)}
={}&\sum_{l=1}^{K}M_{kl}\gamma_{l,k',j,r}^{(t)}-\frac{\eta\|\boldsymbol{\mu}_{k'}\|_2^2}{n_{k'}m}
\mathbf{1}\{k'=k\}
\sum_{i=1}^{n_{k'}}
\ell_{k',i}^{\prime(t)}
\sigma'\!\left(
\left\langle
\mathbf{w}_{k',j,r}^{(t)},
y_{k',i}\boldsymbol{\mu}_{k'}
\right\rangle
\right),\\ 
\psi_{k,k',j,r,i}^{(t+1)}
={}&\sum_{l=1}^{K}M_{kl}\psi_{l,k',j,r,i}^{(t)}-\frac{\eta\|\boldsymbol{\xi}_{k',i}\|_2^2}{n_{k'}m}
\ell_{k',i}^{\prime(t)}
\sigma'\!\left(
\left\langle
\mathbf{w}_{k',j,r}^{(t)},
\boldsymbol{\xi}_{k',i}
\right\rangle
\right)
\mathbf{1}\{y_{k',i}=j\}\mathbf{1}\{k'=k\},\\
\phi_{k,k',j,r,i}^{(t+1)}
={}&\sum_{l=1}^{K}M_{kl}\phi_{l,k',j,r,i}^{(t)}+\frac{\eta\|\boldsymbol{\xi}_{k',i}\|_2^2}{n_{k'}m}
\ell_{k',i}^{\prime(t)}
\sigma'\!\left(
\left\langle
\mathbf{w}_{k',j,r}^{(t)},
\boldsymbol{\xi}_{k',i}
\right\rangle
\right)
\mathbf{1}\{y_{k',i}=-j\}\mathbf{1}\{k'=k\}.\
\end{align*}
\end{lemma}

\begin{proof}
    The decomposition holds at $t=0$ by shared initialization. Suppose it holds at time $t$; we proceed to the next deductive step.
    
    According to Equation~\ref{eq:DSGD}, the local update is
    \begin{equation}
        \begin{aligned}
            \mathbf{w}_{k, j, r}^{(t+1)} &= \sum_{l=1}^{K}M_{kl} \mathbf{w}_{l, j, r}^{(t)}-\eta \nabla_{\mathbf{w}_{k, j, r}} L_{S_k}(\mathbf{W}_k^{(t)}) \\
            & = \sum_{l=1}^{K}M_{kl} \mathbf{w}_{l, j, r}^{(t)} - \frac{\eta}{n_k m} \sum_{i=1}^{n_k} \ell_{k, i}^{\prime(t)} \sigma^{\prime}(\langle\mathbf{w}_{k, j, r}^{(t)}, \boldsymbol{\xi}_{k, i}\rangle) j y_{k, i} \boldsymbol{\xi}_{k, i}-\frac{\eta}{n_k m} \sum_{i=1}^{n_k} \ell_{k, i}^{\prime(t)} \sigma^{\prime}(\langle\mathbf{w}_{k, j, r}^{(t)}, y_{k, i} \cdot \boldsymbol{\mu}_k\rangle) j \boldsymbol{\mu}_k\\
            & = \sum_{l=1}^{K}M_{kl} (\mathbf{w}_{j, r}^{(0)}+\sum_{k^{\prime}=1}^K j\gamma_{l, k^{\prime}, j, r}^{(t)}\|\boldsymbol{\mu}_{k^{\prime}}\|_2^{-2} \boldsymbol{\mu}_{k^{\prime}}+\sum_{i=1}^{n_{k^{\prime}}} \rho_{l, k^{\prime}, j, r, i}^{(t)}\|\boldsymbol{\xi}_{k^{\prime}, i}\|_2^{-2} \boldsymbol{\xi}_{k^{\prime}, i})\\
            & \quad - \frac{\eta}{n_k m} \sum_{i=1}^{n_k} \ell_{k, i}^{\prime(t)} \sigma^{\prime}(\langle\mathbf{w}_{k, j, r}^{(t)}, \boldsymbol{\xi}_{k, i}\rangle) j y_{k, i} \boldsymbol{\xi}_{k, i}-\frac{\eta}{n_k m} \sum_{i=1}^{n_k} \ell_{k, i}^{\prime(t)} \sigma^{\prime}(\langle\mathbf{w}_{k, j, r}^{(t)}, y_{k, i} \cdot \boldsymbol{\mu}_k\rangle) j \boldsymbol{\mu}_k \\
            & = \mathbf{w}_{j, r}^{(0)}+ \sum_{k^{\prime}=1}^K(j\gamma_{k, k^{\prime}, j, r}^{(t+1)}\|\boldsymbol{\mu}_{k^{\prime}}\|_2^{-2} \boldsymbol{\mu}_{k^{\prime}}+\sum_{i=1}^{n_{k^{\prime}}} \rho_{k, k^{\prime}, j, r, i}^{(t+1)}\|\boldsymbol{\xi}_{k^{\prime}, i}\|_2^{-2} \boldsymbol{\xi}_{k^{\prime}, i}),
        \end{aligned}
    \end{equation}
    where the final equality takes the property of $M$ and the coefficients can be expressed as
    \begin{align}
    \gamma_{k,k',j,r}^{(t+1)}
    ={}&\sum_{l=1}^{K}M_{kl}\gamma_{l,k',j,r}^{(t)}
    \notag-\frac{\eta\|\boldsymbol{\mu}_{k'}\|_2^2}{n_{k'}m}
    \mathbf{1}\{k'=k\}
    \sum_{i=1}^{n_{k'}}
    \ell_{k',i}^{\prime(t)}
    \sigma'\!\left(
    \left\langle
    \mathbf{w}_{k',j,r}^{(t)},
    y_{k',i}\boldsymbol{\mu}_{k'}
    \right\rangle
    \right),\\ 
    \psi_{k,k',j,r,i}^{(t+1)}
    ={}&\sum_{l=1}^{K}M_{kl}\psi_{l,k',j,r,i}^{(t)}
    \notag-\frac{\eta\|\boldsymbol{\xi}_{k',i}\|_2^2}{n_{k'}m}
    \ell_{k',i}^{\prime(t)}
    \sigma'\!\left(
    \left\langle
    \mathbf{w}_{k',j,r}^{(t)},
    \boldsymbol{\xi}_{k',i}
    \right\rangle
    \right)
    \mathbf{1}\{y_{k',i}=j\}\mathbf{1}\{k'=k\},\\
    \phi_{k,k',j,r,i}^{(t+1)}
    ={}&\sum_{l=1}^{K}M_{kl}\phi_{l,k',j,r,i}^{(t)}
    \notag+\frac{\eta\|\boldsymbol{\xi}_{k',i}\|_2^2}{n_{k'}m}
    \ell_{k',i}^{\prime(t)}
    \sigma'\!\left(
    \left\langle
    \mathbf{w}_{k',j,r}^{(t)},
    \boldsymbol{\xi}_{k',i}
    \right\rangle
    \right)
    \mathbf{1}\{y_{k',i}=-j\}\mathbf{1}\{k'=k\}.
    \end{align}
\end{proof}

\subsection{Finite-time Feature Learning}
\label{appendix:stage1}
We use three bounds repeatedly in this proof. $\beta_\mu$ and $\beta_\xi$ control the initial signal and noise projections, and $\kappa$ controls the interaction between two distinct training noise vectors. Their values are
\[
\beta_\mu=C\sigma_0\mu\sqrt L,\quad
\beta_\xi=C\sigma_0\sigma_p\sqrt{dL},\quad
\kappa=C\sqrt{L/d}.
\]
We choose the initialization upper bound small enough that $\beta_\mu+\beta_\xi\le1/16$. The filter sets below select an initial positive margin on a signal or a noise vector,
\[
\mathcal R_{k,j}^{\mu}
=\{r:j\langle\mathbf w_{j,r}^{(0)},\boldsymbol\mu_k\rangle
\ge\sigma_0\mu/4\},\quad
\mathcal R_{k,i}^{\xi}
=\{r:\langle\mathbf w_{y_{k,i},r}^{(0)},\boldsymbol\xi_{k,i}\rangle
\ge\sigma_0\|\boldsymbol\xi_{k,i}\|_2/4\}.
\]

\begin{lemma}[Noise geometry]\label{l2}
Under the dimension assumption, with probability at least $1-\delta/4$,
\begin{align*}
\frac{\sigma_p^2d}{4}
\le\|\boldsymbol\xi_{k,i}\|_2^2\le&2\sigma_p^2d,\\
\frac{|\langle\boldsymbol\xi_{k,i},\boldsymbol\xi_{k',i'}\rangle|}
{\|\boldsymbol\xi_{k',i'}\|_2^2}
&\le\kappa,\quad(k,i)\ne(k',i').
\end{align*}
The Gram matrix of the normalized noise vectors has all eigenvalues in $[3/4,5/4]$.
\end{lemma}

\begin{proof}
    Let $r_H=\operatorname{rank}(\mathbf H)$. Since $\mathbf H$ is the orthogonal projector onto the complement of the signal subspace, the data model gives
    \[
    \frac d2\le r_H\le d,
    \qquad
    \boldsymbol\xi_{k,i}=\sigma_p\mathbf H\mathbf g_{k,i},
    \quad
    \mathbf g_{k,i}\sim\mathcal N(0,\mathbf I_d).
    \]
    Thus, after an orthogonal change of coordinates,
    \[
    Z=\frac{\|\boldsymbol\xi_{k,i}\|_2^2}{\sigma_p^2}
    \sim\chi^2_{r_H}.
    \]
    Because $r_H\ge d/2$ and $r_H\le d$,
    \[
    \{Z<d/4\}\subseteq\{Z<r_H/2\},
    \qquad
    \{Z>2d\}\subseteq\{Z>2r_H\},
    \]
    and
    \[
    \mathbb P\{Z\le r/2\}\le e^{-r/16},
    \qquad
    \mathbb P\{Z\ge2r\}\le e^{-r/8}.
    \]
    Consequently, for each $(k,i)$,
    \[
    \mathbb P\left\{
    \|\boldsymbol\xi_{k,i}\|_2^2\notin
    \left[\frac{\sigma_p^2d}{4},2\sigma_p^2d\right]
    \right\}
    \le e^{-d/32}+e^{-d/16}.
    \]
    There are $n=K\bar n$ noise vectors. The dimension and sample-size conditions imply $d\ge C L$, so, after increasing the universal constant in the dimension assumption, a union bound gives an event $\mathcal E_{\rm norm}$ with
    \[
    \mathbb P(\mathcal E_{\rm norm}^c)\le\delta/8
    \]
    on which all the displayed norm bounds hold simultaneously.
    
    We next control the correlations. Fix two distinct observations $a=(k,i)$ and $b=(k',i')$. Conditional on $\boldsymbol\xi_b$, independence of the Gaussian noise patches and $\mathbf H\boldsymbol\xi_b=\boldsymbol\xi_b$ give
    \[
    \frac{\langle\boldsymbol\xi_a,\boldsymbol\xi_b\rangle}
    {\sigma_p\|\boldsymbol\xi_b\|_2}
    \sim\mathcal N(0,1).
    \]
    On $\mathcal E_{\rm norm}$, $\|\boldsymbol\xi_b\|_2\ge\sigma_p\sqrt d/2$. Therefore conditioning only on $\boldsymbol\xi_b$ gives
    \begin{align*}
    \mathbb P\left\{
    \frac{|\langle\boldsymbol\xi_a,\boldsymbol\xi_b\rangle|}
    {\|\boldsymbol\xi_b\|_2^2}>\kappa
    \ \middle|\ \boldsymbol\xi_b\right\}
    &=\mathbb P\left\{|Z|>
    \frac{\kappa\|\boldsymbol\xi_b\|_2}{\sigma_p}
    \right\}\\
    &\le2\exp\left(-\frac{\kappa^2d}{8}\right),
    \qquad Z\sim\mathcal N(0,1).
    \end{align*}
    Equivalently, after averaging over $\boldsymbol\xi_b$,
    \[
    \mathbb P\left(\left\{
    \frac{|\langle\boldsymbol\xi_a,\boldsymbol\xi_b\rangle|}
    {\|\boldsymbol\xi_b\|_2^2}>\kappa\right\}
    \cap\left\{\|\boldsymbol\xi_b\|_2\ge\frac{\sigma_p\sqrt d}{2}\right\}
    \right)
    \le2\exp\left(-\frac{\kappa^2d}{8}\right).
    \]
    Recall that $\kappa=C_\kappa\sqrt{L/d}$, where $C_\kappa$ is a sufficiently large universal constant. Hence the last probability is at most $2e^{-C_\kappa^2L/8}$. A union bound over fewer than $n^2$ ordered pairs gives
    \[
    \mathbb P(\mathcal E_{\rm cross}^c\cap\mathcal E_{\rm norm})
    \le\delta/8,
    \]
    where $\mathcal E_{\rm cross}$ denotes the event that the following bound holds simultaneously for every ordered pair of distinct samples,
    \begin{equation}\label{eq:noise-cross-projection}
    \frac{|\langle\boldsymbol\xi_{k,i},\boldsymbol\xi_{k',i'}\rangle|}
    {\|\boldsymbol\xi_{k',i'}\|_2^2}\le\kappa
    \qquad ((k,i)\ne(k',i')).
    \end{equation}
    The two events therefore hold simultaneously with probability at least $1-\delta/4$.
    
    It remains to pass from the asymmetric bound in
    \Eqref{eq:noise-cross-projection} to normalized inner products. Since
    the ordered-pair union bound also contains the reversed pair,
    \Eqref{eq:noise-cross-projection} gives both
    \[
    |\langle\boldsymbol\xi_a,\boldsymbol\xi_b\rangle|
    \le\kappa\|\boldsymbol\xi_b\|_2^2,
    \qquad
    |\langle\boldsymbol\xi_a,\boldsymbol\xi_b\rangle|
    \le\kappa\|\boldsymbol\xi_a\|_2^2.
    \]
    Multiplying these inequalities and taking a square root yields
    \[
    \frac{|\langle\boldsymbol\xi_a,\boldsymbol\xi_b\rangle|}
    {\|\boldsymbol\xi_a\|_2\|\boldsymbol\xi_b\|_2}
    \le\kappa.
    \]
    Let $\widetilde{\mathbf G}$ be the Gram matrix of the normalized vectors $\boldsymbol\xi_a/\|\boldsymbol\xi_a\|_2$. Its diagonal entries are one, and every off-diagonal entry has absolute value at most $\kappa$. The dimension condition, with the constant chosen above, also gives $n\kappa\le 1/64$. Thus the sum of the absolute off-diagonal entries in every row is at most $(n-1)\kappa\le1/64$. Because $\widetilde{\mathbf G}$ is symmetric, Gershgorin's theorem then places every eigenvalue in$[1-\frac1{64},1+\frac1{64}]\subseteq[\frac34,\frac54].$
\end{proof}

\begin{lemma}[Gaussian initialization and sample counts]
\label{l1}
Under the dimension, sample-size, width, and initialization upper bounds in Assumption~\ref{assumption},  with probability at least $1-\delta/4$, simultaneously for every indicated index,
\begin{align*}
|\langle\mathbf w_{j,r}^{(0)},\boldsymbol\mu_k\rangle|
&\le\beta_\mu,&
|\langle\mathbf w_{j,r}^{(0)},\boldsymbol\xi_{k',i}\rangle|
&\le\beta_\xi,\\
\|\mathbf H\mathbf w_{j,r}^{(0)}\|_2^2
&\le C\sigma_0^2d,&
\frac{\bar n}{3}
&\le\sum_{i=1}^{\bar n}\mathbf1\{y_{k,i}=j\}
\le\frac{2\bar n}{3},\\
|\mathcal R_{k,j}^{\mu}|&\ge m/8,&
|\mathcal R_{k,i}^{\xi}|&\ge m/8.
\end{align*}
\end{lemma}

\begin{proof}
    For each signal vector and each filter, Gaussian initialization gives
    \[
    \frac{\langle\mathbf w_{j,r}^{(0)},\boldsymbol\mu_k\rangle}
    {\sigma_0\mu}\sim\mathcal N(0,1).
    \]
    For a fixed noise vector, conditioning on the training data gives the same argument with  $\sigma_0\|\boldsymbol\xi_{k',i}\|_2$. The bound $\mathbb P\{|Z|\ge u\}\le2e^{-u^2/2}$, followed by a union bound over the indicated projections, therefore gives
    \begin{align*}
    |\langle\mathbf w_{j,r}^{(0)},\boldsymbol\mu_k\rangle|
    &\le C\sigma_0\mu\sqrt L=\beta_\mu,\\
    |\langle\mathbf w_{j,r}^{(0)},\boldsymbol\xi_{k',i}\rangle|
    &\le C\sigma_0\|\boldsymbol\xi_{k',i}\|_2\sqrt L
    \le\beta_\xi.
    \end{align*}
    The last inequality uses the noise-norm bound in Lemma~\ref{l2}. 
    
    Also, $\|\mathbf H\mathbf w_{j,r}^{(0)}\|_2^2/\sigma_0^2$ has a chi-square distribution. Its upper-tail bound gives the stated norm estimate. The noise-norm failure and these Gaussian failures together are at most $\delta/8$. Each label count is binomial with parameters $(\bar n,1/2)$, so its probability of falling outside $[\bar n/3,2\bar n/3]$ is at most $e^{-c\bar n}$, after adjusting $c$.
    
    Finally, for a signal-filter set, every filter belongs to the set with probability
    \[
    \mathbb P\!\left\{
    \frac{j\langle\mathbf w_{j,r}^{(0)},\boldsymbol\mu_k\rangle}
    {\sigma_0\mu}\ge\frac14\right\}
    =\mathbb P\{Z\ge1/4\}>\frac13,
    \qquad Z\sim\mathcal N(0,1).
    \]
    The indicators are independent across $r$. Thus a Chernoff bound gives $\mathbb P\{|\mathcal R_{k,j}^{\mu}|<m/8\}\le e^{-cm}$. Conditioning on a nonzero training noise vector gives exactly the same argument for $\mathcal R_{k,i}^{\xi}$.
\end{proof}

\subsection{Proof of Lemma~\ref{lem:finite-time-feature}}
\label{appendix:lemma-finite}
The short horizon is \begin{equation}
T_0=\left\lfloor\frac{c_Tm}{\eta}
\min\left\{\mu^{-2},\frac{\bar n}{\sigma_p^2d}\right\}\right\rfloor,
\label{eq:finite-time-window}
\end{equation}
where $c_T>0$ is a sufficiently small universal constant.  We will prove the early training and risk certificate in this horizon.
\begin{proof}
    According to the decomposition of coefficients, we first consider the signal learning by \cref{eq:gamma}:
    \begin{align*}
        {\gamma}_{k, k^{\prime}, j, r}^{(t+1)}  &=\sum_{l=1}^K M_{k l} \gamma_{l, k^{\prime}, j, r}^{(t)}  -\frac{\eta}{n_k m} \sum_{i=1}^{n_k} \ell_{k, i}^{\prime(t)} \sigma^{\prime}(\langle\mathbf{w}_{k, j, r}^{(t)}, y_{k, i} \boldsymbol{\mu}_k\rangle)\|\boldsymbol{\mu}_k\|_2^2 \mathbbm{1}(k^{\prime}=k)\\
        & \overset{(a)}{\leq} \sum_{l=1}^K M_{k l} \gamma_{l, k^{\prime}, j, r}^{(t)} + \frac{\eta}{m}\|\boldsymbol{\mu}_k\|_2^2,
    \end{align*}
    where $(a)$ holds due to $0\le -\ell'\le 1$. Then, taking a telescoping sum over $t =1, ..., T$ when $k^{\prime}=k$ yields:
    $$
    \begin{aligned}
    \gamma_{k, k, j, r}^{(T+1)} & \leq \sum_{l_1=1}^K M_{k l_1} \gamma_{l_1, k, j, r}^{(T)}+\frac{\eta}{m}\|\boldsymbol{\mu}_k\|_2^2 \\
    & \leq \sum_{l_1=1}^K M_{k l_1} \left( \sum_{l_2=1}^K M_{l_1 l_2} \gamma_{l_2, k, j, r}^{(T-1)} + \frac{\eta}{m}\|\boldsymbol{\mu}_k\|_2^2 \mathbbm{1}(l_1 = k) \right) + \frac{\eta}{m}\|\boldsymbol{\mu}_k\|_2^2 \\
    & = \sum_{l_1, l_2=1}^K M_{k l_1} M_{l_1 l_2} \gamma_{l_2, k, j, r}^{(T-1)} + \frac{\eta}{m}\|\boldsymbol{\mu}_k\|_2^2 \left( M_{kk} + 1 \right) \\
    & \vdots \\
    & \leq \underbrace{\sum_{l_1, \ldots, l_T=1}^K M_{k l_1} \cdots M_{l_{T-1} l_T} \gamma_{l_T, k, j, r}^{(0)}}_{\text {Vanishes since } \gamma^{(0)}=0} + \frac{\eta}{m}\|\boldsymbol{\mu}_k\|_2^2 \sum_{t=0}^{T} [M^t]_{kk}.
    \end{aligned}
    $$
    Since $\gamma_{l_T, k, j, r}^{(0)}=0$, the first term vanishes, leaving:
    \begin{equation}
       \label{eq:early-gamma-upper}
    \gamma_{k, k, j, r}^{(T+1)} \leq \frac{\eta}{m}\|\boldsymbol{\mu}_k\|_2^2 \sum_{t=0}^{T} [M^t]_{kk}, 
    \end{equation}
    Following the same process, we also have that
    \begin{equation}
    \label{eq:early-noise-upper}
    \Psi_{k,k',i}^{(T)}\le\frac{\eta\|\boldsymbol\xi_{k',i}\|_2^2}{\bar n m} \sum_{s=0}^{T-1}[\mathbf M^s]_{kk'}.   
    \end{equation}
    To derive a matching bound on the coefficients, we also need to bound the stage-1 output. Take the inner product of \Eqref{eq:decomposition} with $\boldsymbol\mu_q$. The noise terms vanish by orthogonality, while $0\le\langle\boldsymbol\mu_{k'},\boldsymbol\mu_q\rangle/\mu^2\le1$. Consequently,
    \begin{align*}
    |\langle\mathbf w_{k,j,r}^{(T)},\boldsymbol\mu_q\rangle|
    &\le\beta_\mu+\sum_{k'=1}^K\gamma_{k,k',j,r}^{(T)}\\
    &\le\beta_\mu+\frac{\eta\mu^2}{m}
    \sum_{k'=1}^K[\mathbf A_T]_{kk'}
    =\beta_\mu+\frac{\eta\mu^2T}{m}.
    \end{align*}
    For $\boldsymbol\xi_{q,i}$, the signal terms vanish. Its own noise coefficient appears with multiplier one, while every other coefficient has multiplier at most $\kappa$ in absolute value by Lemma~\ref{l2}. Thus
    \begin{align*}
    |\langle\mathbf w_{k,j,r}^{(T)},\boldsymbol\xi_{q,i}\rangle|
    &\le\beta_\xi+\Psi_{k,q,i}^{(T)}
    +\kappa\sum_{(k',i')\ne(q,i)}\Psi_{k,k',i'}^{(T)}\\*
    &\le\beta_\xi+
    \frac{2\eta\sigma_p^2d}{\bar n m}[\mathbf A_T]_{kq}
    +\frac{2\kappa\eta\sigma_p^2dT}{m}\\*
    &\le\beta_\xi+
    \frac{2\eta\sigma_p^2dT}{\bar n m}
    +\frac{2\kappa\eta\sigma_p^2dT}{m}.
    \end{align*}
    If we take $T_0$ into the inequalities above, then each branch output is in $[0,2]$. The difference of the two branch outputs therefore satisfies
    \[
    |f_k(\mathbf W_k^{(T)},\mathbf x_{k,i})|\le2,
    \qquad C_1\le-\ell_{k,i}^{\prime(T)}\le1,
    \qquad C_1=(1+e^2)^{-1}.
    \]
    For $r\in\mathcal R_{k',j}^{\mu}$, the exact decomposition yields
    \[
    j\langle\mathbf w_{k',j,r}^{(t)},\boldsymbol\mu_{k'}\rangle
    =j\langle\mathbf w_{j,r}^{(0)},\boldsymbol\mu_{k'}\rangle
    +\sum_{l=1}^{K}\gamma_{k',l,j,r}^{(t)}
    \frac{\langle\boldsymbol\mu_{k'},\boldsymbol\mu_l\rangle}{\mu^2}>0.
    \]
    where the initial term is strictly positive because $\sigma_0 >0$, and every learned term is nonnegative. Combining this with $-\ell_{k, i}^{\prime(t)} \geq C_1$, we have:
    \begin{align*}
    \gamma_{k, k, j, r}^{(t+1)} & =\sum_{l=1}^K \mathbf{M}_{k l} \gamma_{l, k, j, r}^{(t)}-\frac{\eta}{n_k m} \cdot \sum_{i=1}^{n_k} \ell_i^{\prime(t)} \cdot \sigma^{\prime}(\langle\mathbf{w}_{k, j, r}^{(t)}, y_i \boldsymbol{\mu}_k\rangle) \cdot\|\boldsymbol{\mu}_k\|_2^2 \\
    & \geq \sum_{l=1}^K \mathbf{M}_{k l}\gamma_{l, k, j, r}^{(t)}+\frac{\eta}{3m} C_1 \cdot\|\boldsymbol{\mu}_k\|_2^2.
    \end{align*}

    Similar to the upper bound, we obtain
    $$
    \gamma_{k, k, j, r}^{(T+1)} \geq \frac{\eta C_1}{3m}\|\boldsymbol{\mu}_k\|_2^2 \sum_{t=0}^{T} [\mathbf{M}^t]_{kk}.
    $$
    
    Following the same bounding technique and telescoping sum over the gradient injection at node $k^{\prime}$, the upper bound is governed by the transition probability from $k^{\prime}$ to $k$:
    \begin{equation}
    \label{eq:finite-gamma-lower}
        \frac{\eta C_1}{3m}\|\boldsymbol{\mu}_{k^{\prime}}\|_2^2 \sum_{t=0}^{T-1} [\mathbf{M}^t]_{k k^{\prime}}\leq \gamma_{k, k^{\prime}, j, r}^{(T)} \leq \frac{\eta}{m}\|\boldsymbol{\mu}_{k^{\prime}}\|_2^2 \sum_{t=0}^{T-1} [\mathbf{M}^t]_{k k^{\prime}}.
    \end{equation}

    Taking the signal inner product in \Eqref{eq:decomposition} gives
    \[
    j\langle\mathbf w_{k,j,r}^{(T)}-\mathbf w_{j,r}^{(0)},
    \boldsymbol\mu_k\rangle
    =\sum_{k'=1}^{K}\gamma_{k,k',j,r}^{(T)}
    \frac{\langle\boldsymbol\mu_k,\boldsymbol\mu_{k'}\rangle}{\mu^2}.
    \]
    Under the stated signal geometry, a positive similarity implies $\boldsymbol\mu_{k'}=\boldsymbol\mu_k$, and hence $\mathcal R_{k',j}^{\mu}=\mathcal R_{k,j}^{\mu}$. Thus, for every $r\in\mathcal R_{k,j}^{\mu}$, multiplying \Eqref{eq:finite-gamma-lower} by the corresponding similarities and summing proves
    \begin{equation}\label{eq:finite-signal-scale}
    \frac{\eta C_1\|\vmu_k\|_2^2}{3m}S_k(T)
    \le j\langle\mathbf w_{k,j,r}^{(T)}-\mathbf w_{j,r}^{(0)},
    \boldsymbol\mu_k\rangle
    \le\frac{\eta\|\vmu_k\|_2^2}{m}S_k(T).
    \end{equation}
    The initialization event supplies at least $m/8$ such fixed filters for each $(k,j)$, uniformly over the entire window.

    Applying $\mathbf H$ to \Eqref{eq:decomposition} removes the learned signal component and leaves
    \[
    \mathbf H(\mathbf w_{k,j,r}^{(T)}-\mathbf w_{j,r}^{(0)})
    =\sum_{k',i}
    \frac{\rho_{k,k',j,r,i}^{(T)}}{\|\boldsymbol\xi_{k',i}\|_2}
    \frac{\boldsymbol\xi_{k',i}}{\|\boldsymbol\xi_{k',i}\|_2}.
    \]
    Using $|\rho|\le\Psi$ and Lemma~\ref{l2}, we obtain
    \begin{align*}
    \|\mathbf H(\mathbf w_{k,j,r}^{(T)}-\mathbf w_{j,r}^{(0)})\|_2^2
    &\le\frac54\sum_{k',i}
    \frac{(\rho_{k,k',j,r,i}^{(T)})^2}
    {\|\boldsymbol\xi_{k',i}\|_2^2}
\le\frac{5\eta^2}{4\bar n^2m^2}
    \sum_{k'=1}^K[\mathbf A_T]_{kk'}^2
    \sum_{i=1}^{\bar n}\|\boldsymbol\xi_{k',i}\|_2^2\\
    &\le\frac{5\eta^2\sigma_p^2d}{2\bar n m^2}
    \sum_{k'=1}^K[\mathbf A_T]_{kk'}^2
    =\frac{5\eta^2\sigma_p^2d}{2\bar n m^2}Q_k(T),
    \end{align*}
    where the squared norm is a quadratic form in the Gram matrix of the normalized noise vectors. By \cref{l2}, it is at most $5/4$ times the squared norm of its coefficient vector. 
    
    Adding initialization by $\|\mathbf a+\mathbf b\|_2^2\le2\|\mathbf a\|_2^2+2\|\mathbf b\|_2^2$ gives
    \begin{equation}\label{eq:early-noise-energy}
    \|\mathbf H\mathbf w_{k,j,r}^{(T)}\|_2^2
    \le C\left[\sigma_0^2d+
    \frac{\eta^2\sigma_p^2d}{\bar n m^2}Q_k(T)\right].
    \end{equation}
    In fact, this energy upper bound holds for every $T\ge0$, since its coefficient upper bound is unconditional. Only the signal lower bound and the bounded-logit conclusion use $T\le T_0$. 
\end{proof}

\subsection{Early generalization certificate}
We first turn a lower bound on the learned signal and an upper bound on the noise projection into a test-error bound. We then substitute the finite-time coefficient estimates to obtain Theorem~\ref{thm:early-risk}.

\begin{lemma}[Test error from the actual coefficients]
\label{lem:any-iterate-gen}
Condition on the initial geometry in Lemma~\ref{l1}. For a receiving client $k$, a test distribution $\mathcal D_q$, and $t\ge0$, let $s_{kq}(t)$ be a lower bound on the signed signal response and let $v_k(t)$ bound every filter's noise projection:
\begin{align}
s_{kq}(t)
&=\min_{y\in\{\pm1\}}\frac1m
\sum_{r\in\mathcal R_{q,y}^{\mu}}\sum_{l=1}^K
\gamma_{k,l,y,r}^{(t)}
\frac{\langle\boldsymbol\mu_q,\boldsymbol\mu_l\rangle}{\mu^2}
-\beta_\mu,
\label{eq:sk-any}\\
v_k(t)&=\max_{j,r}\|\mathbf H\mathbf w_{k,j,r}^{(t)}\|_2.
\label{eq:vk-any}
\end{align}
Then, simultaneously for every $k,q$ and every integer $t\ge0$ with $v_k(t)>0$,
\begin{equation}
\label{eq:any-iterate-risk}
\mathcal R_q(\mathbf W_k^{(t)})
\le\exp\!\left[-\frac12\left(
\frac{s_{kq}(t)}{\sigma_pv_k(t)}
-\frac1{\sqrt{2\pi}}\right)_+^2\right].
\end{equation}
If $v_k(t)=0$, the risk is zero when $s_{kq}(t)>0$, and is at most one otherwise. This coefficient-based conclusion does not require the small-step or mixing-time conditions: any positive step size is allowed, provided the stated decomposition and its coefficient signs hold. Its numerical usefulness depends on the resulting margin and noise bounds.
\end{lemma}

\begin{proof}
Fix the training data and initialization on the stated event, and consider a fresh test point with label $y$ and signal $y\boldsymbol\mu_q$.

\textbf{Step 1: separate the two signal branches.}
The decomposition therefore gives
\begin{align*}
\langle\mathbf w_{k,y,r}^{(t)},y\boldsymbol\mu_q\rangle
&=y\langle\mathbf w_{y,r}^{(0)},\boldsymbol\mu_q\rangle
+\sum_{l=1}^K\gamma_{k,l,y,r}^{(t)}
\frac{\langle\boldsymbol\mu_q,\boldsymbol\mu_l\rangle}{\mu^2},\\
\langle\mathbf w_{k,-y,r}^{(t)},y\boldsymbol\mu_q\rangle
&=y\langle\mathbf w_{-y,r}^{(0)},\boldsymbol\mu_q\rangle
-\sum_{l=1}^K\gamma_{k,l,-y,r}^{(t)}
\frac{\langle\boldsymbol\mu_q,\boldsymbol\mu_l\rangle}{\mu^2}.
\end{align*}
Every term in the coefficient sums is nonnegative. For $r\in\mathcal R_{q,y}^{\mu}$, the first initial inner product is also positive, so the correct-branch ReLU output is at least its coefficient sum. The opposite-branch preactivation is at most $\beta_\mu$, so its ReLU output is as well. Keeping the initially aligned filters in the correct branch and all filters in the opposite branch yields
\[
\frac1m\sum_{r=1}^m
\left[\sigma\!\left(\langle\mathbf w_{k,y,r}^{(t)},
y\boldsymbol\mu_q\rangle\right)
-\sigma\!\left(\langle\mathbf w_{k,-y,r}^{(t)},
y\boldsymbol\mu_q\rangle\right)\right]
\ge s_{kq}(t).
\]

\textbf{Step 2: control the opposite branch on fresh noise.}
Write the fresh noise as $\boldsymbol\xi=\sigma_p\mathbf H\mathbf g$, where $\mathbf g\sim\mathcal N(0,\mathbf I_d)$ is independent of training. Its opposite-branch response is
\[
N_{-y}(\mathbf g)
=\frac1m\sum_{r=1}^m
\sigma\!\left(\sigma_p\langle\mathbf H\mathbf w_{k,-y,r}^{(t)},
\mathbf g\rangle\right).
\]
A centered Gaussian of standard deviation $a$ has expected positive part $a/\sqrt{2\pi}$. Consequently,
\[
\mathbb E N_{-y}(\mathbf g)
=\frac{\sigma_p}{m\sqrt{2\pi}}
\sum_{r=1}^m\|\mathbf H\mathbf w_{k,-y,r}^{(t)}\|_2
\le\frac{\sigma_pv_k(t)}{\sqrt{2\pi}}.
\]
Since ReLU is $1$-Lipschitz, Cauchy--Schwarz also gives
\begin{align*}
|N_{-y}(\mathbf g)-N_{-y}(\mathbf g')|
&\le\frac{\sigma_p}{m}\sum_{r=1}^m
\big|\langle\mathbf H\mathbf w_{k,-y,r}^{(t)},
\mathbf g-\mathbf g'\rangle\big|\\
&\le\sigma_pv_k(t)\|\mathbf g-\mathbf g'\|_2.
\end{align*}
Thus Gaussian concentration implies, for $u\ge0$ and $v_k(t)>0$,
\begin{equation}
\label{eq:gaussian-certificate}
\mathbb P\!\left\{N_{-y}(\mathbf g)
\ge\frac{\sigma_pv_k(t)}{\sqrt{2\pi}}+u\right\}
\le\exp\!\left[-\frac{u^2}{2\sigma_p^2v_k(t)^2}\right].
\end{equation}

\textbf{Step 3: combine signal and noise.}
The correct-branch noise response is nonnegative, so the signed test output satisfies
\[
yf(\mathbf W_k^{(t)},\mathbf x)
\ge s_{kq}(t)-N_{-y}(\mathbf g).
\]
If $s_{kq}(t)>\sigma_pv_k(t)/\sqrt{2\pi}$, an error requires the event in \Eqref{eq:gaussian-certificate} with $u=s_{kq}(t)-\sigma_pv_k(t)/\sqrt{2\pi}$. Otherwise the right-hand side of \Eqref{eq:any-iterate-risk} is one. The same bound holds for both labels, so averaging over $y$ proves \Eqref{eq:any-iterate-risk}. 

If $v_k(t)=0$, all noise responses vanish and the asserted zero-noise conclusion follows from the signal bound. This argument applies to every fixed trajectory and time on the same geometry.
\end{proof}

\paragraph{Mixture risk.}
For $\mathcal D_{\mathrm{mix}}=\sum_q\pi_q\mathcal D_q$,
where $\pi_q\ge0$ and $\sum_q\pi_q=1$,
\[
\mathcal R_{\mathrm{mix}}(\mathbf W_k^{(t)})
=\sum_q\pi_q\mathcal R_q(\mathbf W_k^{(t)}).
\]
Applying Lemma~\ref{lem:any-iterate-gen} to each term yields
a mixture-risk bound that depends on the receiving model's margins
across the represented signal types.
Controlling its own-domain margin alone does not ensure small
mixture risk.

\subsection{Proof of Theorem~\ref{thm:early-risk}}

\begin{proof}[Proof of the upper bound in Theorem~\ref{thm:early-risk}]
    This follows from the geometry and Lemma~\ref{lem:finite-time-feature}. For every $1\le T\le T_0$, the coefficient estimates of \Eqref{eq:sk-any} and give
    \begin{align}
    s_{kk}(T)
    &\ge c_s\frac{\eta\mu^2}{m}S_k(T)-\beta_\mu,
    \label{eq:early-risk-signal}\\
    v_k(T)^2
    &\le C_v\left[\sigma_0^2d+
    \frac{\eta^2\sigma_p^2d}{\bar n m^2}Q_k(T)
    \right],
    \label{eq:early-risk-noise}
    \end{align}
    where $c_s>0$ is sufficiently small and $C_v>0$ sufficiently large. 
    
    To see the two inequalities, each initially aligned filter contributes at least $c\eta\mu^2S_k(T)/m$ to the sum in \Eqref{eq:sk-any}, and at least a fixed positive fraction of $m$ such filters exist. Averaging over these filters gives the first term in \Eqref{eq:early-risk-signal}. The second inequality is precisely the noise-energy estimate, maximized over the filters. 
    
    Substitution into \Eqref{eq:any-iterate-risk} now gives the explicit bound
    \begin{equation}
    \label{eq:stage1-risk-exact}
    \mathcal R_k(\mathbf W_k^{(T)})
    \le\exp\!\left[-\frac12\left(
    \frac{c_s\frac{\eta\mu^2}{m}S_k(T)-\beta_\mu}
    {\sigma_p\sqrt{C_v\left[\sigma_0^2d+
    \frac{\eta^2\sigma_p^2d}{\bar n m^2}Q_k(T)\right]}}
    -\frac1{\sqrt{2\pi}}\right)_+^2\right].
    \end{equation}
    
    For the pure topology bound, assume
    \begin{align}
    \beta_\mu&\le\frac{c_s}{2}\frac{\eta\mu^2}{m}S_k(T),
    \label{eq:signal-init-dominance}\\
    \sigma_0^2d&\le\frac{\eta^2\sigma_p^2d}{\bar n m^2}Q_k(T).
    \label{eq:noise-init-dominance}
    \end{align}
    The first condition follows from \Eqref{eq:early-init} by choosing $c_{\mathrm{init}}$ sufficiently small relative to the universal constant in $\beta_\mu$.
    
    These conditions simplify \Eqref{eq:early-risk-signal}--\Eqref{eq:early-risk-noise}
    to
    \[
    s_{kk}(T)\ge\frac{c_s}{2}\frac{\eta\mu^2}{m}S_k(T)>0,
    \qquad
    v_k(T)^2\le\frac{2C_v\eta^2\sigma_p^2d}{\bar n m^2}Q_k(T).
    \]
    If $v_k(T)=0$, the risk is zero by the preceding lemma. Otherwise, dividing these estimates shows that,
    \begin{align*}
    \left(\frac{s_{kk}(T)}{\sigma_pv_k(T)}\right)^2
    &\ge
    \frac{(c_s^2/4)(\eta^2\mu^4/m^2)S_k(T)^2}
    {2C_v\sigma_p^2(\eta^2\sigma_p^2d/(\bar n m^2))Q_k(T)}\\
    &=\frac{c_s^2}{8C_v}\frac{\bar n\mu^4}{\sigma_p^4d}
    \frac{S_k(T)^2}{Q_k(T)}.
    \end{align*}
    If $\bar n\mu^4S_k(T)^2/(\sigma_p^4dQ_k(T))$ is larger than a sufficiently large universal constant, this also proves
    \begin{equation}
    \label{eq:stage1-separation}
    \frac{s_{kk}(T)}{\sigma_pv_k(T)}
    \ge\frac2{\sqrt{2\pi}}.
    \end{equation}
    The inequality $\frac12(x-1/\sqrt{2\pi})^2\ge x^2/8$ for $x\ge2/\sqrt{2\pi}$ then gives
    \begin{equation}
    \label{eq:clean-topology-risk}
    \mathcal R_k(\mathbf W_k^{(T)})
    \le\exp\!\left[-c\frac{\bar n\mu^4}{\sigma_p^4d}
    \frac{S_k(T)^2}{Q_k(T)}\right].
    \end{equation}
\end{proof}

\subsection{Proof of the spectral characterization}
\label{appendix:topology-proof}
\begin{proof}[Proof of Proposition~\ref{prop:topology}]
    Set $\mathbf J=\mathbf1\mathbf1^\top/K$. The row of $T\mathbf J$ assigns weight $T/K$ to every source client, whereas $\mathbf A_T-T\mathbf J$ records the deviation from these equal weights.
    
    Let
    \[
    \mathbf c_k=
    \left(
    \frac{\langle\boldsymbol\mu_k,\boldsymbol\mu_1\rangle}{\mu^2},
    \ldots,
    \frac{\langle\boldsymbol\mu_k,\boldsymbol\mu_K\rangle}{\mu^2}
    \right)^\top.
    \]
    Under the stated signal geometry, \(\mathbf c_k\) indicates the clients sharing client \(k\)'s signal. Hence
    \[
    \mathbf1^\top\mathbf c_k=\|\mathbf c_k\|_2^2=\chi_k,
    \qquad
    \left\|\mathbf c_k-\frac{\chi_k}{K}\mathbf1\right\|_2^2
    =\chi_k\left(1-\frac{\chi_k}{K}\right).
    \]
    To bound that deviation, write
    \[
    \mathbf B_T=\mathbf A_T-T\mathbf J
    =\sum_{s=0}^{T-1}(\mathbf M^s-\mathbf J).
    \]
    Since $\mathbf M$ is symmetric, positive semidefinite, and doubly stochastic, it has an orthonormal eigenbasis with $\mathbf u_1=\mathbf1/\sqrt K$ and $1=\lambda_1>\lambda_2\ge\cdots\ge\lambda_K\ge0$. Consequently,
    \[
    \mathbf B_T
    =\sum_{l=2}^K\left(\sum_{s=0}^{T-1}\lambda_l^s\right)
    \mathbf u_l\mathbf u_l^\top
    =\sum_{l=2}^K\frac{1-\lambda_l^T}{1-\lambda_l}
    \mathbf u_l\mathbf u_l^\top.
    \]
    Every residual eigenvector is orthogonal to $\mathbf1$, and every geometric sum is at most the one for $\lambda_2$. Thus
    \begin{equation}
    \|\mathbf B_T\|_2
    \le\sum_{s=0}^{T-1}\lambda_2^s
    =\frac{1-\lambda_2^T}{1-\lambda_2},
    \qquad \mathbf B_T\mathbf1=0.
    \label{eq:fixed-residual-bound}
    \end{equation}
    
    Since \(S_k(T)=\mathbf e_k^\top\mathbf A_T\mathbf c_k\),
    \begin{align*}
    S_k(T)-\frac{T\chi_k}{K}
    &=\mathbf e_k^\top\mathbf B_T\mathbf c_k\\
    &=\mathbf e_k^\top\mathbf B_T
    \left(\mathbf c_k-\frac{\chi_k}{K}\mathbf1\right).
    \end{align*}
    The last equality uses $\mathbf B_T\mathbf1=0$. Taking absolute values and using $\|\mathbf e_k\|_2=1$ gives
    \begin{align*}
    \left|S_k(T)-\frac{T\chi_k}{K}\right|
    &\le\|\mathbf B_T\|_2
    \left\|\mathbf c_k-\frac{\chi_k}{K}\mathbf1\right\|_2\\
    &\le\frac{1-\lambda_2^T}{1-\lambda_2}
    \sqrt{\chi_k(1-\chi_k/K)},
    \end{align*}
    which is \Eqref{eq:spectral-signal}.
    
    The stationary row \(T\mathbf1^\top/K\) is orthogonal to the residual row because \(\mathbf B_T\mathbf1=0\). In particular,
    \begin{align*}
    Q_k(T)=\|\mathbf e_k^\top\mathbf A_T\|_2^2
    &=\left\|\frac{T}{K}\mathbf1^\top
    +\mathbf e_k^\top\mathbf B_T\right\|_2^2\\
    &=\frac{T^2}{K}
    +\frac{2T}{K}\mathbf e_k^\top\mathbf B_T\mathbf1
    +\|\mathbf e_k^\top\mathbf B_T\|_2^2.
    \end{align*}
    The cross term vanishes, leaving the exact identity
    \begin{equation}
    Q_k(T)=\frac{T^2}{K}+\|\mathbf e_k^\top\mathbf B_T\|_2^2.
    \label{eq:fixed-Q-decomposition}
    \end{equation}
    Using the orthogonality of the eigenvectors gives the equivalent spectral expression
    \[
    Q_k(T)=\frac{T^2}{K}+
    \sum_{l=2}^K(\mathbf u_l)_k^2
    \left(\frac{1-\lambda_l^T}{1-\lambda_l}\right)^2.
    \]
    Since $\|\mathbf B_T\|_2\le1/(1-\lambda_2)$ uniformly in $T$, the signal residual divided by $T$ and the noise residual divided by $T^2$ both vanish. Hence
    \[
    \frac{S_k(T)}T\longrightarrow\frac{\chi_k}{K},
    \qquad
    \frac{Q_k(T)}{T^2}\longrightarrow\frac1K.
    \]
    Since the second limit is positive,
    \[
    \frac{S_k(T)^2}{Q_k(T)}
    =\frac{(S_k(T)/T)^2}{Q_k(T)/T^2}
    \longrightarrow\frac{(\chi_k/K)^2}{1/K}
    =\frac{\chi_k^2}{K},
    \]
    proving \Eqref{eq:ratio-limit}.
    
    \textbf{Evaluate the four-cycle example.}
    Here $\mathbf A_2=\mathbf I+\mathbf M$, so the receiving row at node 1 is
    \begin{align*}
    \mathbf e_1^\top\mathbf A_2
    =\left(\frac32,\frac14,0,\frac14\right),Q_1(2)=\left(\frac32\right)^2 +\left(\frac14\right)^2+\left(\frac14\right)^2
    =\frac{19}{8}.
    \end{align*}
    For placement $(a,a,b,b)$, the matching signal is at nodes 1 and 2, giving $S_1(2)=3/2+1/4=7/4$. For placement $(a,b,a,b)$ it is at nodes 1 and 3, giving $S_1(2)=3/2+0=3/2$. Therefore the respective ratios are
    \[
    \frac{(7/4)^2}{19/8}=\frac{49}{38},
    \qquad
    \frac{(3/2)^2}{19/8}=\frac{18}{19},
    \]
    as claimed.
\end{proof}

\subsection{Coefficient bound and Training Convergence}
Fix a target accuracy $\epsilon\in(0,1)$ and put
\[
\alpha_\epsilon=512\log\frac{2K}{\epsilon},\qquad
a_\epsilon=16\bigl(\log(8/\epsilon)+1\bigr).
\]
The first is the coefficient upper bound established in Lemma~\ref{lem:stage2_induction}; the second sets the amplitude of the reference solution. The fitting horizon is
\begin{equation}
\label{eq:T-epsilon}
T_\epsilon=\left\lceil
\frac{32ma_\epsilon^2Kn}{\eta\epsilon\sigma_p^2d}
\right\rceil.
\end{equation}
The common conditions at the start of the appendix still hold. The fitting argument additionally requires
\begin{align}
d&\ge Cn^2L^2\alpha_\epsilon^2,
\label{eq:proof-dimension}\\
\sigma_0&\ge\frac{Cn\sqrt L\,\alpha_\epsilon}{\sigma_pd}.
\label{eq:proof-initialization}
\end{align}

For the fitted signal lower bound, use
\begin{align}
T_1&=\left\lfloor\frac{c_TK\bar n m}{\eta\sigma_p^2d}\right\rfloor,
\label{eq:T1}\\
\eta&\le\frac{c_\eta\bar n m(1-\lambda_2)}{\sigma_p^2d},
\qquad c_\eta\le c_T/8.
\label{eq:feature-mixing-step}
\end{align}
Up to universal constants and floor effects,
\[
T_0=\Theta\!\left(\frac{\bar n m}{\eta\sigma_p^2d}\right),
\qquad
T_1=\Theta\!\left(\frac{K\bar n m}{\eta\sigma_p^2d}\right)
=\Theta(KT_0).
\]
The coefficient bound used in early training horizon controls the logits only on the short window, while the fitting argument needs $K$ more iterations for each source coefficient to be spread over the network and reach its useful scale. The additional stepsize bound ensures enough mixing during this window: using $\lfloor x\rfloor\ge x-1$ gives
\[
T_1(1-\lambda_2)
\ge\frac{c_TK\bar n m(1-\lambda_2)}{\eta\sigma_p^2d}
-(1-\lambda_2)
\ge8K-(1-\lambda_2)\ge4K.
\]

\begin{lemma}[Noise inner products]\label{lem:noise_inner_product}
Under the assumption of Lemmas~\ref{l1}--\ref{l2}, the decomposition gives
\begin{equation}
\begin{aligned}
\left|
\left\langle\mathbf w_{k,j,r}^{(t)}-\mathbf w_{j,r}^{(0)},
\boldsymbol\xi_{q,i}\right\rangle
-\rho_{k,q,j,r,i}^{(t)}\right|\le
\kappa\sum_{(l,h)\ne(q,i)}\Psi_{k,l,h}^{(t)}.
\end{aligned}
\label{eq:noise_inner_product_error}
\end{equation}
In particular, if all noise coefficients have magnitude at most $A$, the right-hand side is at most $n\kappa A$. For the local sample $q=k$, the own-sample coefficient equals $\psi_{k,k,j,r,i}^{(t)}$ when $y_{k,i}=j$, and $\phi_{k,k,j,r,i}^{(t)}$ when $y_{k,i}=-j$.
\end{lemma}

\begin{proof}
    Fix the receiver $k$ and the training noise vector $\boldsymbol\xi_{q,i}$. Taking the inner product of the full weight decomposition with this vector gives
    \begin{align*}
    \left\langle\mathbf w_{k,j,r}^{(t)}-\mathbf w_{j,r}^{(0)},
    \boldsymbol\xi_{q,i}\right\rangle
    ={}&j\sum_{l=1}^K\gamma_{k,l,j,r}^{(t)}
    \frac{\langle\boldsymbol\mu_l,\boldsymbol\xi_{q,i}\rangle}
    {\|\boldsymbol\mu_l\|_2^2}+\sum_{l=1}^K\sum_{h=1}^{\bar n}
    \rho_{k,l,j,r,h}^{(t)}
    \frac{\langle\boldsymbol\xi_{l,h},\boldsymbol\xi_{q,i}\rangle}
    {\|\boldsymbol\xi_{l,h}\|_2^2}\\
    ={}&\rho_{k,q,j,r,i}^{(t)}+\sum_{(l,h)\ne(q,i)}
    \rho_{k,l,j,r,h}^{(t)}
    \frac{\langle\boldsymbol\xi_{l,h},\boldsymbol\xi_{q,i}\rangle}
    {\|\boldsymbol\xi_{l,h}\|_2^2}.
    \end{align*}
    The signal sum vanishes by signal--noise orthogonality. In the noise sum, the term $(l,h)=(q,i)$ is exactly the own-sample coefficient. All remaining terms involve distinct noise vectors. Thus
    \begin{align*}
    &\left|\left\langle\mathbf w_{k,j,r}^{(t)}-\mathbf w_{j,r}^{(0)},
    \boldsymbol\xi_{q,i}\right\rangle-\rho_{k,q,j,r,i}^{(t)}\right|\ \le\sum_{(l,h)\ne(q,i)}
    |\rho_{k,l,j,r,h}^{(t)}|
    \frac{|\langle\boldsymbol\xi_{l,h},\boldsymbol\xi_{q,i}\rangle|}
    {\|\boldsymbol\xi_{l,h}\|_2^2}
    \le\kappa\sum_{(l,h)\ne(q,i)}\Psi_{k,l,h}^{(t)}.
    \end{align*}
    where the first inequality is the triangle inequality and the second uses Lemma~\ref{l2} and the definition of $\Psi$.
\end{proof}

\begin{lemma}[Signal inner products]\label{lem:signal_inner_product}
For every $t\ge0$, $k\in[K]$, $j\in\{-1,+1\}$, and $r\in[m]$,
\begin{equation}
\left\langle\mathbf w_{k,j,r}^{(t)}-\mathbf w_{j,r}^{(0)},
\boldsymbol\mu_k\right\rangle
=j\sum_{q=1}^{K}\gamma_{k,q,j,r}^{(t)}
\frac{\langle\boldsymbol\mu_q,\boldsymbol\mu_k\rangle}
{\|\boldsymbol\mu_q\|_2^2}.
\label{eq:signal_inner_product}
\end{equation}
\end{lemma}

\begin{proof}
    Substituting the decomposition gives
    \begin{align*}
    \left\langle\mathbf w_{k,j,r}^{(t)}-\mathbf w_{j,r}^{(0)},
    \boldsymbol\mu_k\right\rangle
    ={}&j\sum_{q=1}^K\gamma_{k,q,j,r}^{(t)}
    \frac{\langle\boldsymbol\mu_q,\boldsymbol\mu_k\rangle}
    {\|\boldsymbol\mu_q\|_2^2}+\sum_{q=1}^K\sum_{i=1}^{\bar n}\rho_{k,q,j,r,i}^{(t)}
    \frac{\langle\boldsymbol\xi_{q,i},\boldsymbol\mu_k\rangle}
    {\|\boldsymbol\xi_{q,i}\|_2^2}.
    \end{align*}
    Every term in the second sum is zero. This proves \Eqref{eq:signal_inner_product}; in particular, multiplying by $j$ leaves a sum of nonnegative signal coefficients and nonnegative signal similarities.
\end{proof}

\begin{lemma}
\label{lem:stage2_induction}
Under the assumptions of Lemmas~\ref{l2}--\ref{l1}, for all $0\le t\le T_\epsilon$, 
\begin{align}
0\le\psi_{k,q,j,r,i}^{(t)}&\le\Psi_{k,q,i}^{(t)}\le\alpha_\epsilon, &-\alpha_\epsilon&\le-\Psi_{k,q,i}^{(t)} \le\phi_{k,q,j,r,i}^{(t)}\le0,
\label{eq:stage2_noise_bounds}\\
0\le\gamma_{k,q,j,r}^{(t)} &\le4\bar n\frac{\mu^2}{\sigma_p^2d}\alpha_\epsilon.
\label{eq:stage2_signal_bounds}
\end{align}
for all $k \in [K]$, $r \in [m]$, $j \in \{\pm 1\}$, and $i \in [\bar{n}]$. Consequently, the aggregated learned signal satisfies
\begin{equation}
0\le j\left\langle\mathbf w_{k,j,r}^{(t)}-
\mathbf w_{j,r}^{(0)},\boldsymbol\mu_k\right\rangle
\le4\bar n\chi_k\frac{\mu^2}{\sigma_p^2d}\alpha_\epsilon.
\label{eq:stage2_aggregated_signal}
\end{equation}
Moreover, for every $r\in\mathcal R^\xi_{q,i}$,
\begin{align}
\left\langle\mathbf w_{k,y_{q,i},r}^{(t)},
\boldsymbol\xi_{q,i}\right\rangle
&\ge\frac{\sigma_0\|\boldsymbol\xi_{q,i}\|_2}{8}>0,
\label{eq:stage2_noise_gates}\\
\psi_{k,q,y_{q,i},r,i}^{(t)}&=\Psi_{k,q,i}^{(t)},
\label{eq:stage2_common_noise_coefficients}
\end{align}
where $\alpha_\epsilon=O(\log(2K/\epsilon))$.
\end{lemma}

\begin{proof}
To simplify this proof, we define
\[
h_{\max}=\frac{2\eta\sigma_p^2d}{\bar n m},
\qquad
H_t=\max_{0\le s\le t}\max_{k,q,i}\Psi_{k,q,i}^{(s)}.
\]
The first bounds any sample's gradient increment to a noise coefficient, since
$\|\boldsymbol\xi_{q,i}\|_2^2\le2\sigma_p^2d$ and $0<-\ell'\le1$. The second is the historical maximum. The step-size assumption gives $h_{\max}\le\min_qM_{qq}\le1$. The dimension and initialization conditions imply
\begin{equation}
n\kappa\le\frac1{64},\qquad
2\beta_\mu+2\beta_\xi<1,\qquad
n\kappa\alpha_\epsilon
\le\frac{\sigma_0\min_{q,i}\|\boldsymbol\xi_{q,i}\|_2}{8}.
\label{eq:stage2_bootstrap_conditions}
\end{equation}
Assume the induction claims hold through time $t$. The coefficient recursions and $0\le\sigma'\le1$ give
\[
\Psi_{k,q,i}^{(t+1)}
\le\sum_{l=1}^{K}M_{kl}\Psi_{l,q,i}^{(t)}
+\mathbf1\{k=q\}
\frac{\eta\|\boldsymbol\xi_{q,i}\|_2^2}{\bar n m}
(-\ell_{q,i}^{\prime(t)}).
\]
To see explicitly why this also controls the opposite branch, take $j=-y_{q,i}$. If its source noise gate is closed, then
\[
-\phi_{k,q,j,r,i}^{(t+1)}
=\sum_lM_{kl}(-\phi_{l,q,j,r,i}^{(t)})
\le\sum_lM_{kl}\Psi_{l,q,i}^{(t)}.
\]
If its source gate is open, then
\begin{align*}
-\phi_{k,q,j,r,i}^{(t+1)}
&=\sum_lM_{kl}(-\phi_{l,q,j,r,i}^{(t)})
+\mathbf1\{k=q\}
\frac{\eta\|\boldsymbol\xi_{q,i}\|_2^2}{\bar n m}
(-\ell_{q,i}^{\prime(t)})\\
&\le\sum_lM_{kl}\Psi_{l,q,i}^{(t)}
+\mathbf1\{k=q\}
\frac{\eta\|\boldsymbol\xi_{q,i}\|_2^2}{\bar n m}
(-\ell_{q,i}^{\prime(t)}).
\end{align*}
Thus neither case can exceed the displayed upper bound. $\psi$ is similar. For every fixed $r\in\mathcal R^\xi_{q,i}$, its matching coefficient attains this upper bound: the source activation is one, and its coefficient at every receiver equals $\Psi$ at time $t$.
Thus
\begin{equation}
\begin{aligned}
\Psi_{k,q,i}^{(t+1)}
&=\sum_{l=1}^{K}M_{kl}\Psi_{l,q,i}^{(t)}
+\mathbf1\{k=q\}
\frac{\eta\|\boldsymbol\xi_{q,i}\|_2^2}{\bar n m}
(-\ell_{q,i}^{\prime(t)})\\
&=\psi_{k,q,y_{q,i},r,i}^{(t+1)}.
\end{aligned}
\label{eq:stage2_exact_Psi_recursion}
\end{equation}
In particular, this equality follows from a fixed set of good filters; it does not interchange a maximum and a sum.

At the source client $q$, the own-sample and cross-sample decomposition in Lemma~\ref{lem:noise_inner_product} gives, for every $r\in\mathcal R^\xi_{q,i}$,
\[
\langle\mathbf w_{q,y_{q,i},r}^{(t)},\boldsymbol\xi_{q,i}\rangle
\ge\Psi_{q,q,i}^{(t)}-\beta_\xi-n\kappa H_t.
\]
There are at least $m/8$ such filters. On the opposite branch, the own-sample coefficient is nonpositive, so every filter satisfies
\[
\langle\mathbf w_{q,-y_{q,i},r}^{(t)},\boldsymbol\xi_{q,i}\rangle
\le\phi_{q,q,-y_{q,i},r,i}^{(t)}+\beta_\xi+n\kappa H_t
\le\beta_\xi+n\kappa H_t.
\]
For the signal patch $y_{q,i}\boldsymbol\mu_q$, \Eqref{eq:signal_inner_product} shows that learning increases the matching-branch preactivation and decreases the opposite-branch
preactivation. Since ReLU is nondecreasing, their signed difference is at least its initialized value, which is at least $-2\beta_\mu$.
Adding the signal and noise contributions to the network output yields
\begin{align}
y_{q,i}f_q(\mathbf W_q^{(t)},\mathbf x_{q,i})
&\ge \tfrac18(\Psi_{q,q,i}^{(t)}-\beta_\xi-n\kappa H_t)_+
-\beta_\xi-n\kappa H_t-2\beta_\mu
\notag\\
&\ge \tfrac18\Psi_{q,q,i}^{(t)}-2n\kappa H_t
-(2\beta_\mu+2\beta_\xi).
\label{eq:stage2_margin_feedback}
\end{align}
The second line uses $(u)_+\ge u$ and $1+1/8\le2$.

For a receiver $k\ne q$, the next coefficient is a convex combination and cannot exceed $H_t$. At the source,
\begin{align*}
\Psi_{q,q,i}^{(t+1)}
&\le M_{qq}\Psi_{q,q,i}^{(t)}+(1-M_{qq})H_t
+h_{\max}(-\ell_{q,i}^{\prime(t)})\\
&=H_t-M_{qq}(H_t-\Psi_{q,q,i}^{(t)})
+h_{\max}(-\ell_{q,i}^{\prime(t)}).
\end{align*}
If $\Psi_{q,q,i}^{(t+1)}>H_t$, then $H_t-\Psi_{q,q,i}^{(t)}<h_{\max}/M_{qq}\le1$.
Thus a source creating a new record must already have a coefficient within one unit of the previous record. Substituting $\Psi_{q,q,i}^{(t)}>H_t-1$ into \Eqref{eq:stage2_margin_feedback} gives
\[
y_{q,i}f_q(\mathbf W_q^{(t)},\mathbf x_{q,i})
\ge\left(\frac18-2n\kappa\right)H_t-\frac18-1
\ge\frac{H_t}{16}-\frac98.
\]
The bounds in \Eqref{eq:stage2_bootstrap_conditions} justify both inequalities. The logistic derivative therefore satisfies, at any source that creates a new record,
\[
-\ell_{q,i}^{\prime(t)}
=\frac{1}{1+\exp\{y_{q,i}f_q(\mathbf W_q^{(t)},\mathbf x_{q,i})\}}
\le\exp(9/8-H_t/16).
\]
If there is no new record, $H_{t+1}=H_t$. Otherwise choose a source attaining $H_{t+1}$ and apply the last bound. In either case,
\[
0\le H_{t+1}-H_t
\le h_{\max}e^{9/8-H_t/16},
\qquad H_{t+1}-H_t\le h_{\max}\le1.
\]
To sum this nonlinear recurrence, exponentiate the historical maximum. The inequality $e^x-1\le xe^x$ gives
\begin{align*}
e^{H_{t+1}/16}-e^{H_t/16}
&=e^{H_t/16}\left(e^{(H_{t+1}-H_t)/16}-1\right)\\
&\le e^{H_t/16}\frac{H_{t+1}-H_t}{16}
e^{(H_{t+1}-H_t)/16}\\
&\le\frac{e^{19/16}}{16}h_{\max}.
\end{align*}
The last line uses the exponential increment bound and $H_{t+1}-H_t\le1$. Summing from $0$ to $t-1$, with $H_0=0$, gives
\begin{equation}
H_t\le16\log\left(1+\frac{e^{19/16}}{16}h_{\max}t\right).
\label{eq:stage2_historical_bound}
\end{equation}
The same calculation bounds $H_{t+1}$ during the induction. To check that it stays below $\alpha_\epsilon$ throughout the required horizon, use $n=K\bar n$ in the definition of $T_\epsilon$:
\[
h_{\max}T_\epsilon
\le\frac{2\eta\sigma_p^2d}{\bar n m}T_\epsilon
\le64a_\epsilon^2K^2/\epsilon+1.
\]
Here the final $1$ accounts for rounding $T_\epsilon$ upwards and uses $h_{\max}\le1$. The elementary bounds $a_\epsilon\le128\log(2K/\epsilon)$, $K^2/\epsilon\le(2K/\epsilon)^2$, and $[\log(2K/\epsilon)]^2\le(2K/\epsilon)^2$ imply
\[
\log\left(1+\frac{e^{19/16}}{16}h_{\max}T_\epsilon\right)
\le\log\left(2+2^{20}(2K/\epsilon)^4\right)
\le26\log(2K/\epsilon).
\]
In the last inequality, $2K/\epsilon\ge2$ lets us absorb the numerical constants into $22\log(2K/\epsilon)$ in addition to the displayed fourth power. Hence
\Eqref{eq:stage2_historical_bound} is at most $416\log(2K/\epsilon)\le\alpha_\epsilon=512\log(2K/\epsilon)$.

At time $t+1$, we have already proved equality in \Eqref{eq:stage2_exact_Psi_recursion} using the gates at time $t$. For every $r\in\mathcal R^\xi_{q,i}$ and every receiver $k$, the own-sample coefficient at $t+1$ is therefore nonnegative.

The initialization margin and the cross-noise bound now give
\[
\left\langle\mathbf w_{k,y_{q,i},r}^{(t+1)},
\boldsymbol\xi_{q,i}\right\rangle
\ge\frac{\sigma_0\|\boldsymbol\xi_{q,i}\|_2}{4}
-n\kappa H_{t+1}
\ge\frac{\sigma_0\|\boldsymbol\xi_{q,i}\|_2}{8}>0.
\]
The final inequality is exactly the last condition in \Eqref{eq:stage2_bootstrap_conditions}. This proves gate persistence at $t+1$ and closes the induction. In particular, $|\rho|\le\Psi\le\alpha_\epsilon$ proves both the positive and negative coefficient bounds in \Eqref{eq:stage2_noise_bounds}.

Unrolling \Eqref{eq:stage2_exact_Psi_recursion} from the zero initial coefficients gives the exact identity
\[
\Psi_{k,q,i}^{(t)}
=\frac{\eta\|\boldsymbol\xi_{q,i}\|_2^2}{\bar n m}
\sum_{s=0}^{t-1}[\mathbf M^{t-1-s}]_{kq}
(-\ell_{q,i}^{\prime(s)}).
\]
Unrolling the signal recursion uses the same loss derivatives and mixing weights. Dropping its activation factors, which belong to $[0,1]$, therefore gives
\begin{align*}
\gamma_{k,q,j,r}^{(t)}
&\le\frac{\eta\|\boldsymbol\mu_q\|_2^2}{\bar n m}
\sum_{i=1}^{\bar n}\sum_{s=0}^{t-1}
[\mathbf M^{t-1-s}]_{kq}(-\ell_{q,i}^{\prime(s)})\\
&=\sum_{i=1}^{\bar n}
\frac{\|\boldsymbol\mu_q\|_2^2}{\|\boldsymbol\xi_{q,i}\|_2^2}
\Psi_{k,q,i}^{(t)}
\le4\bar n\frac{\mu^2}{\sigma_p^2d}\alpha_\epsilon.
\end{align*}
The last inequality uses $\|\boldsymbol\mu_q\|_2^2=\mu^2$, $\|\boldsymbol\xi_{q,i}\|_2^2\ge\sigma_p^2d/4$, and the noise bound
just proved. Finally, $\langle\boldsymbol\mu_q,\boldsymbol\mu_k\rangle/
\|\boldsymbol\mu_q\|_2^2$ equals one for clients sharing client $k$'s signal and zero otherwise. Its sum over $q$ is $\chi_k$. Applying \Eqref{eq:signal_inner_product} and summing the coefficient bound with these weights gives \Eqref{eq:stage2_aggregated_signal}.
\end{proof}

\subsection{Convergence Analysis}
\begin{definition}
For a given precision $\epsilon > 0$, we define the reference optimal network parameters $\mathbf{W}^*$ globally. For each filter $r \in [m]$ and $j \in \{\pm 1\}$, the target weight is defined as
\begin{equation}\label{eq:reference-solution}
    \mathbf{w}_{j, r}^* = \mathbf{w}_{j, r}^{(0)} + a_{\epsilon} \sum_{l=1}^K \left( j  \cdot \chi_l  \cdot \frac{\bar n\boldsymbol{\mu}_l}{\sigma_p^2d} + \sum_{i=1}^{n_l} \mathbbm{1}(j=y_{l, i}) \frac{\boldsymbol{\xi}_{l, i}}{\|\boldsymbol{\xi}_{l, i}\|_2^2} \right)
\end{equation}
\end{definition}

\begin{lemma}\label{lem:distance_T1}
Under Assumption~\ref{assumption}, assume the mixing matrix $\mathbf{M}$ is doubly stochastic. Let $\lambda_2 \in [0, 1)$ denote the second largest eigenvalue of $\mathbf{M}$. Let $\mathbf{W}^*$ be the target weight defined in Equation \ref{eq:reference-solution}. At time step $T_1$, the Frobenius distance between the local model on any client $k \in [K]$ and the optimal reference model is bounded by
\begin{equation}
    \|\mathbf{W}_k^{(T_1)} - \mathbf{W}^*\|_F \leq O\!\left(
\frac{\eta\,\sigma_p\sqrt {Kd}}
{(1-\lambda_2)\sqrt m}\right) + \tilde O(\frac{K\sqrt{m\bar n}}{\sigma_p\sqrt d}).
\end{equation}
The first terms explicitly capture the topological consensus errors (initialization disagreement and dynamic gradient tracking error) unique to decentralized communication, while the third term corresponds to the centralized distance induced by feature learning and noise memorization.
\end{lemma}

\begin{proof}[\bf Proof of Lemma \ref{lem:distance_T1}]
    To bound the distance $\|\mathbf{W}_k^{(T_1)} - \mathbf{W}^*\|_F$, we introduce the virtual global average model $\bar{\mathbf{W}}^{(t)} = \frac{1}{K}\sum_{l=1}^K \mathbf{W}_l^{(t)}$. By applying the triangle inequality, we decouple the network topology effect from the optimization trajectory
    $$
    \begin{aligned}
        \|\mathbf{W}_k^{(T_1)} - \mathbf{W}^*\|_F 
        &\leq \underbrace{\left\| \mathbf{W}_k^{(T_1)} - \bar{\mathbf{W}}^{(T_1)} \right\|_F}_{\text{Term I: Dynamic Consensus Error}} + \underbrace{\left\| \bar{\mathbf{W}}^{(T_1)} - \mathbf{W}^* \right\|_F}_{\text{Term II: Global Feature Learning Distance}}.
    \end{aligned}
    $$

    The single-step local update is given by 
    $$
    \mathbf{W}_k^{(t+1)} = \sum_{l=1}^K \mathbf{M}_{kl} \mathbf{W}_l^{(t)} - \eta \nabla L_k(\mathbf{W}_k^{(t)}).
    $$
    Based on the updating rule and the definition of the virtual global average model, we have
    $$ 
    \begin{aligned}
    \bar{\mathbf{W}}^{(t+1)} &= \frac{1}{K} \sum_{k=1}^K \sum_{l=1}^K \mathbf{M}_{kl} \mathbf{W}_l^{(t)} - \frac{\eta}{K} \sum_{k=1}^K \nabla L_k(\mathbf{W}_k^{(t)}), \\
    &= \bar{\mathbf{W}}^{(t)} - \frac{\eta}{K} \sum_{k=1}^K \nabla L_k(\mathbf{W}_k^{(t)}).
    \end{aligned}
    $$
    
    By unrolling the D-SGD update rule for both the local weights and the global average weights from $t=0$ to $T_1$, we have
    $$
        \mathbf{W}_k^{(T_1)} = \sum_{l=1}^K [\mathbf{M}^{T_1}]_{k l} \mathbf{W}_l^{(0)} - \eta \sum_{\tau=0}^{T_1-1} \sum_{l=1}^K [\mathbf{M}^{T_1-1-\tau}]_{k l} \nabla L_l(\mathbf{W}_l^{(\tau)}).
    $$
    $$
        \bar{\mathbf{W}}^{(T_1)} = \frac{1}{K} \sum_{l=1}^K \mathbf{W}_l^{(0)} - \eta \sum_{\tau=0}^{T_1-1} \frac{1}{K} \sum_{l=1}^K \nabla L_l(\mathbf{W}_l^{(\tau)}).
    $$
Subtracting these identities yields
\begin{align*}
\mathbf W_k^{(T_1)}
-\overline{\mathbf W}^{(T_1)}
={}&
\sum_{l=1}^K
\left([\mathbf M^{T_1}]_{kl}-\frac1K\right)
\mathbf W_l^{(0)}
\\
&-\eta\sum_{\tau=0}^{T_1-1}\sum_{l=1}^K
\left([\mathbf M^{T_1-1-\tau}]_{kl}-\frac1K\right)
\nabla L_{\mathcal S_l}(\mathbf W_l^{(\tau)}).
\end{align*}
All clients share the same initialization. Consequently,
\[
\sum_{l=1}^K
\left([\mathbf M^{T_1}]_{kl}-\frac1K\right)
\mathbf W_l^{(0)}
=
\left(
\sum_{l=1}^K[\mathbf M^{T_1}]_{kl}-1
\right)\overline{\mathbf W}^{(0)}
=\mathbf 0.
\]
Thus the initial-disagreement term vanishes exactly.

We next bound the local gradients explicitly. For each sample $(\mathbf x_{l,i},y_{l,i})$ and filter $(j,r)$,
\begin{align*}
&\nabla_{\mathbf w_{l,j,r}}
\ell\bigl(
y_{l,i}f_l(\mathbf W_l^{(\tau)},\mathbf x_{l,i})
\bigr)
\\
&\quad=
\frac{j y_{l,i}\ell_{l,i}^{\prime(\tau)}}{m}
\Bigl[
\sigma'\bigl(
\langle\mathbf w_{l,j,r}^{(\tau)},
y_{l,i}\boldsymbol\mu_l\rangle
\bigr)y_{l,i}\boldsymbol\mu_l
+
\sigma'\bigl(
\langle\mathbf w_{l,j,r}^{(\tau)},
\boldsymbol\xi_{l,i}\rangle
\bigr)\boldsymbol\xi_{l,i}
\Bigr].
\end{align*}
Using $\langle\boldsymbol\mu_l,\boldsymbol\xi_{l,i}\rangle=0$, $|\ell_{l,i}^{\prime(\tau)}|\le1$, and $0\le\sigma'\le1$, and summing over the $2m$ filters, we obtain
\begin{align*}
\left\|
\nabla_{\mathbf W_l}
\ell\bigl(
y_{l,i}f_l(\mathbf W_l^{(\tau)},\mathbf x_{l,i})
\bigr)
\right\|_F^2
&\le
\frac{2}{m}
\left(\mu^2+\|\boldsymbol\xi_{l,i}\|_2^2\right)
\\
&\le \frac{6\sigma_p^2d}{m}.
\end{align*}
Since the full-batch gradient is the average of these sample gradients, convexity of the squared norm gives
\begin{align*}
\|\nabla L_{\mathcal S_l}(\mathbf W_l^{(\tau)})\|_F^2
&\le
\frac1{\bar n}\sum_{i=1}^{\bar n}
\left\|
\nabla_{\mathbf W_l}
\ell\bigl(
y_{l,i}f_l(\mathbf W_l^{(\tau)},\mathbf x_{l,i})
\bigr)
\right\|_F^2
\\
&\le \frac{6\sigma_p^2d}{m}.
\end{align*}

Let $\mathbf J=\mathbf1\mathbf1^\top/K$. For every integer $h\ge0$, symmetry and the spectral assumption imply
\[
\left(
\sum_{l=1}^K
\left|[\mathbf M^h]_{kl}-\frac1K\right|^2
\right)^{1/2}
=
\|\mathbf e_k^\top(\mathbf M^h-\mathbf J)\|_2
\le \lambda_2^h,
\]
where the right-hand side is interpreted as $1$ when $h=0$.

Applying the triangle inequality and Cauchy--Schwarz therefore gives
\begin{align*}
\|\mathbf W_k^{(T_1)}
-\overline{\mathbf W}^{(T_1)}\|_F
&\le
\eta\sum_{\tau=0}^{T_1-1}
\left\|
\sum_{l=1}^K
\left([\mathbf M^{T_1-1-\tau}]_{kl}-\frac1K\right)
\nabla L_{\mathcal S_l}(\mathbf W_l^{(\tau)})
\right\|_F
\\
&\le
\eta\sum_{\tau=0}^{T_1-1}
\left(
\sum_{l=1}^K
\left|[\mathbf M^{T_1-1-\tau}]_{kl}-\frac1K\right|^2
\right)^{1/2}\left(
\sum_{l=1}^K
\|\nabla L_{\mathcal S_l}(\mathbf W_l^{(\tau)})\|_F^2
\right)^{1/2}
\\
&\le
\eta\sqrt{\frac{6K\sigma_p^2d}{m}}
\sum_{\tau=0}^{T_1-1}\lambda_2^{T_1-1-\tau}=
\eta\sqrt{\frac{6K\sigma_p^2d}{m}}
\frac{1-\lambda_2^{T_1}}{1-\lambda_2}
\\
&\le
\frac{\eta}{1-\lambda_2}
\sqrt{\frac{6K\sigma_p^2d}{m}}.
\end{align*}
We further decompose
\begin{align*}
\|\overline{\mathbf W}^{(T_1)}-\mathbf W^*\|_F
&\le
\|\overline{\mathbf W}^{(T_1)}
-\overline{\mathbf W}^{(0)}\|_F
+
\|\overline{\mathbf W}^{(0)}-\mathbf W^*\|_F.
\end{align*}
Define the averaged coefficients by
\[
\bar\gamma_{q,j,r}^{(t)}
=\frac1K\sum_{k=1}^K\gamma_{k,q,j,r}^{(t)},
\qquad
\bar\rho_{q,j,r,i}^{(t)}
=\frac1K\sum_{k=1}^K\rho_{k,q,j,r,i}^{(t)}
=\bar\psi_{q,j,r,i}^{(t)}
+\bar\phi_{q,j,r,i}^{(t)},
\]
where $\bar\psi$ and $\bar\phi$ are defined by the same receiver averages. Averaging the signal--noise decomposition gives
\begin{align*}
\overline{\mathbf w}_{j,r}^{(T_1)}
-\mathbf w_{j,r}^{(0)}
={}
j\sum_{q=1}^K
\bar\gamma_{q,j,r}^{(T_1)}
\frac{\boldsymbol\mu_q}{\mu^2}+
\sum_{q=1}^K\sum_{i=1}^{\bar n}
\bar\rho_{q,j,r,i}^{(T_1)}
\frac{\boldsymbol\xi_{q,i}}
{\|\boldsymbol\xi_{q,i}\|_2^2}.
\end{align*}

Column stochasticity of $\mathbf M$ implies that the mixing operation preserves each receiver average. Averaging the coefficient recursions and using $0\le-\ell'\le1$ and $0\le\sigma'\le1$ yields
\[
0\le
\bar\gamma_{q,j,r}^{(t+1)}
-\bar\gamma_{q,j,r}^{(t)}
\le \frac{\eta\mu^2}{Km},
\]
and
\[
\left|
\bar\rho_{q,j,r,i}^{(t+1)}
-\bar\rho_{q,j,r,i}^{(t)}
\right|
\le
\frac{\eta\|\boldsymbol\xi_{q,i}\|_2^2}
{K\bar n m}.
\]
All coefficients start from zero. Since $T_1\le c_TK\bar n m/(\eta\sigma_p^2d)$, telescoping gives
\begin{align*}
0\le \bar\gamma_{q,j,r}^{(T_1)}
&\le
\frac{\eta T_1\mu^2}{Km}
\le \frac{c_T\bar n\mu^2}{\sigma_p^2d},
\\
|\bar\rho_{q,j,r,i}^{(T_1)}|
&\le
\frac{\eta T_1\|\boldsymbol\xi_{q,i}\|_2^2}
{K\bar n m}
\le
\frac{c_T\|\boldsymbol\xi_{q,i}\|_2^2}{\sigma_p^2d}.
\end{align*}

For the signal contribution, the triangle inequality gives
\begin{align*}
\sum_{j,r}
\left\|
j\sum_{q=1}^K
\bar\gamma_{q,j,r}^{(T_1)}
\frac{\boldsymbol\mu_q}{\mu^2}
\right\|_2^2
\le
2m\left(
\frac{c_TK\bar n\mu}{\sigma_p^2d}
\right)^2=
\frac{2c_T^2mn^2\mu^2}{\sigma_p^4d^2}
\le
\frac{2c_T^2mn}{K\sigma_p^2d},
\end{align*}
where the last step uses $\sigma_p^2d\ge Kn\mu^2$.

For the noise contribution, Lemma~\ref{l2} gives the uniform bound
\[
\left\|
\sum_{q,i}c_{q,i}
\frac{\boldsymbol\xi_{q,i}}{\|\boldsymbol\xi_{q,i}\|_2^2}
\right\|_2^2
\le
\frac54\sum_{q,i}
\frac{c_{q,i}^2}{\|\boldsymbol\xi_{q,i}\|_2^2}
\]
for every coefficient vector $(c_{q,i})$, including coefficients selected by training. 

Consequently, for each $(j,r)$,
\begin{align*}
\left\|
\sum_{q,i}
\bar\rho_{q,j,r,i}^{(T_1)}
\frac{\boldsymbol\xi_{q,i}}
{\|\boldsymbol\xi_{q,i}\|_2^2}
\right\|_2^2
\le
\frac54\sum_{q,i}
\frac{|\bar\rho_{q,j,r,i}^{(T_1)}|^2}
{\|\boldsymbol\xi_{q,i}\|_2^2}\le
\frac{5c_T^2}{4\sigma_p^4d^2}
\sum_{q,i}\|\boldsymbol\xi_{q,i}\|_2^2
\le
\frac{5c_T^2n}{2\sigma_p^2d}.
\end{align*}
Summing over the $2m$ filters gives
\[
\sum_{j,r}
\left\|
\sum_{q,i}
\bar\rho_{q,j,r,i}^{(T_1)}
\frac{\boldsymbol\xi_{q,i}}
{\|\boldsymbol\xi_{q,i}\|_2^2}
\right\|_2^2
\le
\frac{5c_T^2mn}{\sigma_p^2d}.
\]
All noise vectors are orthogonal to all signal vectors.
Hence the squared signal and noise contributions add exactly, so
\begin{align*}
\|\overline{\mathbf W}^{(T_1)}
-\overline{\mathbf W}^{(0)}\|_F^2
\le
\left(5+\frac2K\right)
\frac{c_T^2mn}{\sigma_p^2d}\le
\frac{7c_T^2mn}{\sigma_p^2d}.
\end{align*}

We now bound the reference-solution distance. Recall from \Eqref{eq:reference-solution} that
\[
\mathbf w_{j,r}^*-\mathbf w_{j,r}^{(0)}
=
\frac{a_\epsilon j\bar n}{\sigma_p^2d}
\sum_{q=1}^K\chi_q\boldsymbol\mu_q
+
a_\epsilon\sum_{q,i}
\mathbf1\{y_{q,i}=j\}
\frac{\boldsymbol\xi_{q,i}}
{\|\boldsymbol\xi_{q,i}\|_2^2}.
\]
Since $1\le\chi_q\le K$,
\[
\left\|\sum_{q=1}^K\chi_q\boldsymbol\mu_q\right\|_2
\le \mu\sum_{q=1}^K\chi_q
\le \mu K^2.
\]
Thus the squared signal contribution, summed over all filters, is
bounded by
\begin{align*}
\sum_{j,r}
\left\|
\frac{a_\epsilon j\bar n}{\sigma_p^2d}
\sum_q\chi_q\boldsymbol\mu_q
\right\|_2^2
\le
\frac{2ma_\epsilon^2\bar n^2\mu^2K^4}
{\sigma_p^4d^2}\le
\frac{2ma_\epsilon^2Kn}{\sigma_p^2d}.
\end{align*}
For the noise contribution, applying the same Gram bound gives
\begin{align*}
\sum_{j,r}
\left\|
a_\epsilon\sum_{q,i}
\mathbf1\{y_{q,i}=j\}
\frac{\boldsymbol\xi_{q,i}}
{\|\boldsymbol\xi_{q,i}\|_2^2}
\right\|_2^2\le
\frac{5a_\epsilon^2}{4}
\sum_{j,r}\sum_{q,i}
\frac{\mathbf1\{y_{q,i}=j\}}
{\|\boldsymbol\xi_{q,i}\|_2^2}
\le
\frac{5ma_\epsilon^2n}{\sigma_p^2d}.
\end{align*}
Here the equality uses $\sum_{j\in\{\pm1\}}\mathbf1\{y_{q,i}=j\}=1$.
By signal--noise orthogonality,
\begin{align*}
\|\mathbf W^*-\overline{\mathbf W}^{(0)}\|_F^2
\le
\frac{ma_\epsilon^2(2Kn+5n)}{\sigma_p^2d}\le
\frac{8ma_\epsilon^2Kn}{\sigma_p^2d}.
\end{align*}
Therefore,
\[
\mathrm{Term~II}
\le
\frac{\sqrt7\,c_T\sqrt{mn}}{\sigma_p\sqrt d}
+
\frac{\sqrt8\,a_\epsilon\sqrt{mKn}}{\sigma_p\sqrt d}.
\]

Combining the estimates for Terms I and II yields
\begin{align*}
\|\mathbf W_k^{(T_1)}-\mathbf W^*\|_F
&\le
\frac{\eta}{1-\lambda_2}
\sqrt{\frac{6K\sigma_p^2d}{m}}
+
\frac{\sqrt7\,c_T\sqrt{mn}}{\sigma_p\sqrt d}
+
\frac{\sqrt8\,a_\epsilon\sqrt{mKn}}{\sigma_p\sqrt d}
\\
&=
O\!\left(
\frac{\eta\sqrt K\,\sigma_p\sqrt d}
{(1-\lambda_2)\sqrt m}
+
\frac{a_\epsilon\sqrt{mKn}}{\sigma_p\sqrt d}
\right),
\end{align*}
where we used $c_T\le1$, $a_\epsilon\ge1$, and $K\ge1$.
This proves \ref{lem:distance_T1}. Since $n=K\bar n$ and $a_\epsilon=O(\log(8/\epsilon))$, the second term can equivalently be written as $\widetilde O(K\sqrt{m\bar n}/(\sigma_p\sqrt d))$.
\end{proof}

\begin{lemma}\label{lemma:inner_product}
For all $k \in [K], i \in [n_k]$, and $t \in [0, T_{\epsilon}]$, we have the following under Assumption~\ref{assumption}, 
\begin{equation}
    y_{k,i} \langle \nabla f_k(W_k^{(t)}, \boldsymbol{x}_{k,i}), \mathbf{W}^* \rangle \ge \log(8/\epsilon).
\end{equation}
\end{lemma}

\begin{proof}
Fix $(k,i)$ and expand the directional derivative:
\begin{align*}
y_{k,i}\langle\nabla f_k(\mathbf W_k^{(t)},\mathbf x_{k,i}),
\mathbf W^*\rangle
={}&\frac1m\sum_{j,r}
\sigma'\!\left(\langle\mathbf w_{k,j,r}^{(t)},
y_{k,i}\boldsymbol\mu_k\rangle\right)
\langle\boldsymbol\mu_k,j\mathbf w_{j,r}^*\rangle\\
&+\frac1m\sum_{j,r}
\sigma'\!\left(\langle\mathbf w_{k,j,r}^{(t)},
\boldsymbol\xi_{k,i}\rangle\right)
\langle y_{k,i}\boldsymbol\xi_{k,i},j\mathbf w_{j,r}^*\rangle.
\end{align*}
We now substitute \Eqref{eq:reference-solution} into the two signed projections in this display. Orthogonality of the signal and noise subspaces gives
\begin{align*}
\langle\boldsymbol\mu_k,j\mathbf w_{j,r}^*\rangle
={}&j\langle\boldsymbol\mu_k,\mathbf w_{j,r}^{(0)}\rangle
+\frac{a_\epsilon\bar n}{\sigma_p^2d}
\sum_q\chi_q\langle\boldsymbol\mu_k,\boldsymbol\mu_q\rangle,\\
\langle y_{k,i}\boldsymbol\xi_{k,i},j\mathbf w_{j,r}^*\rangle
={}&y_{k,i}j\langle\boldsymbol\xi_{k,i},\mathbf w_{j,r}^{(0)}\rangle +a_\epsilon y_{k,i}j\sum_{q,h:y_{q,h}=j}
\frac{\langle\boldsymbol\xi_{k,i},\boldsymbol\xi_{q,h}\rangle}
{\|\boldsymbol\xi_{q,h}\|_2^2}.
\end{align*}
The signal increment is nonnegative because the signal directions are
either identical or orthogonal:
\[
\frac{a_\epsilon\bar n}{\sigma_p^2d}
\sum_{q=1}^K\chi_q\langle\boldsymbol\mu_k,\boldsymbol\mu_q\rangle
\ge0.
\]
It can therefore be dropped in a lower bound. For the noise increment, the term $(q,h)=(k,i)$ appears exactly when $j=y_{k,i}$, and its normalized inner product is $1$. Every other term has absolute value at most $\kappa$ by Lemma~\ref{l2}. Separating the self-term gives
\[
a_\epsilon y_{k,i}j\sum_{q,h:y_{q,h}=j}
\frac{\langle\boldsymbol\xi_{k,i},\boldsymbol\xi_{q,h}\rangle}
{\|\boldsymbol\xi_{q,h}\|_2^2}
\ge
\begin{cases}
a_\epsilon(1-2n\kappa),&j=y_{k,i},\\
-2a_\epsilon n\kappa,&j=-y_{k,i}.
\end{cases}
\]
Here $2n\kappa$ uniformly bounds the sum of cross-example errors in either branch.

By \Eqref{eq:stage2_noise_gates}, at least $m/8$ matching filters remain active. Each contributes at least $a_\epsilon(1-2n\kappa)$. Any remaining matching filters contribute nonnegatively. In the opposite branch, at most $m$ filters are active, each costing at most $2a_\epsilon n\kappa$.

After the factor $1/m$ in the directional derivative, the total noise increment is consequently at least
\[
a_\epsilon\{\tfrac18(1-2n\kappa)-2n\kappa\}
\ge\frac{a_\epsilon}{16},
\]
where $n\kappa\le1/64$.
Finally, each initialized signal projection has absolute value at most $\beta_\mu$, and each initialized noise projection at most $\beta_\xi$. There are $2m$ filters and all gate values lie in $[0,1]$, so their total contribution is at least $-2\beta_\mu-2\beta_\xi>-1$. Combining the three contributions gives
\[
y_{k,i}\langle\nabla f_k(\mathbf W_k^{(t)},\mathbf x_{k,i}),
\mathbf W^*\rangle
\ge\frac{a_\epsilon}{16}-1
=\log(8/\epsilon).
\]
\end{proof}
\begin{lemma}[One-step local-distance potential bound]
\label{lemma:lyapunov_decrease}
For full-batch DGD, define
\begin{equation}
V_t=\frac1K\sum_{k=1}^K
\|\mathbf W_k^{(t)}-\mathbf W^*\|_F^2.
\label{eq:local-distance-potential}
\end{equation}
If $0<\eta\le m(1+\lambda_{\min}(\mathbf M))/
[4(\mu^2+2\sigma_p^2d)]$, then, for every
$0\le t<T_\epsilon$,
\begin{equation}
V_{t+1}\le V_t-\eta L_{\mathcal S}^{(t)}
+\frac{\eta\epsilon}{4}.
\label{eq:average-potential-descent}
\end{equation}
\end{lemma}

\begin{proof}
Write $\mathbf G_k^{(t)}=
\nabla L_{\mathcal S_k}(\mathbf W_k^{(t)})$ in this proof. The ReLU network is positively homogeneous of degree one, so $\langle\nabla f_k(\mathbf W_k,\mathbf x),\mathbf W_k\rangle
=f_k(\mathbf W_k,\mathbf x)$. Convexity of the scalar logistic loss and Lemma~\ref{lemma:inner_product} imply
\begin{align*}
\langle\mathbf G_k^{(t)},\mathbf W_k^{(t)}-\mathbf W^*\rangle
\ge{}&L_{\mathcal S_k}(\mathbf W_k^{(t)})
-\frac1{\bar n}\sum_i\ell\!\left(y_{k,i}\langle
\nabla f_k(\mathbf W_k^{(t)},\mathbf x_{k,i}),\mathbf W^*\rangle
\right)\\
\ge{}&L_{\mathcal S_k}(\mathbf W_k^{(t)})-\frac\epsilon8.
\end{align*}
The final inequality uses $\ell(z)\le e^{-z}$.
For the scalar logistic loss,
\[
|\ell'(z)|^2\le |\ell'(z)|
=\frac{e^{-z}}{1+e^{-z}}\le\log(1+e^{-z})=\ell(z).
\]
Retaining this loss factor in the single-example gradient estimate,
and using Jensen's inequality and the orthogonality of the two
patches, yields
\begin{equation}
\begin{aligned}
\|\mathbf G_k^{(t)}\|_F^2
&\le\frac1{\bar n}\sum_i
\frac{2(\mu^2+\|\boldsymbol\xi_{k,i}\|_2^2)}m
|\ell_{k,i}^{\prime(t)}|^2\\
&\le\frac{2(\mu^2+2\sigma_p^2d)}{m}
L_{\mathcal S_k}(\mathbf W_k^{(t)}).
\end{aligned}
\label{eq:gradient-loss-self-bound}
\end{equation}

We next exploit mixing directly within $V_t$. Let $\mathbf M=\mathbf U\operatorname{diag}(\lambda_1,\ldots,\lambda_K)
\mathbf U^\top$, where $\mathbf U$ is orthogonal and $0\le\lambda_a\le1$. For each eigenmode $a$, denote, only in this
calculation,
\[
\mathbf E_a=\sum_k U_{ka}(\mathbf W_k^{(t)}-\mathbf W^*),
\qquad
\mathbf G_a=\sum_k U_{ka}\mathbf G_k^{(t)}.
\]
Row stochasticity ensures that the transformed error after one update is $\lambda_a\mathbf E_a-\eta\mathbf G_a$. Completing the square gives, for every $\lambda\in[0,1]$,
\begin{align*}
\|\lambda\mathbf E-\eta\mathbf G\|_F^2
={}&\|\mathbf E\|_F^2-2\eta\langle\mathbf E,\mathbf G\rangle
+\eta^2\|\mathbf G\|_F^2\\
&-(1-\lambda^2)
\left\|\mathbf E-\frac{\eta}{1+\lambda}\mathbf G\right\|_F^2
+\eta^2\frac{1-\lambda}{1+\lambda}\|\mathbf G\|_F^2\\
\le{}&\|\mathbf E\|_F^2-2\eta\langle\mathbf E,\mathbf G\rangle
+\frac{2\eta^2}{1+\lambda}\|\mathbf G\|_F^2.
\end{align*}
This also holds at $\lambda=1$; no division by a spectral gap occurs. Summing over eigenmodes and using the orthogonality of $\mathbf U$ yields
\begin{align}
V_{t+1}
&\le V_t-\frac{2\eta}{K}\sum_k
\langle\mathbf G_k^{(t)},\mathbf W_k^{(t)}-\mathbf W^*\rangle
+\frac{2\eta^2}{K(1+\lambda_{\min}(\mathbf M))}
\sum_k\|\mathbf G_k^{(t)}\|_F^2
\label{eq:matrix-mixing-bound}\\
&\le V_t-
\left(2\eta-\frac{4\eta^2(\mu^2+2\sigma_p^2d)}
{m(1+\lambda_{\min}(\mathbf M))}\right)
L_{\mathcal S}^{(t)}+\frac{\eta\epsilon}{4}.
\notag
\end{align}
The stated step-size bound proves \Eqref{eq:average-potential-descent}.
\end{proof}

\begin{proof}[Proof of Theorem~\ref{thm:training_convergence}]
The first term of the base step-size bound implies the sufficient step size of Lemma~\ref{lemma:lyapunov_decrease}. Sum \Eqref{eq:average-potential-descent} from $t=0$ to $T-1$ and discard the nonnegative final potential. Shared initialization and \ref{lem:distance_T1} give $V_0\le8ma_\epsilon^2Kn/(\sigma_p^2d)$. Thus, for every $1\le T\le T_\epsilon$,
\begin{equation}\label{eq:average-loss-bound}
\frac1T\sum_{t=0}^{T-1}L_{\mathcal S}^{(t)}
\le\frac{8ma_\epsilon^2Kn}{\eta T\sigma_p^2d}
+\frac\epsilon4.
\end{equation}
With
\[
T_\epsilon
=\left\lceil\frac{32ma_\epsilon^2Kn}
{\eta\epsilon\sigma_p^2d}\right\rceil,
\]
the right-hand side is at most $\epsilon/2$.
Moreover, $T_1\le T_\epsilon/8$. Since all training losses are nonnegative,
\[
\frac1{T_\epsilon-T_1}
\sum_{t=T_1}^{T_\epsilon-1}L_{\mathcal S}^{(t)}
\le\frac{T_\epsilon}{T_\epsilon-T_1}\frac\epsilon2
\le\frac{4\epsilon}{7}<\epsilon.
\]
There is therefore one common integer $t_*\in[T_1,T_\epsilon)$ such that $L_{\mathcal S}^{(t_*)}\le\epsilon$.
The probability statement follows from the common geometry event. This conclusion concerns the average of the local training losses at the same iteration; it does not assert that each local loss is at most $\epsilon$.
\end{proof}

\subsection{Generalization analysis}

\begin{lemma}[Bounded logits through $T_1$]\label{lem:stage1-logits}
Let
$T_1=\lfloor c_T n m/(\eta\sigma_p^2d)\rfloor$,
where $c_T>0$ is a sufficiently small universal constant.
Under the common conditions and \eqref{eq:feature-mixing-step},
$T_1\ge1$, and every $0\le t\le T_1$
satisfies
\[
|f_k(\mathbf W_k^{(t)},\mathbf x_{k,i})|\le2,\qquad
C_1\le-\ell_{k,i}^{\prime(t)}\le1,
\qquad C_1=(1+e^2)^{-1}.
\]
\end{lemma}
\begingroup
\begin{proof}
The unconditional coefficient estimates
\eqref{eq:early-gamma-upper}--\eqref{eq:early-noise-upper} were established
in the preceding short-window proof and hold at all times.
The longer window is possible because each source coefficient is
distributed across the clients. To quantify this, write
$\mathbf J=\mathbf1\mathbf1^\top/K$ for the projection onto consensus.
Symmetry and positive semidefiniteness imply that every eigenvalue on
the orthogonal complement of $\mathbf1$ lies in $[0,\lambda_2]$.
Hence, for $s\ge0$,
\begin{align*}
|[\mathbf M^s]_{kq}-1/K|
&\le\|\mathbf M^s-\mathbf J\|_2\le\lambda_2^s,\\
[\mathbf A_T]_{kq}
&\le\frac{T}{K}+\sum_{s=0}^{T-1}\lambda_2^s
\le\frac{T}{K}+\frac{1}{1-\lambda_2}.
\end{align*}
We use this entrywise bound for the coefficient of the training
vector itself. For the cross terms we continue to use the row-sum
identity $\sum_{q}[\mathbf A_T]_{kq}=T$.

By the signal geometry and $\sum_{k'}[\mathbf M^s]_{kk'}=1$,
\[
|\langle\mathbf w_{k,j,r}^{(T)},\boldsymbol\mu_q\rangle|
\le\beta_\mu+\frac{\eta\mu^2T}{m}.
\]
For any training noise vector, its own coefficient and the remaining
cross terms instead give
\begin{align*}
|\langle\mathbf w_{k,j,r}^{(T)},\boldsymbol\xi_{q,i}\rangle|
&\le\beta_\xi+\Psi_{k,q,i}^{(T)}
+\kappa\sum_{(k',i')\ne(q,i)}\Psi_{k,k',i'}^{(T)}\\*
&\le\beta_\xi+
\frac{2\eta\sigma_p^2d}{\bar n m}[\mathbf A_T]_{kq}
+\frac{2\kappa\eta\sigma_p^2dT}{m}\\*
&\le\beta_\xi+
\frac{2\eta\sigma_p^2d}{\bar n m}
\left(\frac{T}{K}+\frac{1}{1-\lambda_2}\right)
+\frac{2\kappa\eta\sigma_p^2dT}{m}.
\end{align*}
This is the same intermediate bound as in the short-window proof.
There we used $[\mathbf A_T]_{kq}\le T$; here the spectral estimate
sharpens the own-vector term for the longer window. The cross term
still uses $\sum_{k'}[\mathbf A_T]_{kk'}=T$ and is unchanged.

For $T\le T_1$, the definition of $T_1$ and
$d\ge K n\mu^2/\sigma_p^2$ give
\[
\frac{\eta\mu^2T}{m}
\le\frac{c_Tn\mu^2}{\sigma_p^2d}\le\frac{c_T}{K},
\qquad
\frac{\eta\sigma_p^2dT}{\bar n m K}\le c_T,
\qquad
\frac{\kappa\eta\sigma_p^2dT}{m}\le c_T\kappa n.
\]
The remaining transient term is small because
\eqref{eq:feature-mixing-step} gives
\[
\frac{\eta\sigma_p^2d}{\bar n m(1-\lambda_2)}
\le c_\eta.
\]
Therefore, the signal and noise preactivations are bounded respectively by
\[
\beta_\mu+c_T/K,
\qquad
\beta_\xi+2c_T+2c_\eta+2c_T\kappa n.
\]
Choose $c_T,c_\eta$ sufficiently small, with
$c_\eta\le c_T/2$. Then these quantities are at most one, and
\[
\frac{c_Tnm}{\eta\sigma_p^2d}
\ge\frac{c_TK}{c_\eta(1-\lambda_2)}\ge2,
\]
so $T_1\ge1$ even after taking the floor.
Each branch output belongs to $[0,2]$, so the logit lies in $[-2,2]$.
As in the short-window proof, substituting this into
$-\ell'=(1+e^{yf})^{-1}$ proves the derivative bound.
\end{proof}

\begin{lemma}[Signal retained after $T_1$]
\label{lem:retained-signal}
Under the assumptions of Lemma~\ref{lem:stage2_induction} and
the additional long-window condition \eqref{eq:feature-mixing-step},
for every $T_1\le t\le T_\epsilon$, every client $k$, every
$j\in\{-1,+1\}$, and every $r\in\mathcal R_{k,j}^{\mu}$,
\begin{equation}
\label{eq:retained-signal}
j\langle\mathbf w_{k,j,r}^{(t)}-\mathbf w_{j,r}^{(0)},
\boldsymbol\mu_k\rangle
\ge c\bar n\chi_k\frac{\mu^2}{\sigma_p^2d}.
\end{equation}
Also, for every filter,
\begin{equation}
\label{eq:late-noise-energy}
\|\mathbf H\mathbf w_{k,j,r}^{(t)}\|_2^2
\le C\left(\sigma_0^2d+
\frac{n\alpha_\epsilon^2}{\sigma_p^2d}\right).
\end{equation}
The noise bound \eqref{eq:late-noise-energy} holds under the
assumptions of Lemma~\ref{lem:stage2_induction} for every
$0\le t\le T_\epsilon$, without the additional condition
\eqref{eq:feature-mixing-step}.
\end{lemma}

\begin{proof}
We first establish the signal accumulated by time $T_1$.
Fix a source $q$, a branch $j$, and an initially aligned filter
$r\in\mathcal R_{q,j}^{\mu}$. Signal--noise orthogonality and
nonnegative signal coefficients give, at the source $q$,
\[
j\langle\mathbf w_{q,j,r}^{(t)},\boldsymbol\mu_q\rangle
=j\langle\mathbf w_{j,r}^{(0)},\boldsymbol\mu_q\rangle
+\sum_{l=1}^K\gamma_{q,l,j,r}^{(t)}
\frac{\langle\boldsymbol\mu_l,\boldsymbol\mu_q\rangle}{\mu^2}>0.
\]
Thus its signal gate is active on every source example with label $j$.
On the common geometry event, there are at least $\bar n/3$ such
examples. For $t<T_1$, Lemma~\ref{lem:stage1-logits} gives
$-\ell_{q,i}^{\prime(t)}\ge C_1$.
The signal recursion therefore adds at least
$\eta C_1\mu^2/(3m)$ at the source $q$ in each step, while its
unconditional upper increment is $\eta\mu^2/m$.
Starting from zero and unrolling the recursion, an increment at time
$t$ is propagated by $\mathbf M^{T-1-t}$. Consequently, for every
receiver $k$ and every integer $1\le T\le T_1$,
\begin{equation}\label{eq:early-gamma-lower}
\frac{\eta C_1\mu^2}{3m}[\mathbf A_T]_{kq}
\le\gamma_{k,q,j,r}^{(T)}
\le\frac{\eta\mu^2}{m}[\mathbf A_T]_{kq}.
\end{equation}
This signal estimate does not require the quantitative
initialization lower bound.

We next show that subsequent mixing preserves enough of this signal.
Since the signal injections are nonnegative, iterating the recursion
from $T_1$ to $t$ and discarding the new injections gives
\[
\gamma_{k,q,j,r}^{(t)}
\ge\sum_{l=1}^K[\mathbf M^{t-T_1}]_{kl}
\gamma_{l,q,j,r}^{(T_1)}.
\]
An individual receiver's coefficient need not be monotone, so we
control the redistribution of all coefficients accumulated by $T_1$.
If $r\in\mathcal R_{k,j}^{\mu}$ and
$\langle\boldsymbol\mu_k,\boldsymbol\mu_q\rangle>0$,
the signal geometry gives $\boldsymbol\mu_q=\boldsymbol\mu_k$,
and hence $r\in\mathcal R_{q,j}^{\mu}$.
We may therefore apply \eqref{eq:early-gamma-lower} to every source
contributing to the signal at client $k$.
Combining this estimate with the preceding propagation inequality yields
\begin{align*}
&j\langle\mathbf w_{k,j,r}^{(t)}-\mathbf w_{j,r}^{(0)},
\boldsymbol\mu_k\rangle\\
&\quad=\sum_{q=1}^K\gamma_{k,q,j,r}^{(t)}
\frac{\langle\boldsymbol\mu_k,\boldsymbol\mu_q\rangle}{\mu^2}\\
&\quad\ge\frac{\eta C_1\mu^2}{3m}
\sum_{q=1}^K
\left[\mathbf M^{t-T_1}\mathbf A_{T_1}\right]_{kq}
\frac{\langle\boldsymbol\mu_k,\boldsymbol\mu_q\rangle}{\mu^2}.
\end{align*}

Write $\mathbf J=\mathbf1\mathbf1^\top/K$.
Separating the stationary part of each matrix power gives
\begin{align*}
\mathbf M^{t-T_1}\mathbf A_{T_1}-T_1\mathbf J
&=\sum_{s=0}^{T_1-1}
(\mathbf M^{t-T_1+s}-\mathbf J),\\
\left\|\mathbf M^{t-T_1}\mathbf A_{T_1}
-T_1\mathbf J\right\|_2
&\le\sum_{s=0}^{T_1-1}\lambda_2^{t-T_1+s}
\le\frac{1}{1-\lambda_2}.
\end{align*}
The residual matrix annihilates $\mathbf1$, so its contribution is
unchanged if we center each signal similarity by $\chi_k/K$.
Since the similarities are either zero or one,
\[
\sum_{q=1}^K\left(
\frac{\langle\boldsymbol\mu_k,\boldsymbol\mu_q\rangle}{\mu^2}
-\frac{\chi_k}{K}\right)^2
=\chi_k\left(1-\frac{\chi_k}{K}\right).
\]
Cauchy--Schwarz therefore bounds the weighted sum from below by
\[
\frac{T_1\chi_k}{K}
-\frac{\sqrt{\chi_k(1-\chi_k/K)}}{1-\lambda_2}.
\]
Choose the constant $c_\eta$ in \eqref{eq:feature-mixing-step}
so that $c_\eta\le c_T/8$.
Using $n=K\bar n$ and the definition of $T_1$, the same condition gives
\[
\frac{c_Tnm}{\eta\sigma_p^2d}
\ge\frac{c_TK}{c_\eta(1-\lambda_2)}\ge2.
\]
Taking the floor thus loses at most a factor of two, and
\[
T_1(1-\lambda_2)\ge\frac{c_TK}{2c_\eta}\ge4K.
\]
As $1\le\chi_k\le K$, it follows that
\[
\frac{\sqrt{\chi_k(1-\chi_k/K)}}{1-\lambda_2}
\le\frac{\sqrt{\chi_k}}{1-\lambda_2}
\le\frac{T_1\chi_k}{4K}.
\]
In particular, the weighted sum is at least $T_1\chi_k/(2K)$.
Hence
\[
j\langle\mathbf w_{k,j,r}^{(t)}-\mathbf w_{j,r}^{(0)},
\boldsymbol\mu_k\rangle
\ge\frac{\eta C_1\mu^2T_1\chi_k}{6Km}
\ge\frac{C_1c_T}{12}
\bar n\chi_k\frac{\mu^2}{\sigma_p^2d},
\]
which proves \eqref{eq:retained-signal}.

Finally, we bound the noise energy.
Since $\mathbf H$ removes every learned signal term,
the decomposition gives
\[
\mathbf H(\mathbf w_{k,j,r}^{(t)}-\mathbf w_{j,r}^{(0)})
=\sum_{q,i}
\frac{\rho_{k,q,j,r,i}^{(t)}}{\|\boldsymbol\xi_{q,i}\|_2}
\frac{\boldsymbol\xi_{q,i}}{\|\boldsymbol\xi_{q,i}\|_2}.
\]
The normalized-noise Gram matrix has operator norm at most $5/4$.
Lemma~\ref{lem:stage2_induction} gives
$|\rho_{k,q,j,r,i}^{(t)}|\le\alpha_\epsilon$, and
Lemma~\ref{l2} gives
$\|\boldsymbol\xi_{q,i}\|_2^2\ge\sigma_p^2d/4$.
Consequently,
\[
\|\mathbf H(\mathbf w_{k,j,r}^{(t)}-\mathbf w_{j,r}^{(0)})\|_2^2
\le\frac54\sum_{q,i}
\frac{(\rho_{k,q,j,r,i}^{(t)})^2}{\|\boldsymbol\xi_{q,i}\|_2^2}
\le\frac{5n\alpha_\epsilon^2}{\sigma_p^2d}.
\]
Combining this with
\[
\|\mathbf H\mathbf w_{k,j,r}^{(t)}\|_2^2
\le2\|\mathbf H\mathbf w_{j,r}^{(0)}\|_2^2
+2\|\mathbf H(\mathbf w_{k,j,r}^{(t)}
-\mathbf w_{j,r}^{(0)})\|_2^2
\]
and the initialization bound
$\|\mathbf H\mathbf w_{j,r}^{(0)}\|_2^2\le C\sigma_0^2d$
proves \eqref{eq:late-noise-energy}.
This calculation applies to every $0\le t\le T_\epsilon$
and does not use \eqref{eq:feature-mixing-step}.
\end{proof}

\endgroup

\begin{proof}[Proof of the upper bound in Theorem~\ref{thm:fitted}]
For each label $y$, the signal patch has signed output at least
\begin{equation}
\label{eq:late-signal-margin}
\frac1m\sum_r\left[
\sigma(\langle\mathbf w_{k,y,r}^{(t)},y\boldsymbol\mu_k\rangle)
-\sigma(\langle\mathbf w_{k,-y,r}^{(t)},y\boldsymbol\mu_k\rangle)
\right]
\ge c\bar n\chi_k\frac{\mu^2}{\sigma_p^2d}-\beta_\mu.
\end{equation}
On the opposite branch,
\[
\langle\mathbf w_{k,-y,r}^{(t)},y\boldsymbol\mu_k\rangle
=\langle\mathbf w_{-y,r}^{(0)},y\boldsymbol\mu_k\rangle
-\sum_q\gamma_{k,q,-y,r}^{(t)}
\frac{\langle\boldsymbol\mu_q,\boldsymbol\mu_k\rangle}{\mu^2}
\le\beta_\mu.
\]
Its averaged ReLU output is therefore at most $\beta_\mu$, proving \Eqref{eq:late-signal-margin}.

Next we bound how much test noise can subtract from this margin.
Write the independent test noise as $\boldsymbol\xi=\sigma_p\mathbf H\mathbf z$ with $\mathbf z\sim\mathcal N(\mathbf0,\mathbf I_d)$.
The nonnegative opposite-branch noise response
\[
g_{-y}(\mathbf z)=\frac1m\sum_r
\sigma(\sigma_p\langle\mathbf H\mathbf w_{k,-y,r}^{(t)},
\mathbf z\rangle)
\]
has a directly computable mean: a centered Gaussian with standard deviation $s$ has expected ReLU output $s/\sqrt{2\pi}$, so
\[
\mathbb E g_{-y}(\mathbf z)
=\frac{\sigma_p}{m\sqrt{2\pi}}
\sum_r\|\mathbf H\mathbf w_{k,-y,r}^{(t)}\|_2
\le\frac{\sigma_p}{\sqrt{2\pi}}
\max_r\|\mathbf H\mathbf w_{k,-y,r}^{(t)}\|_2.
\]
Because ReLU is $1$-Lipschitz, for any $\mathbf z,\mathbf z'$,
\begin{align*}
|g_{-y}(\mathbf z)-g_{-y}(\mathbf z')|
&\le\frac{\sigma_p}{m}\sum_r
|\langle\mathbf H\mathbf w_{k,-y,r}^{(t)},\mathbf z-\mathbf z'\rangle|\\
&\le\sigma_p\max_r\|\mathbf H\mathbf w_{k,-y,r}^{(t)}\|_2
\,\|\mathbf z-\mathbf z'\|_2.
\end{align*}
Following~\ref{eq:late-noise-energy}, Gaussian concentration gives with probability at least $1-\zeta$ over the test noise,
\begin{align*}
g_{-y}(\mathbf z)
&\le\sigma_p\max_r\|\mathbf H\mathbf w_{k,-y,r}^{(t)}\|_2
\left(\frac1{\sqrt{2\pi}}+\sqrt{2\log(1/\zeta)}\right)\\
&\le C\left(\sigma_0\sigma_p\sqrt d+
\sqrt{\frac nd}\,\alpha_\epsilon\right)
\sqrt{\log\frac2\zeta}.
\end{align*}
The last line uses $\sqrt{a+b}\le\sqrt a+\sqrt b$. The factor $\sigma_p$ cancels the $\sigma_p^{-1}$ in the learned-noise norm, which explains the term $\sqrt{n/d}\,\alpha_\epsilon$. All filters share the same test noise; this argument requires no independence among their responses.

The matching-branch noise response is nonnegative. Dropping it and using \Eqref{eq:late-signal-margin}, we obtain on the preceding event
\[
yf(\mathbf W_k^{(t)},(y\boldsymbol\mu_k,\boldsymbol\xi))
\ge c\bar n\chi_k\frac{\mu^2}{\sigma_p^2d}-\beta_\mu
-C\left(\sigma_0\sigma_p\sqrt d+
\sqrt{\frac nd}\,\alpha_\epsilon\right)
\sqrt{\log\frac2\zeta}.
\]
Since $\beta_\mu=C\sigma_0\mu\sqrt L$, the explicit sufficient condition
\begin{equation}
\label{eq:high-signal-explicit}
\bar n\chi_k\frac{\mu^2}{\sigma_p^2d}
\ge C\left[
\sigma_0\mu\sqrt L+
\left(\sigma_0\sigma_p\sqrt d+
\sqrt{\frac nd}\,\alpha_\epsilon\right)
\sqrt{\log\frac2\zeta}
\right]
\end{equation}
with a sufficiently large constant makes the displayed margin positive.
The failure probability is at most $\zeta$ for each label, hence also after averaging over the two labels: $\mathcal R_k(\mathbf W_k^{(t)})\le\zeta$. All the training-dependent bounds used above hold uniformly in $t\in[T_1, T_\epsilon]$. 

Applying the deterministic Gaussian estimate to each such parameter matrix therefore bounds its population risk. In particular, it holds at the common fitted iterate supplied by Theorem~\ref{thm:training_convergence}.
\end{proof}

\paragraph{Initialization geometry for the lower bound.}
All learned noise vectors lie in the span of the $n$ training noises. We will show that the initial odd noise vector has a substantial component outside this span, which training cannot cancel. Let $\mathcal V=\operatorname{span}\{\boldsymbol\xi_{q,i}:q\in[K],
i\in[\bar n]\}$. The initial odd noise vector and initial odd signal response are, respectively,
\[
\mathbf v^{(0)}=\frac1m\sum_r
\mathbf H(\mathbf w_{+1,r}^{(0)}-\mathbf w_{-1,r}^{(0)}),
\qquad
\Delta_k^{(0)}=\frac1m\sum_r
\langle\mathbf w_{+1,r}^{(0)}-\mathbf w_{-1,r}^{(0)},
\boldsymbol\mu_k\rangle.
\]
With additional failure probability at most $\delta/2$,
\begin{equation}
\label{eq:initial-odd-geometry}
\|\mathbf v^{(0)}\|_2\ge c\sigma_0\sqrt{d/m},\qquad
\|\operatorname{Proj}_{\mathcal V}\mathbf v^{(0)}\|_2
\le\tfrac12\|\mathbf v^{(0)}\|_2,\qquad
\max_k|\Delta_k^{(0)}|\le C\sigma_0\mu\sqrt{L/m}.
\end{equation}
For completeness, conditional on the training data, independence of the initial filters gives
\[
\mathbf v^{(0)}\sim\mathcal N(\mathbf0,2\sigma_0^2\mathbf H/m),
\qquad
\Delta_k^{(0)}\sim\mathcal N(0,2\sigma_0^2\mu^2/m).
\]
The two branches contribute the factor $2$ in these variances, and averaging $m$ independent filters contributes the factor $1/m$.
Since $\mathcal V\subseteq\operatorname{range}(\mathbf H)$,
\[
\frac{m\|\mathbf v^{(0)}\|_2^2}{2\sigma_0^2}
\sim\chi^2_{\operatorname{rank}(\mathbf H)},
\qquad
\frac{m\|\operatorname{Proj}_{\mathcal V}\mathbf v^{(0)}\|_2^2}
{2\sigma_0^2}
\sim\chi^2_{\dim\mathcal V}.
\]
Assuming $\operatorname{rank}(\mathbf H)\ge d/2$, whereas $\dim\mathcal V\le n$. Applying chi-square tails at a constant multiple of $L$ gives, except on events of probability $Ce^{-cL}$,
\[
\|\mathbf v^{(0)}\|_2^2\ge\frac{\sigma_0^2d}{2m},
\qquad
\|\operatorname{Proj}_{\mathcal V}\mathbf v^{(0)}\|_2^2
\le\frac{C\sigma_0^2(n+L)}m
\le\frac14\|\mathbf v^{(0)}\|_2^2.
\]
The last inequality follows by choosing the constant in $d\ge C(n+L)$ sufficiently large. Gaussian tails for $\Delta_k^{(0)}$, followed by a union bound over $k$, give its bound in \Eqref{eq:initial-odd-geometry}. The constants can be chosen so that these events have total failure probability at most $\delta/2$.

To see why this prevents cancellation, for every $\mathbf z\in\mathcal V$,
\begin{align*}
|\langle\mathbf v^{(0)},\mathbf z\rangle|
&=|\langle\operatorname{Proj}_{\mathcal V}\mathbf v^{(0)},\mathbf z\rangle|\\
&\le\tfrac12\|\mathbf v^{(0)}\|_2\|\mathbf z\|_2,\\
\|\mathbf v^{(0)}+\mathbf z\|_2^2
&=\|\mathbf v^{(0)}\|_2^2+\|\mathbf z\|_2^2
+2\langle\mathbf v^{(0)},\mathbf z\rangle\\
&\ge\|\mathbf v^{(0)}\|_2^2+\|\mathbf z\|_2^2
-\|\mathbf v^{(0)}\|_2\|\mathbf z\|_2.
\end{align*}
Using $ab\le(a^2+b^2)/2$ therefore gives
\begin{equation}
\label{eq:no-initial-cancellation}
\|\mathbf v^{(0)}+\mathbf z\|_2^2
\ge\tfrac12\left(\|\mathbf v^{(0)}\|_2^2+\|\mathbf z\|_2^2\right),
\end{equation}
simultaneously for every $\mathbf z\in\mathcal V$. In particular, \Eqref{eq:no-initial-cancellation} also holds when $\mathbf z$ is the learned noise vector, which depends on the initialization.

\begin{lemma}[Odd-part test-error bound]
\label{lem:odd-part-risk}
For any fixed parameter matrix $\mathbf W$ and client $k$, define
\[
\Delta_k=\frac1m\sum_r
\langle\mathbf w_{+1,r}-\mathbf w_{-1,r},\boldsymbol\mu_k\rangle,
\qquad
\mathbf v=\frac1m\sum_r
\mathbf H(\mathbf w_{+1,r}-\mathbf w_{-1,r}).
\]
Let $\Phi$ be the standard Gaussian cumulative distribution function.
If $\mathbf v\ne\mathbf0$, then
\begin{equation}
\label{eq:odd-part-risk}
\mathcal R_k(\mathbf W)
\ge\frac12\Phi\!\left(-\frac{(\Delta_k)_+}
{\sigma_p\|\mathbf v\|_2}\right).
\end{equation}
\end{lemma}

\begin{proof}
For this proof, write $F(\mathbf z)=m^{-1}\sum_r[\sigma(\langle\mathbf w_{+1,r},\mathbf z\rangle)
-\sigma(\langle\mathbf w_{-1,r},\mathbf z\rangle)]$ and $s_+=F(\boldsymbol\mu_k)$, $s_-=F(-\boldsymbol\mu_k)$. The identity $\sigma(a)-\sigma(-a)=a$ gives $s_+-s_-=\Delta_k$ and $F(\boldsymbol\xi)-F(-\boldsymbol\xi)=\langle\mathbf v,\boldsymbol\xi\rangle$. Balanced labels and independence of the test noise give
\[
\mathcal R_k(\mathbf W)
=\tfrac12\mathbb P\{F(\boldsymbol\xi)\le-s_+\}
+\tfrac12\mathbb P\{F(\boldsymbol\xi)\ge-s_-\}.
\]
The weak inequalities agree with the definition of risk, which counts a zero margin as an error. 

If $\Delta_k<0$, these two events cover the sample space and the error is at least $1/2$, which implies the claim.
If $\Delta_k\ge0$, put $I=[-s_+,-s_-]$, an interval of length $\Delta_k$. If both $F(\boldsymbol\xi)$ and $F(-\boldsymbol\xi)$ belong to $I$, their difference has magnitude at most $\Delta_k$. Consequently,
\[
\{|\langle\mathbf v,\boldsymbol\xi\rangle|>\Delta_k\}
\subseteq\{F(\boldsymbol\xi)\notin I\}
\cup\{F(-\boldsymbol\xi)\notin I\}.
\]
The two events on the right have equal probability, because $\boldsymbol\xi$ and $-\boldsymbol\xi$ have the same distribution. A union bound and $\langle\mathbf v,\boldsymbol\xi\rangle \sim\mathcal N(0,\sigma_p^2\|\mathbf v\|_2^2)$ thus imply
\[
2\mathbb P\{F(\boldsymbol\xi)\notin I\}
\ge\mathbb P\{|\langle\mathbf v,\boldsymbol\xi\rangle|>\Delta_k\}
=2\Phi\!\left(-\frac{\Delta_k}{\sigma_p\|\mathbf v\|_2}\right).
\]
Finally, $F(\boldsymbol\xi)\notin I$ is the disjoint union of $F(\boldsymbol\xi)<-s_+$ and $F(\boldsymbol\xi)>-s_-$. Therefore
\[
\mathcal R_k(\mathbf W)
\ge\tfrac12\mathbb P\{F(\boldsymbol\xi)\notin I\}
\ge\tfrac12\Phi\!\left(-\frac{\Delta_k}{\sigma_p\|\mathbf v\|_2}\right),
\]
which proves \Eqref{eq:odd-part-risk} when $\Delta_k\ge0$ and completes the proof.
\end{proof}

\begin{proof}[Proof of the lower bound in Theorem~\ref{thm:fitted}]
Work on the intersection of \Eqref{eq:initial-odd-geometry} and the events of Lemmas~\ref{l1}--\ref{l2}, which has probability at least $1-\delta$. Fix any client and any $0\le t\le T_\epsilon$.
Let $\Delta_k^{(t)}$ and $\mathbf v_k^{(t)}$ be the quantities in Lemma~\ref{lem:odd-part-risk} for $\mathbf W_k^{(t)}$. The decomposition gives
\begin{align*}
\mathbf v_k^{(t)}&=\mathbf v^{(0)}+\mathbf z_k^{(t)},\\
\mathbf z_k^{(t)}&=\sum_{q,i}\left[
\frac1m\sum_r(\rho_{k,q,+1,r,i}^{(t)}-
\rho_{k,q,-1,r,i}^{(t)})\right]
\frac{\boldsymbol\xi_{q,i}}{\|\boldsymbol\xi_{q,i}\|_2^2}
\in\mathcal V.
\end{align*}
We first lower-bound the norm of this learned vector. For an example with $y_{q,i}=+1$, the coefficient signs are $\rho_{k,q,+1,r,i}^{(t)}\ge0$ and $\rho_{k,q,-1,r,i}^{(t)}\le0$, so their difference is the sum of their magnitudes. For $y_{q,i}=-1$, the signs reverse and the difference is the negative of that sum. Thus averaging over filters cannot cancel this sample's contribution. Moreover, the matching branch has at least $m/8$ good filters, each attaining $\Psi_{k,q,i}^{(t)}$ by \Eqref{eq:stage2_common_noise_coefficients}. It follows that
\[
\left|\frac1m\sum_r\bigl(
\rho_{k,q,+1,r,i}^{(t)}-\rho_{k,q,-1,r,i}^{(t)}\bigr)\right|
\ge \tfrac18\Psi_{k,q,i}^{(t)}.
\]
Applying the Gram lower bound to the expansion of $\mathbf z_k^{(t)}$, and then using $\|\boldsymbol\xi_{q,i}\|_2^2\le2\sigma_p^2d$, gives
\begin{align*}
\|\mathbf z_k^{(t)}\|_2^2
&\ge\frac34\sum_{q,i}
\frac{\left[m^{-1}\sum_r\bigl(
\rho_{k,q,+1,r,i}^{(t)}-\rho_{k,q,-1,r,i}^{(t)}\bigr)\right]^2}
{\|\boldsymbol\xi_{q,i}\|_2^2}\\
&\ge\frac{3}{512\sigma_p^2d}
\sum_{q,i}(\Psi_{k,q,i}^{(t)})^2.
\end{align*}
Taking square roots proves
\begin{equation}
\label{eq:learned-odd-noise-lower}
\|\mathbf z_k^{(t)}\|_2
\ge\frac{c}{\sigma_p\sqrt d}
\left(\sum_{q,i}(\Psi_{k,q,i}^{(t)})^2\right)^{1/2}.
\end{equation}
Next we upper-bound the odd signal response. The signal recursion uses a gate bounded by one, whereas the good noise filters remain active. Comparing their injections, as in Lemma~\ref{lem:stage2_induction}, therefore gives
\[
\gamma_{k,q,j,r}^{(t)}
\le\sum_i\frac{\mu^2}{\|\boldsymbol\xi_{q,i}\|_2^2}
\Psi_{k,q,i}^{(t)}.
\]
Both branches contribute positively to the learned odd signal,
\[
\Delta_k^{(t)}=\Delta_k^{(0)}+
\sum_q\frac{\langle\boldsymbol\mu_k,\boldsymbol\mu_q\rangle}{\mu^2}
\frac1m\sum_r\bigl(
\gamma_{k,q,+1,r}^{(t)}+\gamma_{k,q,-1,r}^{(t)}\bigr).
\]
Using the preceding coefficient bound for each of the two branches, and $\|\boldsymbol\xi_{q,i}\|_2^{-2}\le4/(\sigma_p^2d)$, yields
\begin{align*}
(\Delta_k^{(t)})_+
&\le|\Delta_k^{(0)}|
+\frac{8\mu^2}{\sigma_p^2d}
\sum_{q,i}\frac{\langle\boldsymbol\mu_k,\boldsymbol\mu_q\rangle}{\mu^2}
\Psi_{k,q,i}^{(t)}\\
&\le|\Delta_k^{(0)}|
+\frac{8\mu^2\sqrt{\bar n\chi_k}}{\sigma_p^2d}
\left(\sum_{q,i}(\Psi_{k,q,i}^{(t)})^2\right)^{1/2}.
\end{align*}
For the Cauchy--Schwarz step, the squared weights sum to
\[
\sum_{q=1}^K\sum_{i=1}^{\bar n}
\left(\frac{\langle\boldsymbol\mu_k,\boldsymbol\mu_q\rangle}{\mu^2}\right)^2
=\bar n\chi_k,
\]
because the original signal similarities are zero or one. Thus no additional factor of $K$ enters the signal estimate.

We now divide the signal estimate by the odd noise scale. Equation~\Eqref{eq:no-initial-cancellation} bounds that denominator from below in two useful ways:
\begin{align*}
\sigma_p\|\mathbf v_k^{(t)}\|_2
&\ge\frac{\sigma_p}{\sqrt2}\|\mathbf v^{(0)}\|_2
\ge c\sigma_p\sigma_0\sqrt{d/m},\\
\sigma_p\|\mathbf v_k^{(t)}\|_2
&\ge\frac{\sigma_p}{\sqrt2}\|\mathbf z_k^{(t)}\|_2
\ge\frac{c}{\sqrt d}
\left(\sum_{q,i}(\Psi_{k,q,i}^{(t)})^2\right)^{1/2}.
\end{align*}
Use the first bound for the initialization term in the numerator:
\[
\frac{|\Delta_k^{(0)}|}{\sigma_p\|\mathbf v_k^{(t)}\|_2}
\le\frac{C\sigma_0\mu\sqrt{L/m}}
{c\sigma_p\sigma_0\sqrt{d/m}}
\le C\sqrt{\frac{\mu^2L}{\sigma_p^2d}}.
\]
Use the second bound for the learned signal term. If $\sum_{q,i}(\Psi_{k,q,i}^{(t)})^2>0$, its square root cancels and gives
\[
\frac{\displaystyle
\frac{8\mu^2\sqrt{\bar n\chi_k}}{\sigma_p^2d}
\left(\sum_{q,i}(\Psi_{k,q,i}^{(t)})^2\right)^{1/2}}
{\sigma_p\|\mathbf v_k^{(t)}\|_2}
\le C\frac{\mu^2\sqrt{\bar n\chi_k}}{\sigma_p^2\sqrt d}.
\]
If the sum is zero, the learned signal term is zero as well, so the same bound holds. Adding these two estimates proves
\begin{equation}
\label{eq:low-signal-ratio}
\frac{(\Delta_k^{(t)})_+}{\sigma_p\|\mathbf v_k^{(t)}\|_2}
\le C\sqrt{\frac{\mu^2 L}{\sigma_p^2d}}
+C\sqrt{\frac{\bar n\chi_k\mu^4}{\sigma_p^4d}}.
\end{equation}
In particular $\mathbf v_k^{(t)}\ne\mathbf0$ by \Eqref{eq:no-initial-cancellation}. Under the condition,
\[
\frac{\mu^2L}{\sigma_p^2d}
\le\frac{\sqrt{c_0}L}{\sqrt{\bar n\chi_k d}},
\]
and the dimension condition, together with $\bar n\chi_k\ge1$, gives $L/\sqrt{\bar n\chi_k d}\le C$. Thus the first term on the right of \Eqref{eq:low-signal-ratio} is at most $Cc_0^{1/4}$, while the second is at most $C\sqrt{c_0}$. Choosing $c_0$ sufficiently small makes the right-hand side of \Eqref{eq:low-signal-ratio} at most one. Lemma~\ref{lem:odd-part-risk} then proves the lower bound simultaneously for every client satisfying the lower signal condition and every $0\le t\le T_\epsilon$.

In particular, it holds at the same fitted iterate as the upper bound. This completes the proof of Theorem~\ref{thm:fitted}.
\end{proof}
\begin{table}[htbp]
\centering
\caption{\textbf{Theorem map.}
All rows share Assumptions~\ref{assump:mixing_matrix}
and~\ref{assumption}; only additional conditions are listed.
Fitting means that the average-client empirical loss satisfies
$L_{\mathcal S}^{(t_*)}\le\epsilon$ at a common
$t_*\in[T_1,T_\epsilon)$.
Here $S,Q$ abbreviate $S_k(T),Q_k(T)$.
The last column highlights graph and initialization dependence
beyond the common assumptions.}
\label{tab:theorem-map}
\small
\setlength{\tabcolsep}{3pt}
\renewcommand{\arraystretch}{1.12}
\begin{tabularx}{\linewidth}{
@{}
>{\raggedright\arraybackslash}p{0.12\linewidth}
>{\raggedright\arraybackslash}p{0.23\linewidth}
>{\raggedright\arraybackslash}p{0.13\linewidth}
>{\raggedright\arraybackslash}p{0.085\linewidth}
>{\raggedright\arraybackslash}p{0.13\linewidth}
>{\raggedright\arraybackslash}X
@{}}
\toprule
Result & Additional conditions & Time & Fitting
& Metric & Key quantities \\
\midrule

\multicolumn{6}{@{}l}{
\textit{Early feature learning and risk}
}\\[2pt]

Lemma~\ref{lem:finite-time-feature}
& None
& $1\le T\le T_0$
& Not asserted
& Signal projection; noise energy
& $S,Q,\sigma_0$
\\[3pt]

Theorem~\ref{thm:early-risk}
& Initialization absorption (\Eqref{eq:early-init})
  and the theorem's signal-strength condition
& $1\le T\le T_0$
& Not asserted
& $\mathcal R_k(\mathbf W_k^{(T)})$
& $S^2/Q$;\newline
  $\sigma_0$ in \Eqref{eq:early-init}
\\[3pt]

\midrule
\multicolumn{6}{@{}l}{
\textit{Fitting and risk at a common iterate}
}\\[2pt]

Theorem~\ref{thm:training_convergence}
& Initialization lower bound (Assumption~\ref{assump:fitting-initialization})
& Some $t_*\in[T_1,T_\epsilon)$
& Yes
& $L_{\mathcal S}^{(t_*)}$
& $\sigma_0$ in Assumption~\ref{assump:fitting-initialization}
\\[3pt]

Theorem~\ref{thm:fitted}\newline
(upper bound)
& Initialization (Assumption~\ref{assump:fitting-initialization}),
  step-size condition (\Eqref{eq:feature-mixing-step}),
  and signal condition (\Eqref{eq:fitted-high})
& Same $t_*$
& Yes
& $\mathcal R_k(\mathbf W_k^{(t_*)})$\newline
  $\le\zeta$
& $\chi_k,\sigma_0$;\newline
  $\lambda_2$ through \Eqref{eq:feature-mixing-step}
\\[3pt]

Theorem~\ref{thm:fitted}\newline
(lower bound)
& Initialization lower bound in Assumption~\ref{assump:fitting-initialization}
  and $\bar n\chi_k\mu^4\le c_0\sigma_p^4d$
& Same $t_*$
& Yes
& $\mathcal R_k(\mathbf W_k^{(t_*)})$\newline
  $\ge c_*$
& $\chi_k$;\newline
  $\sigma_0$ in Assumption~\ref{assump:fitting-initialization}
\\

\bottomrule
\end{tabularx}
\end{table}

\section{Periodic local updates}
\label{sec:periodic-proofs}
\begin{proof}[Proof of Proposition~\ref{prop:periodic}]
The only change in the coefficient formulas is the sequence of mixing matrices. We first identify the propagation of each injection, and then bound the accumulated propagation over periodic blocks.

For \(0\le s<T\), put
\[
\mathbf P_{T,s}:=
\mathbf M_{T-1}\mathbf M_{T-2}\cdots\mathbf M_{s+1},
\qquad \mathbf P_{T,T-1}=\mathbf I.
\]
The coefficient induction in Section~\ref{appendix:sn_decomp} applies with \(\mathbf M\) replaced by \(\mathbf M_t\). For a fixed source \(q\), a coefficient vector with zero initialization and nonnegative source injection \(b_q^{(s)}\) satisfies
\[
\mathbf z_{:,q}^{(s+1)}
=\mathbf M_s\mathbf z_{:,q}^{(s)}+\mathbf e_qb_q^{(s)}.
\]
The injection at time $s$ is added after multiplication by $\mathbf M_s$. It is therefore first propagated by $\mathbf M_{s+1}$, which explains why $\mathbf M_s$ does not appear in $\mathbf P_{T,s}$. For example,
\[
\mathbf z_{:,q}^{(2)}
=\mathbf M_1\mathbf e_qb_q^{(0)}+\mathbf e_qb_q^{(1)}.
\]
Iterating the same identity up to time $T$ gives the exact form
\begin{equation}
z_{kq}^{(T)}=
\sum_{s=0}^{T-1}[\mathbf P_{T,s}]_{kq}b_q^{(s)},
\qquad
\mathbf A_T=\sum_{s=0}^{T-1}\mathbf P_{T,s}.
\label{eq:periodic-coefficient-unroll}
\end{equation}
Every product \(\mathbf P_{T,s}\) is entrywise nonnegative and doubly stochastic. Consequently, the unconditional signal and noise bounds used in the proof of Lemma~\ref{lem:finite-time-feature} become
\begin{align*}
0\le\gamma_{k,q,j,r}^{(T)}
&\le\frac{\eta\mu^2}{m}[\mathbf A_T]_{kq},\\
|\rho_{k,q,j,r,i}^{(T)}|
&\le\frac{\eta\|\boldsymbol\xi_{q,i}\|_2^2}{\bar n m}
[\mathbf A_T]_{kq}.
\end{align*}
For every intermediate time $u\le T$, nonnegativity and the row sums
give
\[
\sum_q[\mathbf A_u]_{kq}=u,\qquad
0\le[\mathbf A_u]_{kq}\le u\le T.
\]
These are exactly the matrix properties used to control the training preactivations in Lemma~\ref{lem:finite-time-feature}. Substituting $\mathbf A_u$ into that argument therefore gives the same bounds on the schedule-independent window \(1\le T\le T_0\). 

In particular, the fixed aligned signal filters stay active, their logistic factors have the same lower bound, and unrolling their lower injections gives
\[
\gamma_{k,q,j,r}^{(T)}
\ge\frac{\eta C_1\mu^2}{3m}[\mathbf A_T]_{kq}
\qquad\text{for }r\in\mathcal R_{q,j}^\mu.
\]
The noise-energy calculation is equally unchanged. More explicitly, the normalized-noise Gram bound and the coefficient upper bound give
\begin{align*}
\|\mathbf H(\mathbf w_{k,j,r}^{(T)}-\mathbf w_{j,r}^{(0)})\|_2^2
&\le\frac54\sum_{q,i}
\frac{(\rho_{k,q,j,r,i}^{(T)})^2}{\|\boldsymbol\xi_{q,i}\|_2^2}\\
\le\frac{5\eta^2}{4\bar n^2m^2}
\sum_{q,i}\|\boldsymbol\xi_{q,i}\|_2^2[\mathbf A_T]_{kq}^2&\le\frac{C\eta^2\sigma_p^2d}{\bar n m^2}
\sum_q[\mathbf A_T]_{kq}^2.
\end{align*}
There are $\bar n$ examples for each source $q$, and $Q_k(T)=\sum_q[\mathbf A_T]_{kq}^2$. Adding the initialization thus yields
\[
\|\mathbf H\mathbf w_{k,j,r}^{(T)}\|_2^2
\le C\left[\sigma_0^2d+
\frac{\eta^2\sigma_p^2d}{\bar n m^2}Q_k(T)\right].
\]
This proves the transfer asserted in Lemma~\ref{lem:finite-time-feature}. The proof of Theorem~\ref{thm:early-risk} uses only these signal and noise bounds, so its certificate transfers as well.

We still need to prove the communication-budget statement. The schedule has period $x+y$, with $y$ occurrences of $\mathbf M$ in every period. A product of length $a=T-1-s$ can be divided, starting from its first factor, into $\lfloor a/(x+y)\rfloor$ complete periods and a remainder.

Each complete period contains exactly $y$ occurrences of $\mathbf M$, regardless of its starting phase. Thus the product contains at least $y\lfloor a/(x+y)\rfloor$ occurrences. Every other factor is $\mathbf I$, so the product is a power of $\mathbf M$ and
\[
\|\mathbf P_{T,s}-\mathbf J\|_2
\le\lambda_2^{\,y\lfloor(T-1-s)/(x+y)\rfloor}.
\]
As $s$ runs from $0$ to $T-1$, its lag $a=T-1-s$ runs through $0,\ldots,T-1$. Grouping these lags into blocks of $x+y$ gives
\begin{align*}
\|\mathbf A_T-T\mathbf J\|_2
&\le\sum_{a=0}^{T-1}\lambda_2^{\,y\lfloor a/(x+y)\rfloor}\\
&\le\sum_{b=0}^{\infty}
\sum_{a=b(x+y)}^{(b+1)(x+y)-1}\lambda_2^{by}\\
&=(x+y)\sum_{b=0}^{\infty}\lambda_2^{by}.
\end{align*}
Since $\lambda_2<1$ and $y\ge1$, the geometric series converges and yields the residual bound
\begin{equation}
\|\mathbf A_T-T\mathbf J\|_2
\le\frac{x+y}{1-\lambda_2^y}.
\label{eq:periodic-residual}
\end{equation}
To turn this matrix estimate into bounds on $S_k(T)$ and $Q_k(T)$, use the fact that the residual annihilates $\mathbf1$:
\begin{align*}
S_k(T)-\frac{T\chi_k}{K}
&=\sum_q[\mathbf A_T-T\mathbf J]_{kq}
\left(\frac{\langle\boldsymbol\mu_k,\boldsymbol\mu_q\rangle}{\mu^2}
-\frac{\chi_k}{K}\right),\\
\sum_q\left(\frac{\langle\boldsymbol\mu_k,\boldsymbol\mu_q\rangle}{\mu^2}
-\frac{\chi_k}{K}\right)^2
&=\chi_k(1-\chi_k/K).
\end{align*}
Cauchy--Schwarz proves the bound on $S_k(T)$ below. For $Q_k(T)$, the row $\mathbf e_k^\top T\mathbf J=(T/K)\mathbf1^\top$ is orthogonal to the corresponding residual row, because the residual row sums to zero. Squaring their sum therefore gives
\begin{align}
\left|S_k(T)-\frac{T\chi_k}{K}\right|
&\le\frac{x+y}{1-\lambda_2^y}
\sqrt{\chi_k(1-\chi_k/K)},
\label{eq:periodic-S-bound}\\
Q_k(T)
&=\frac{T^2}{K}+
\|\mathbf e_k^\top(\mathbf A_T-T\mathbf J)\|_2^2
\le\frac{T^2}{K}+
\left(\frac{x+y}{1-\lambda_2^y}\right)^2.
\label{eq:periodic-Q-bound}
\end{align}

For \(y=1\), condition~\Eqref{eq:periodic-budget} says that the residual bound is at most \(T\sqrt{\chi_k}/(2K)\). Substitution into \Eqref{eq:periodic-S-bound} bounds its error term by $T\chi_k\sqrt{1-\chi_k/K}/(2K)\le T\chi_k/(2K)$.

Likewise, substituting into \Eqref{eq:periodic-Q-bound} and using $\chi_k\le K$ gives
\[
S_k(T)\ge\frac{T\chi_k}{2K},
\qquad
Q_k(T)\le\frac{T^2}{K}+\frac{T^2\chi_k}{4K^2}
\le\frac{2T^2}{K}.
\]
Therefore
\[
\frac{S_k(T)^2}{Q_k(T)}
\ge\frac{\chi_k^2}{8K},
\]
which is~\Eqref{eq:periodic-ratio}. Substitution into Theorem~\ref{thm:early-risk}, with the same initialization and signal-strength conditions, gives~\Eqref{eq:periodic-risk}.
\end{proof}

\section{Experimental details and additional results}
\label{sec:experiment-appendix}
\subsection{Experimental Settings and measured quantities}
\paragraph{Synthetic Settings.}
The synthetic experiments follow the two-patch model in Section~\ref{sec:setup}. Each client trains a two-layer ReLU CNN using full-batch gradients on its local data. For a fixed communication matrix, the update is
\[
W^{(t+1)}=MW^{(t)}-\eta\nabla L(W^{(t)}).
\]
In the periodic experiments, the mixing matrix at step $t$ is $M_t$, with $M_t=I$ at local-only steps. Complete DGD uses $M=\mathbf{1} \mathbf{1}^{\top}/K$ in this update; FedAvg, where reported, is labeled separately because it aggregates after the local update. All clients share the same initialization. Within each seed, graph and placement comparisons use paired client data, initialization, and test samples.

\begin{table}[h]
\centering
\small
\setlength{\tabcolsep}{4pt}
\caption{Synthetic experimental configurations. $C$ is the number of signal types, $\bar n$ the number of examples per client, and $m$ the number of filters per branch. All configurations use $\sigma_p=1$ and five independent seeds.}
\label{tab:synthetic-protocols}
\begin{tabular}{lrrrrrrr}
\toprule
Study & $K$ & $C$ & $\bar n$ & $d$ & $m$ & $\eta$ & $T_{\max}$\\
\midrule
Matched layouts       &12&2&100&1000&50&0.1&400\\
One-type graph comparison &20&1&100&1000&50&0.1&400\\
Block layouts         &20&2&100&1000&50&0.1&400\\
Communication and strength sweep &16&2&32&4096&64&0.001549724&8192\\
\bottomrule
\end{tabular}
\end{table}
The first three studies set $\|\boldsymbol\mu_c\|_2=1$. The matched-ring and block-layout studies rearrange two signal types on a fixed ring, whereas the one-type study assigns all clients the same signal type and compares communication graphs, including a ring and a star. The matched-ring study uses $\sigma_0=0.01$; the primary one-type and block-layout comparisons use isotropic initialization with $\sigma_0=0.001$. The final study uses a lazy ring with self-weight $1/2$ and weight $1/4$ on each neighbor, and varies client placement, communication interval, and signal strength. It uses $\sigma_0=0.0001$; we report signal strengths with the corresponding results. Its $h=1$ runs supply both comparisons in Table~\ref{tab:generalization-factors}.

\paragraph{Topology-aware signal and noise exposure.}
We compute $S_k(T)$ and $Q_k(T)$ using the mixing matrices applied in each experiment. For a fixed matrix, $A_T=\sum_{s=0}^{T-1}M^s$. For a periodic schedule, we instead use
$A_0=0$ and $A_{t+1}=M_tA_t+I$. Both constructions satisfy $A_T\mathbf{1}=T\mathbf{1}$. Writing
\[
p_{kq}(T)=\frac{[A_T]_{kq}}{T},
\qquad
a_{kq}=
\frac{\langle\boldsymbol\mu_k,\boldsymbol\mu_q\rangle}
{\|\boldsymbol\mu_k\|_2^2},
\]
gives
\[
\mathcal G_k(T)
=\frac{S_k(T)^2}{Q_k(T)}
=\frac{\bigl(\sum_q p_{kq}(T)a_{kq}\bigr)^2}
       {\sum_q p_{kq}(T)^2}.
\]
In the equal-norm, orthogonal-type synthetic experiments, $a_{kq}=\mathbf{1}\{c(q)=c(k)\}$. Hence
\[
\mathcal G_k(T)
=
\underbrace{\frac{1}{\sum_q p_{kq}(T)^2}}_{
\text{effective number of sources}}
\underbrace{\left(
\sum_{q:c(q)=c(k)}p_{kq}(T)
\right)^2}_{\text{own-type exposure squared}}.
\]
The two factors distinguish the spread of source weights from their alignment with client $k$'s signal. The spectral gap alone does not specify this alignment. When all clients share one signal, $S_k(T)=T$ and $\mathcal G_k(T)=T^2/Q_k(T)$. We compute $\overline{\mathcal G}=K^{-1}\sum_k\mathcal G_k$ by first forming each client's ratio and then averaging across clients.

\paragraph{Measured feature increments.}
Let $H$ project onto the orthogonal complement of the signal subspace, and write
$\Delta\mathbf w_{k,j,r}^{(T)}
=\mathbf w_{k,j,r}^{(T)}-\mathbf w_{j,r}^{(0)}$.
For each client, the signal diagnostic $D$ averages $j\langle\Delta\mathbf w_{k,j,r}^{(T)},
\boldsymbol\mu_{c(k)}\rangle$ over filters satisfying
\[
j\langle\mathbf w_{j,r}^{(0)},\boldsymbol\mu_{c(k)}\rangle
\ge 0.25\sigma_0\|\boldsymbol\mu_{c(k)}\|_2,
\]
and then averages across clients. The learned-noise diagnostic is
\[
\Einc(T)=\operatorname{mean}_{k,j,r}
\bigl\|H\Delta\mathbf w_{k,j,r}^{(T)}\bigr\|_2^2.
\]
These diagnostics measure aggregate changes in the weights. The coefficient bounds in the analysis track contributions from individual training sources, while test predictions use the full weights, including their initialization.

\paragraph{Client risk and uncertainty.}
The primary test metric evaluates each client model on fresh examples from its own type or domain, matching the client-level risk in the theory. The reported mean own error first averages across clients within a seed, then across seeds. Supplementary tables also report mixture error, obtained by evaluating each local model on a common type or domain mixture and averaging across clients.

For the five-seed synthetic comparisons, tables report sample standard deviations across seeds. Paired contrasts are formed within each seed; their pointwise $95\%$ Student-$t$ intervals are $\bar d\pm t_{4,0.975}s_d/\sqrt{5}$. Clients, filters, and saved checkpoints are measurements within a run, rather than additional independent seeds.

\subsection{Full trajectories of the signal and noise controls}
\begin{figure}[ht!]
\centering
\includegraphics[width=\linewidth]{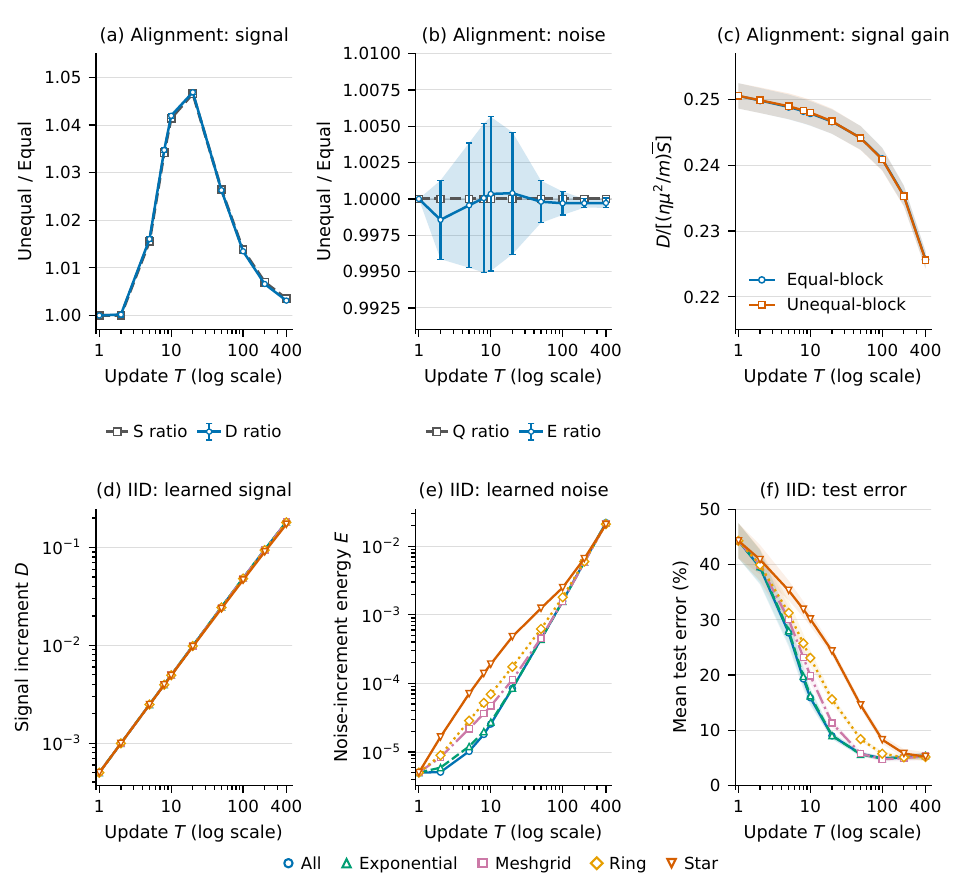}
\caption{Full saved trajectories for the matched-layout and one-type topology comparisons. On the matched ring, Equal-block uses A/B block lengths $(3,3,3,3)$ and Unequal-block uses $(4,4,2,2)$; plotted ratios are Unequal-block / Equal-block. Graph quantities are computed directly from the mixing matrices, whereas signal and noise curves measure learned weight increments. Results use five paired seeds with pointwise
95\% intervals.}
\label{fig:mechanism-full-trajectories}
\end{figure}

Figure~\ref{fig:mechanism-full-trajectories}(a)--(c) extends the matched-layout comparison. In panel (a), the measured signal-increment ratio closely follows the graph-predicted $S$ ratio: both rise to about $1.05$ near $T=20$ and return close to $1$ by $T=400$. Panel (b) provides the fixed-$Q$ control. The $Q$ ratio is $1$ throughout, and the learned noise-increment ratio remains close to $1$. Panel (c) shows that the normalized signal gain $D/[(\eta\mu^2/m)\bar S]$ is nearly the same for the two layouts, although it gradually decreases from about $0.250$ to $0.226$. At the saved checkpoints through $T=400$, the bounded-logit fraction and survival of initially good gates remain at $1$, and the smallest logged derivative exceeds $(1+e^2)^{-1}$.

Panels (d)--(f) extend the one-type topology comparison. Since all clients share the same signal type, $S_k(T)=T$ for every graph, and the learned signal trajectories nearly overlap in panel (d). The graphs separate more clearly in learned noise energy in panel
(e), with the star higher during early training. Panel (f) shows a corresponding early difference in own-type error, which narrows as training proceeds; the error curves are close by $T=400$. Thus the full trajectories support the early signal and noise comparisons while showing that their effect on error diminishes later.

\subsection{Client placement across training on a fixed ring}
We complement the main-text comparison with a separate study on a 20-client ring with two equally represented signal types. We permute complete client datasets into blocks of length $1$, $2$, $5$, or $10$; the Random condition uses a saved permutation for each seed. We fix the ring, data scale, and initialization across these layouts. Hence
$Q_k(T)$ is unchanged, while placement changes the useful signal exposure $S_k(T)$. Local and Complete DGD use different mixing matrices and are included as reference conditions. Table~\ref{tab:block-layout-trajectories} reports the graph factor and own-type error at three checkpoints.

\begin{table}[htbp]
\centering
\small
\setlength{\tabcolsep}{5pt}
\caption{Graph factor and own-type error across training in the 20-client study. $\overline{\mathcal G}$ averages client-specific $S_k(T)^2/Q_k(T)$. Errors are in percent; reported uncertainties are sample SD over five paired seeds. The ring layouts share $Q_k(T)$ at each checkpoint.}
\label{tab:block-layout-trajectories}
\begin{tabular}{rlrc}
\toprule
Step & Configuration & $\overline{\mathcal G}$ & Own error (\%) \\
\midrule
20 & Local & $1.000$ & $31.74 \pm 0.21$ \\
20 & Ring, block 1 & $2.159$ & $29.82 \pm 0.42$ \\
20 & Ring, block 2 & $2.317$ & $29.23 \pm 0.30$ \\
20 & Ring, block 5 & $3.499$ & $25.34 \pm 0.16$ \\
20 & Ring, block 10 & $5.444$ & $20.77 \pm 0.22$ \\
20 & Ring, random & $2.989 \pm 0.263$ & $27.17 \pm 0.87$ \\
20 & Complete DGD & $5.263$ & $24.01 \pm 0.84$ \\
\midrule
100 & Local & $1.000$ & $29.99 \pm 0.16$ \\
100 & Ring, block 1 & $4.259$ & $20.37 \pm 0.63$ \\
100 & Ring, block 2 & $4.323$ & $20.22 \pm 0.57$ \\
100 & Ring, block 5 & $4.784$ & $19.21 \pm 0.55$ \\
100 & Ring, block 10 & $6.560$ & $15.78 \pm 0.48$ \\
100 & Ring, random & $4.735 \pm 0.223$ & $19.43 \pm 0.95$ \\
100 & Complete DGD & $5.091$ & $19.40 \pm 0.94$ \\
\midrule
400 & Local & $1.000$ & $29.81 \pm 0.11$ \\
400 & Ring, block 1 & $4.955$ & $18.80 \pm 0.75$ \\
400 & Ring, block 2 & $4.974$ & $18.77 \pm 0.75$ \\
400 & Ring, block 5 & $5.105$ & $18.44 \pm 0.75$ \\
400 & Ring, block 10 & $5.590$ & $17.69 \pm 0.76$ \\
400 & Ring, random & $5.088 \pm 0.061$ & $18.59 \pm 0.91$ \\
400 & Complete DGD & $5.024$ & $19.17 \pm 0.88$ \\
\bottomrule
\end{tabular}
\end{table}

Within the fixed-ring comparison, longer blocks have larger $\overline{\mathcal G}$ and lower own-type error at each checkpoint in~\ref{tab:block-layout-trajectories}. At $T=20$, moving from block length $1$ to $10$ raises $\overline{\mathcal G}$ from $2.159$ to $5.444$ and reduces own-type error from $29.82\%$ to $20.77\%$. This ordering persists at $T=100$ and $T=400$, but the error gap between these two layouts narrows from $9.05$ to $4.59$ and then $1.11$ percentage points. The Random layout falls between the ordered block layouts. Thus placement has its most visible effect at the earlier recorded checkpoints, while the ring layouts give more similar own-type errors later in training.

\subsection{Statistical signal strength over training}
We extend the statistical-factor comparison in Table~\ref{tab:generalization-factors} from $T=32$ to $T=8192$. The experiments use the same $K=16$ lazy ring with communication
at every step ($h=1$). Within each layout, we vary only the signal norm, keeping all other data and training parameters fixed. Thus $S_k(T)^2/Q_k(T)$ is unchanged across signal strengths at each fixed checkpoint.

The nominal factor values in the implementation are $\bar n\|\mu\|^4/[\sigma_p^4(d-2)]$, where $d-2$ is the dimension of the noise subspace. The statistical factor defined in the main text equals $(d-2)/d$ times these values, a difference of less than $0.05\%$ at $d=4096$.

\begin{table}[htbp]
\centering
\small
\setlength{\tabcolsep}{3pt}
\caption{Training loss and own-type error at early and final checkpoints for the three nominal factor levels shown in the main text. Results are the mean $\pm$ sample SD over five paired seeds. Random is evaluated only at factor $1$.}
\label{tab:periodic-snr-sweep}
\begin{tabular}{rlcccc}
\toprule
& & \multicolumn{2}{c}{$T=32$}
  & \multicolumn{2}{c}{$T=8192$} \\
\cmidrule(lr){3-4}
\cmidrule(lr){5-6}
Factor & Layout
& Train loss & Own error (\%)
& Train loss & Own error (\%) \\
\midrule
0.1 & Clustered
& $0.68889\pm0.00003$ & $33.929\pm0.773$
& $0.4461\pm0.0030$ & $19.738\pm0.813$ \\
0.1 & Alternating
& $0.68896\pm0.00004$ & $39.012\pm1.121$
& $0.4461\pm0.0031$ & $19.853\pm0.791$ \\
\midrule
1 & Clustered
& $0.68834\pm0.00004$ & $9.383\pm0.840$
& $0.4006\pm0.0025$ & $1.830\pm0.360$ \\
1 & Random
& $0.68848\pm0.00004$ & $14.432\pm2.126$
& $0.4006\pm0.0025$ & $1.887\pm0.346$ \\
1 & Alternating
& $0.68858\pm0.00004$ & $18.087\pm1.036$
& $0.4006\pm0.0026$ & $1.883\pm0.363$ \\
\midrule
10 & Clustered
& $0.68658\pm0.00004$ & $0.018\pm0.008$
& $0.2973\pm0.0014$ & $0.000\pm0.000$ \\
10 & Alternating
& $0.68737\pm0.00005$ & $0.239\pm0.051$
& $0.2974\pm0.0014$ & $0.000\pm0.000$ \\
\bottomrule
\end{tabular}
\end{table}

At $T=32$, stronger signals substantially reduce own-type error within both layouts, even though training losses remain near $0.69$. The ordering across signal strengths persists at $T=8192$, while the differences between Clustered and Alternating shrink substantially. At the largest factor, both layouts make no errors on the final test pools. These results extend the main-text comparison: the effect of statistical signal strength remains visible later in training, whereas placement differences are most pronounced at the early checkpoint.

\subsection{Communication intervals and generalization over time}

We vary the communication interval in the 16-client lazy-ring setup, fixing the nominal statistical factor at $1$. For both Clustered and Alternating layouts, we consider $h\in\{1,4,16,64\}$. Each period consists of $h-1$ local-only updates followed by one DGD update with communication, with gradients evaluated at the local parameters before the update. This corresponds to $x=h-1$ and $y=1$ in the periodic-update formulation. Across conditions, we fix the learning rate and number of local updates, and pair the underlying client datasets and initialization within each of five seeds. Local training provides a communication-free reference.

\paragraph{Early signal and noise responses.}
Table~\ref{tab:early-periodic-diagnostics} reports graph quantities, network-output measurements, and own-type error at $T=64$. For periodic communication, the cumulative mixing weights satisfy $A_0=0$ and $A_{t+1}=M_tA_t+I$, where $M_t=M$ when $(t+1)$
is divisible by $h$ and $M_t=I$ otherwise. We compute $S_k(T)$ and $Q_k(T)$ from these weights and report their client averages, together with $\overline{\mathcal G} =K^{-1}\sum_k S_k(T)^2/Q_k(T)$. The signal measurement is the mean own-type signal-only margin. The noise measurement is the RMS network output over clients and held-out noise patches, computed within each seed. Both output measurements include initialization.

\begin{table}[t]
\centering
\small
\setlength{\tabcolsep}{3.1pt}
\caption{Early graph quantities and network responses at $T=64$. Signal margins and noise RMS are reported in units of $10^{-3}$. Measured quantities are mean $\pm$ sample SD over five paired seeds; graph quantities are deterministic for these layouts.}
\label{tab:early-periodic-diagnostics}
\resizebox{\linewidth}{!}{%
\begin{tabular}{lrrrrrrr}
\toprule
Layout & $h$ & $\overline{S}$ & $\overline{Q}$
& $\overline{\mathcal G}$ & Signal & Noise & Own error (\%) \\
\midrule
Clustered & 1
& $42.100$ & $336.760$ & $5.315$
& $2.683\pm0.085$ & $1.436\pm0.020$ & $2.698\pm0.332$ \\
Clustered & 4
& $51.970$ & $614.371$ & $4.496$
& $3.283\pm0.093$ & $1.567\pm0.021$ & $1.924\pm0.280$ \\
Clustered & 16
& $57.574$ & $1068.092$ & $3.164$
& $3.585\pm0.102$ & $1.738\pm0.021$ & $1.970\pm0.270$ \\
Clustered & 64
& $60.062$ & $1552.375$ & $2.354$
& $3.691\pm0.107$ & $1.892\pm0.021$ & $2.306\pm0.255$ \\
\midrule
Alternating & 1
& $32.500$ & $336.760$ & $3.137$
& $2.061\pm0.070$ & $1.439\pm0.019$ & $6.389\pm0.457$ \\
Alternating & 4
& $32.500$ & $614.371$ & $1.719$
& $2.027\pm0.062$ & $1.575\pm0.018$ & $8.329\pm0.464$ \\
Alternating & 16
& $32.500$ & $1068.092$ & $0.989$
& $1.981\pm0.062$ & $1.747\pm0.017$ & $10.743\pm0.492$ \\
Alternating & 64
& $32.500$ & $1552.375$ & $0.680$
& $1.928\pm0.076$ & $1.900\pm0.017$ & $12.801\pm0.473$ \\
\bottomrule
\end{tabular}}
\end{table}

At each communication interval, the two layouts have identical $Q_k(T)$ and similar mean noise responses. Clustered has greater mean signal exposure, larger signal margins, and lower mean own-type error. Thus, the placement-dependent signal differences observed under communication at every step also appear under less frequent communication.

Changing the interval reveals a complementary effect. For Alternating, $S_k(T)=32.5$ remains fixed while $Q_k(T)$ increases with $h$, accompanied by larger noise responses and higher own-type error. The paired error increase from $h=1$ to $h=64$ is
$6.412$ percentage points, with a 95\% confidence interval of $[6.262,6.563]$. For Clustered, both signal exposure and noise concentration increase with $h$, and own-type error varies nonmonotonically. These measurements illustrate early signal and noise responses to the communication schedule; the periodic-update proposition's sufficient communication-budget condition is not satisfied at this checkpoint.

{
\paragraph{Communication within the sufficient budget.}
We compare $h=1$ and $h=4$ at $T=1536$ on the 16-client lazy ring
using five paired seeds.
For $\chi_k=8$, \eqref{eq:periodic-budget} gives $h\le5.167$,
so both intervals satisfy the sufficient communication condition.
We retain the signal-margin diagnostic above and report the
held-out noise second moment $\widehat N_2$, computed as the
squared within-seed output RMS over $2048$ noise patches.
The noise pool is independent of training and shared across
paired conditions within each seed.

Table~\ref{tab:interval-budget-check} shows that $h=4$ reduces
communication rounds from $1536$ to $384$ while yielding comparable
mean own-type error for Clustered placement.}

\begin{table}[t]
\centering
\caption{Additional communication-interval experiment at $T=1536$.
Measured quantities are mean $\pm$ sample standard deviation over
five paired seeds. Signal margins are in units of $10^{-4}$ and
held-out noise second moments are in units of $10^{-9}$.}
\label{tab:interval-budget-check}
\resizebox{\linewidth}{!}{%
\begin{tabular}{lrrcccc}
\hline
Placement & $h$ & Comm. & Training loss
& Signal & Noise & Own error (\%) \\
\hline
Clustered & 1 & 1536
& $0.692905\pm0.000003$
& $1.3004\pm0.0378$
& $4.7018\pm0.3018$
& $3.381\pm0.223$ \\
Alternating & 1 & 1536
& $0.692906\pm0.000004$
& $1.2827\pm0.0373$
& $4.7140\pm0.3106$
& $3.541\pm0.341$ \\
Clustered & 4 & 384
& $0.692877\pm0.000003$
& $1.3532\pm0.0389$
& $4.9209\pm0.3158$
& $3.249\pm0.325$ \\
Alternating & 4 & 384
& $0.692880\pm0.000005$
& $1.2824\pm0.0373$
& $4.9209\pm0.3251$
& $3.841\pm0.364$ \\
\hline
\end{tabular}%
}
\end{table}

With $c_T=1/64$, the computed early horizon is $T_0=1953$,
and the maximum observed absolute training logit through
$T=1536$ is $8.84\times10^{-4}$.
The generic coherence condition $n\kappa\le1/64$ fails for these
datasets.
The experiment therefore satisfies the communication budget and
exhibits small training logits, without certifying every assumption
of the risk theorem.

\paragraph{Final performance.}
Table~\ref{tab:periodic-intervals} reports training loss and
own-type error after $T=8192$ local updates.

\begin{table}[htbp]
\centering
\small
\setlength{\tabcolsep}{5pt}
\caption{Training loss and own-type error at $T=8192$ for different communication intervals, with nominal statistical factor $1$. Results are mean $\pm$ sample SD over five paired seeds. Local training performs no communication.}
\label{tab:periodic-intervals}
\begin{tabular}{lrcc}
\toprule
Method / layout & $h$ & Train loss & Own error (\%) \\
\midrule
Ring, Alternating & 1
& $0.401\pm0.003$ & $1.883\pm0.363$ \\
Ring, Alternating & 4
& $0.398\pm0.003$ & $1.958\pm0.398$ \\
Ring, Alternating & 16
& $0.389\pm0.003$ & $2.119\pm0.409$ \\
Ring, Alternating & 64
& $0.356\pm0.003$ & $2.438\pm0.366$ \\
\midrule
Ring, Clustered & 1
& $0.401\pm0.002$ & $1.830\pm0.360$ \\
Ring, Clustered & 4
& $0.398\pm0.002$ & $1.875\pm0.319$ \\
Ring, Clustered & 16
& $0.387\pm0.002$ & $1.866\pm0.321$ \\
Ring, Clustered & 64
& $0.351\pm0.003$ & $1.460\pm0.270$ \\
\midrule
Local & --
& $0.058\pm0.001$ & $10.110\pm0.223$ \\
\bottomrule
\end{tabular}
\end{table}

Larger communication intervals yield lower mean final training loss in both layouts, while their effects on own-type error remain placement-dependent. For Alternating, mean error increases with $h$. For Clustered, the dependence is nonmonotone, with the lowest
mean error among the tested intervals occurring at $h=64$. The error differences between layouts are smaller than at $T=64$, but remain more pronounced at longer communication
intervals.

Local training reaches an average client training loss of $0.1$ in all five seeds, with the first crossing occurring at $4740\pm72$ updates. None of the ring runs reaches this
threshold by $T=8192$. Despite its lower training loss, Local has substantially higher final own-type error than every communicating condition in the table. This comparison illustrates that fitting the local training data more closely need not improve prediction
on fresh samples from the same client distribution.

{
\paragraph{Placement after fitting.}
We extend the original $h=1$ runs to $73728$ updates, with the
budget selected by an independent training-loss pilot.
Table~\ref{tab:postfit-placement} reports results over five paired
seeds at each run's first iterate with mean training loss at most
$0.1$ and at the common final budget.
Signal and noise are measured using the diagnostics defined above.
Both placements reach the threshold at approximately $52900$
updates and exhibit similar signal margins, noise responses,
and own-type errors at both checkpoints.}

\begin{table}[t]
\centering
\caption{Placement comparisons after fitting for $h=1$.
Reported uncertainties are sample standard deviations over five
paired seeds. Each first-crossing measurement uses that run's own
first iterate with mean training loss at most $0.1$.
Noise denotes the held-out output second moment $\widehat N_2$.}
\label{tab:postfit-placement}
\resizebox{\linewidth}{!}{%
\begin{tabular}{lcccc}
\hline
Placement & Training loss & Signal margin & Noise & Own error (\%) \\
\hline
\multicolumn{5}{l}{First crossing of mean training loss $\le0.1$} \\
Clustered
& $\le0.1$
& $0.7138\pm0.0116$
& $0.09596\pm0.00444$
& $1.699\pm0.323$ \\
Alternating
& $\le0.1$
& $0.7134\pm0.0117$
& $0.09602\pm0.00448$
& $1.702\pm0.312$ \\
\hline
\multicolumn{5}{l}{Common budget $T=73728$} \\
Clustered
& $0.07243\pm0.00102$
& $0.8245\pm0.0114$
& $0.12564\pm0.00650$
& $1.617\pm0.324$ \\
Alternating
& $0.07237\pm0.00105$
& $0.8243\pm0.0113$
& $0.12579\pm0.00660$
& $1.630\pm0.331$ \\
\hline
\end{tabular}%
}
\end{table}

\subsection{Initialization sensitivity of the topology comparison}
The graph quantities describe signal exposure and noise accumulation, while predictions also depend on the initial weights $w_{j,r}$. We examine this dependence in a 20-client, one-type comparison between Complete DGD and Ring. We vary the initialization standard deviations $\sigma_p$ in the signal and noise subspaces separately, with $\sigma_{\rm signal},\sigma_{\rm noise}\in\{0.01,0.001\}$. These changes leave $S_k(T)$ and $Q_k(T)$ unchanged for each graph. Equal scales give isotropic initialization; unequal scales isolate the effects of the two subspaces.

Table~\ref{tab:initialization-sensitivity} reports $\Delta_{\rm err}=\operatorname{Err}_{\rm Ring} -\operatorname{Err}_{\rm Complete}$, so positive values indicate lower own-type error for Complete DGD.

\begin{table}[htbp]
\centering
\small
\setlength{\tabcolsep}{3pt}
\caption{Initialization sensitivity of the topology comparison. Each entry gives $\Delta_{\rm err}$ in percentage points, followed by its paired 95\% confidence interval over five seeds.}
\label{tab:initialization-sensitivity}
\begin{tabular}{rrccc}
\toprule
$\sigma_{\rm signal}$ & $\sigma_{\rm noise}$
& $T=20$ & $T=100$ & $T=400$ \\
\midrule
0.01 & 0.01
& $+0.329\;[+0.171,+0.487]$
& $+0.777\;[+0.434,+1.121]$
& $-0.031\;[-0.078,+0.016]$ \\
0.01 & 0.001
& $+6.425\;[+5.810,+7.041]$
& $+0.878\;[+0.444,+1.312]$
& $-0.313\;[-0.364,-0.263]$ \\
0.001 & 0.01
& $+0.320\;[+0.088,+0.553]$
& $+0.821\;[+0.574,+1.068]$
& $-0.010\;[-0.089,+0.068]$ \\
0.001 & 0.001
& $+6.620\;[+6.263,+6.977]$
& $+0.922\;[+0.520,+1.323]$
& $-0.308\;[-0.361,-0.254]$ \\
\bottomrule
\end{tabular}
\end{table}

At $T=20$, the Complete DGD advantage is much larger when the noise-subspace initialization scale is smaller, under either signal-subspace scale. The error gap is about $6.5$ percentage points for $\sigma_{\rm noise}=0.001$, compared with about $0.3$
for $\sigma_{\rm noise}=0.01$. Changing the signal-subspace scale has a comparatively small effect on this early gap.

At $T=100$, the gaps are below one percentage point in all four settings. By $T=400$, the smaller-noise settings instead favor Ring by about $0.31$ percentage points, while the intervals for the larger-noise settings include zero. Thus initialization affects
both the magnitude and the evolution of the observed topology differences.

\subsection{Additional signal and noise diagnostics}

\paragraph{Network-output trajectories.}
We complement the weight-increment measurements with network-output diagnostics in the 16-client synthetic study. For signal type $c$, we compute the signal-only margin
\[
m_{k,c}(t)
=
\min_{y\in\{-1,1\}}
y f\!\left(W_k^{(t)};[y\mu_c,0]\right).
\]
The own-type and other-type curves average these margins over matching and nonmatching clients, respectively. The noise response is the within-seed root mean square
\[
N_{\rm out}(t)
=
\left(
\operatorname{mean}_{k,b}
f\!\left(W_k^{(t)};[0,\xi_b]\right)^2
\right)^{1/2}.
\]
The noise patches reuse a fixed test noise pool independent of training data. Both diagnostics evaluate the full current network and include initialization.

\begin{figure}[htbp]
\centering
\includegraphics[width=\linewidth]{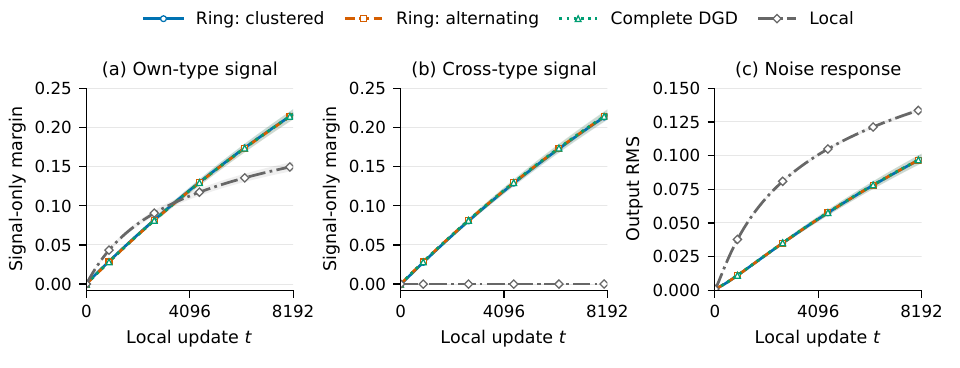}
\caption{Network-output trajectories at nominal statistical factor $1$ and $h=1$. Panels show own-type signal margins, other-type signal margins, and responses to held-out noise patches.}
\label{fig:network-output-traces}
\end{figure}

At later checkpoints, the communicating methods have larger own-type signal margins and smaller noise responses than Local. Their other-type margins also increase, while the Local response to the other signal type remains close to zero. The communicating curves
are close on this full-horizon scale. These output measurements complement Local's higher final own-type error in Table~\ref{tab:periodic-intervals}, despite its lower training loss.

\paragraph{Extension to five signal types.}
We also examine Clustered and Alternating placements on a fixed 20-client ring with five signal types. For this study, we measure signal increments on initially good filters, averaged separately over matching and other-type clients, together with the RMS norm
of the learned noise-subspace weight increments. These measurements subtract the initial weights.

\begin{figure}[htbp]
\centering
\includegraphics[width=\linewidth]{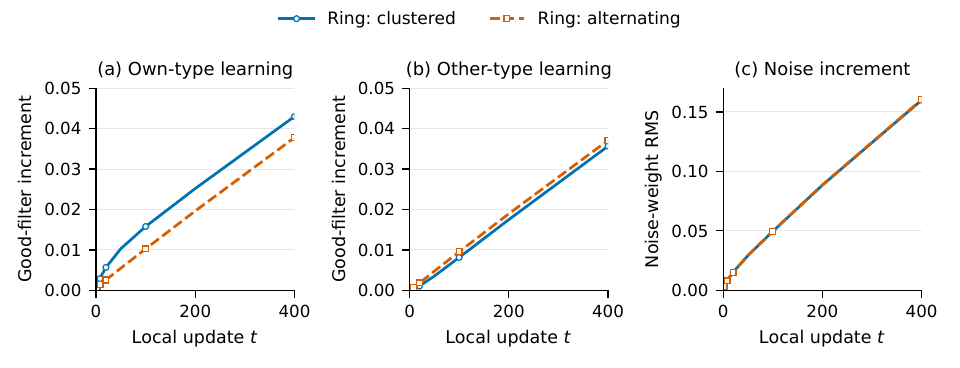}
\caption{Weight-increment trajectories in the five-type placement study, with $K=20$, $\bar n=100$, $d=1000$, $m=50$, $\sigma_0=0.01$, and unit signal norms. Panels show own-type signal increments, other-type signal increments, and the RMS norm of noise-subspace increments.}
\label{fig:five-type-signal-traces}
\end{figure}

Figure~\ref{fig:five-type-signal-traces}(a) shows larger own-type signal increments for Clustered, while panel (b) shows slightly larger other-type increments for Alternating. The noise-increment trajectories nearly overlap in panel (c). Since the graph is fixed, both placements have the same $Q_k(T)$, while their signal exposures differ. This extends the placement comparison beyond two signal types: the observed differences remain concentrated in signal acquisition, with similar learned noise accumulation.

\subsection{Client placement on real data}
The synthetic experiments relate client placement on a fixed graph to signal exposure and own-type prediction. We further examine whether placement also affects own-domain performance when client heterogeneity arises from image domains. Rotated MNIST tests the
interaction between placement and communication frequency, while Digits-5 extends the comparison to five domains.

\paragraph{Network architectures.}
For $28\times28$ inputs, the Rotated-MNIST CNN uses convolutional
channels $1\to16\to32$ and fully connected dimensions
$512\to120\to84\to2$.
The Digits-5 CNN uses convolutional channels $3\to64\to64\to128$
and fully connected dimensions $6272\to2048\to512\to10$.
All convolutions use $5\times5$ kernels and stride $1$, with
padding $0$ for Rotated MNIST and $2$ for Digits-5.
The first two convolutional layers are followed by $2\times2$
max pooling with stride $2$, and all hidden layers use ReLU.

\paragraph{Rotated MNIST.}
We use binary classification of digits 0 and 1, with rotations of $0^\circ$ and $60^\circ$ defining two domains. The 16 clients form a lazy ring, and each receives a disjoint, class-balanced shard of 250 examples. We train a CNN without batch normalization or dropout, using a learning rate of $0.01$, a batch size of 50, and 512 local updates. We selected these settings using separate validation runs. We pair client datasets and minibatch sequences across conditions within each of five seeds. Both communication intervals use the same number of local updates.

\begin{table}[htbp]
\centering
\small
\setlength{\tabcolsep}{3.5pt}
\caption{Rotated-MNIST results after 512 local updates. Values are mean $\pm$ sample SD over five paired seeds. Errors are in percent; Comm. counts synchronous mixing events.}
\label{tab:rotated-mnist-placement}
\begin{tabular}{lrrccc}
\toprule
Layout & $h$ & Comm. & Train loss
& Own error (\%) & Mixture error (\%) \\
\midrule
Clustered & 1 & 512
& $0.0214\pm0.0057$ & $0.283\pm0.031$ & $0.320\pm0.090$ \\
Alternating & 1 & 512
& $0.0225\pm0.0067$ & $0.302\pm0.032$ & $0.305\pm0.032$ \\
Clustered & 16 & 32
& $0.0173\pm0.0035$ & $0.218\pm0.029$ & $7.214\pm2.241$ \\
Alternating & 16 & 32
& $0.0225\pm0.0080$ & $0.300\pm0.042$ & $0.303\pm0.044$ \\
\bottomrule
\end{tabular}
\end{table}

On the same ring, Clustered has lower mean own-domain error than Alternating, with a larger gap when communication occurs every 16 updates. The paired error difference is $-0.082$ percentage points at $h=16$, with a 95\% interval of $[-0.140,-0.023]$; at $h=1$, the difference is smaller and its interval includes zero. This provides a real-data counterpart to the synthetic placement comparisons: the arrangement of client domains matters, and its observed effect depends on the communication interval.

\paragraph{Digits-5.}
We also compare placements on a 20-client ring using Digits-5. Each client has 100 training examples, and training uses full local gradients with one mixing event per update for 100 updates. We report three seeds for each placement. We consider two model configurations: a CNN with batch normalization and a CNN without batch normalization using Kaiming initialization. The latter changes both normalization and initialization.

\begin{table}[htbp]
\centering
\small
\setlength{\tabcolsep}{4pt}
\caption{Digits-5 error after 100 updates on a fixed ring. Values are mean $\pm$ sample SD (\%) over seeds 1--3. Mixture error evaluates every local model on the balanced
five-domain test set.}
\label{tab:audited-digits-placement}
\begin{tabular}{lcccc}
\toprule
& \multicolumn{2}{c}{With BN}
& \multicolumn{2}{c}{No BN + Kaiming} \\
\cmidrule(lr){2-3}
\cmidrule(lr){4-5}
Placement & Own error & Mixture error & Own error & Mixture error \\
\midrule
Clustered
& $30.03\pm1.82$ & $37.50\pm1.50$
& $43.81\pm1.49$ & $50.83\pm1.54$ \\
Random
& $32.67\pm1.37$ & $35.23\pm0.83$
& $46.92\pm0.88$ & $48.55\pm0.09$ \\
Alternating
& $33.55\pm0.79$ & $34.57\pm1.06$
& $46.75\pm0.70$ & $46.52\pm1.25$ \\
\bottomrule
\end{tabular}
\end{table}

Clustered has the lowest mean own-domain error in both model configurations. This extends the observed placement effect from two domains to five: grouping clients from the same domain is associated with lower own-domain error under the fixed ring.

\end{document}